%% file: main.tex
\documentclass[10pt,twocolumn,letterpaper]{article}
\input{defines}

\usepackage[pagenumbers]{cvpr} % To force page numbers, e.g. for an arXiv version

\input{preamble}

\definecolor{cvprblue}{rgb}{0.21,0.49,0.74}
\usepackage[pagebackref,breaklinks,colorlinks,allcolors=cvprblue]{hyperref}

\def\confName{CVPR}
\def\confYear{2027}

\title{Allo3DLM: Video-Free Motion Captioning in the Context of Environment}

\author{Dominik Hollidt\\
ETH Zürich\\
{\tt\small dominik.hollidt@inf.ethz.ch}
\and
Christian Holz\\
ETH Zürich\\
{\tt\small christian.holz@inf.ethz.ch}
}

\begin{document}
\twocolumn[{%
\renewcommand\twocolumn[1][]{#1}%
\maketitle
\begin{center}
  \newcommand{\teaserwidth}{\textwidth}

  \centerline{%
    \includegraphics[width=\teaserwidth]{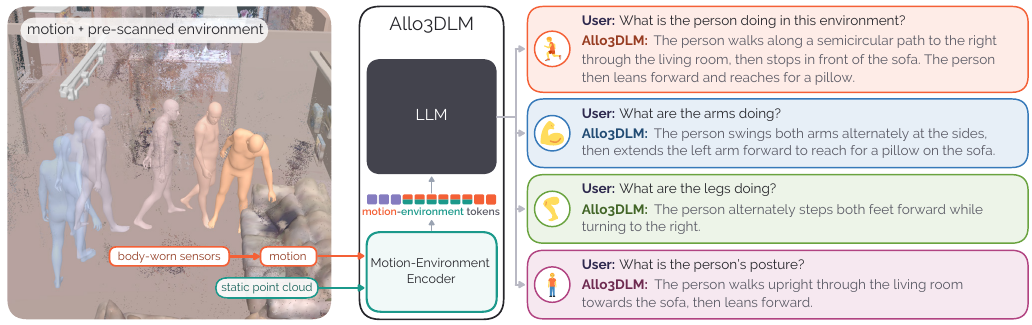}
  }% closes \centerline

  \vspace{-1mm}%
  \captionof{figure}{\projname{} takes a person's motion in a known environment and creates accurate captions. It merges the motion of the user with the static point cloud of the environment to get a tight coupling between motion in the context of the environment.}
  \label{fig:teaser}
\end{center}%
}]

\input{sec/00_abstract}    
\input{sec/01_intro}
\input{sec/02_related_work}
\input{sec/03_method}
\input{sec/04_evaluation}
\input{sec/05_discussion}
\input{sec/06_conclusion}
{
    \small
    \bibliographystyle{ieeenat_fullname}
    \bibliography{main}
}

\appendix
\input{sec/X_suppl}

\end{document}

%% file: defines.tex
\def\projname{Allo3DLM\xspace}
\usepackage[dvipsnames]{xcolor}
\usepackage{adjustbox}
\usepackage{booktabs}
\usepackage{pifont}
\usepackage{listings}
\usepackage[most]{tcolorbox}
\usepackage[T1]{fontenc}
\usepackage{tabularx}
\newcommand{\dyn}[1]{\textcolor{BrickRed}{#1}}   % removed portable object
\newcommand{\gen}[1]{\textcolor{NavyBlue}{#1}}   % generic replacement
\newcommand{\cat}[1]{\textsc{#1}}

\newcommand{\cmark}{\ding{51}}
\newcommand{\xmark}{\ding{55}}
\definecolor{goodc}{HTML}{1E8449}
\definecolor{badc}{HTML}{C0392B}
\newcommand{\good}[1]{\textcolor{goodc}{#1}}
\newcommand{\bad}[1]{\textcolor{badc}{#1}}

\tcbset{promptbox/.style={
  colback=gray!4, colframe=gray!60, boxrule=0.5pt, arc=1mm,
  left=2mm, right=2mm, top=1mm, bottom=1mm,
  fonttitle=\bfseries\small, coltitle=black, colbacktitle=gray!20}}
\lstdefinestyle{prompt}{
  basicstyle=\scriptsize\ttfamily,
  breaklines=true, breakatwhitespace=true,
  breakindent=0pt, breakautoindent=true,
  columns=fullflexible, keepspaces=true,
  upquote=true, showstringspaces=false,
  aboveskip=0pt, belowskip=0pt}

%% file: preamble.tex
\usepackage{microtype}

%% file: sec/00_abstract.tex
\begin{abstract}
Understanding user motion in its environmental context is essential for wearable assistants that guide users through tasks or detect mistakes.
Recognizing what a user is doing requires understanding their motion in relation to the environment to distinguish, for example, raising an arm from opening a cabinet.
We introduce the task of environment-aware motion captioning using motion data situated in a pre-scanned, static 3D environment, without egocentric video at inference time.
Our method \projname{} takes motion and a static environmental point cloud as input and answers questions about the user's movements and interactions.
A \textit{motion-environment encoder} models the spatial and semantic coupling between user motion and the surrounding environment.
Our \textit{claim-accounted pair selection} in judge-based direct preference optimization improves caption correctness and reduces hallucinations.
It prefers sampled captions that contain claims that are supported by other sampled captions.
% To improve caption quality, we further introduce judge-based direct preference optimization with \textit{claim-accounted pair selection}, which improves factual correctness by reducing hallucinations.
Despite operating without egocentric video, \projname{} performs comparably or better, outperforming video-based baselines on language metrics by up to 5.9\% on BERT-F1, 5.3\% on CIDEr, and achieving the highest LLM judge scores.
A human evaluation further demonstrates a 4.8\% improvement in human annotator ratings over competing baselines.

\end{abstract}

%% file: sec/01_intro.tex
\section{Introduction}
\label{sec:intro}

Natural-language descriptions of human motion require environmental context. 
The same body movement can imply different actions depending on the surrounding scene \eg squatting versus sitting down on a chair.
Yet many existing motion-language methods model motion in isolation from the surrounding scene~\cite{wang2025ego4o, li2025lamp, guo2022tm2t, luo2024m}.

Recent methods~\cite{hong2025egolm, wang2025ego4o, bae2026ego3dlm} incorporate egocentric images into motion understanding by leveraging smart wearable devices, such as Project Aria glasses~\cite{engel2023projectaria} or Spectacles~\cite{specsSPECSGlasses}, which capture first-person images and provide head tracking.
These signals enable motion understanding in the context of the surrounding environment, but offer only limited observations of the wearer’s body due to occlusions and restricted camera coverage. 
The Nymeria~\cite{ma2024nymeria} or EgoHTR~\cite{brandes2026egohtr} datasets show how to bridge that gap by utilizing small wearable inertial measurement units (IMUs) to obtain full-body motion in the 3D world.
Ego4o~\cite{wang2025ego4o} jointly addresses whole-body motion recovery and motion captioning from egocentric images and raw IMU measurements.

However, access to egocentric video at inference time can be limited
due to privacy concerns, battery life, comfort reasons, or hardware constraints, motivating approaches that obtain environmental context without live video. 
In frequently visited environments, such as the user’s home, a scene representation can be acquired in advance and reused. 
Body-worn IMUs~\cite{mollyn2023imuposer, hollidt2026UDP, armani2024UIP, yi2025GlobalPose}, WiFi~\cite{wang2019person,jiang_wifi_pose,person3dyan, qian2026person} or RADAR~\cite{yu2023rfpose, zhao2018rf, zhao2019through, xue2021mmmesh} can be used to provide environment-aligned body motions in a privacy-preserving and unintrusive fashion.
Under this assumption, we introduce the task of \textit{environment-aware motion captioning} without requiring online egocentric video. Given body motion situated in a pre-scanned, static environment, the goal is to describe the person’s interactions with static scene elements, such as furniture and rooms, captured by the scan.

We address environment-aware motion captioning with \projname{}, a novel method that generates environment-aware motion captions from motion in a static, pre-scanned 3D environment, without requiring online egocentric video.

A central challenge is to model the motion interaction with the surrounding scene.
Environment-aware motion captioning must model both where the motion takes place and what the motion means in that context.
Spatial context disambiguates similar motions: raising an arm near a shelf may suggest reaching for a cup, while near a window it may suggest closing a blind.
Motion semantics identify relevant scene regions and clarify temporal interactions, \eg whether a hand moves toward or away from an object.
We address this gap with a \textit{motion-environment encoder} whose motion-conditioned query tokens preserve motion semantics and use spatial anchors to attend to relevant scene tokens, jointly capturing what the body is doing and where it occurs.

A second challenge is generating comprehensive narrations from incomplete reference captions without hallucinating content.
A single ground-truth annotation rarely captures every movement, so overlap-based training and metrics do not reward correct details beyond the reference.
Direct Preference Optimization~\cite{rafailov2023DPO} (DPO) with a rubric-based LLM judge improves coverage but mainly favors longer captions, increasing hallucinations that the judge cannot verify.
Inspired by prior work~\cite{wang2022self, manakul2023selfcheckgpt}, we propose \emph{claim-accounted pair selection} (CAP) for DPO to favor supported content rather than caption length.
CAP decomposes sampled captions into claims and checks them against the reference and other samples of the same window.
When selecting preference pairs, CAP favors positive samples without contradictions and with claims supported by the reference or other captions.
CAP increases BERT and CIDEr scores and produces the highest caption correctness among all evaluated methods.

Evaluating environment-aware narrations requires accounting for both incomplete references and scene-dependent meaning, motivating us to complement language-based metrics with an LLM-based judge and a human evaluation study.

Our contributions are:
\begin{itemize}
    \item \textit{\projname{}}, a novel method for environment-aware motion captioning from human motion in a pre-scanned 3D scene, without egocentric video at inference time.
    \item A \textit{motion-environment encoder} module that models the evolving spatial-semantic relationships between human motion and the 3D environment.
    \item A \textit{claim-accounted pair selection} strategy for DPO that favors captions whose claims are supported by other sampled captions, improving narration correctness.
    \item An extended evaluation combining language-based metrics, an LLM-based judge, and human assessments. It shows that \projname{} produces better or comparable results without requiring video at inference time.
\end{itemize}

%% file: sec/02_related_work.tex
\section{Related Work}
\label{sec:related_work}

\subsection{Human Motion Capture}
Human motion is commonly recovered from external video~\cite{shen2024gvhmr, wang2025prompthmr, yang2026sam, tesch2026bedlam2, chen2025human3r, liu2026josh4d}, from body-worn egocentric cameras~\cite{rhodin2016egocap, jiang2017seeing, ng2020you2me, wang2023scene, wang2024egocentric, hollidt2024egosim, guzov2025hmd}, or, in XR, from three-point head and hand tracking~\cite{jiang2022avatarposer, du2023avatars, jiang2024egoposer}.
Cameras, however, raise privacy concerns, suffer from occlusions and poor illumination, and their power and compute demands hinder continuous, all-day capture on wearable devices.
Sparse body-worn IMUs offer a low-power and privacy-preserving alternative~\cite{huang2018deep, yi2022physical, jiang2022transformer, mollyn2023imuposer, yi2025GlobalPose}, and are further improved by UWB~\cite{armani2024UIP, xue2025gip, hollidt2026UDP} or time-of-flight~\cite{yao2026tof} ranging between sensors.
Nymeria~\cite{ma2024nymeria} and EgoHTR~\cite{brandes2026egohtr} demonstrate that such wearables capture full-body motion in the wild at scale.
Pairing IMUs with a body-worn camera additionally localizes the user in the scene~\cite{guzov2021human, yi2023egolocate, yin2024egohdm}, but reintroduces the camera.
In fixed environments such as homes or offices, WiFi~\cite{wang2019person, jiang_wifi_pose, person3dyan, qian2026person} and radar~\cite{zhao2018rf, zhao2019through, xue2021mmmesh, yu2023rfpose} even recover body pose without any wearable or camera.
Human motion is therefore readily available without video. 
We study how to understand it in the context of its environment.

\subsection{Motion Understanding}
Motion--language datasets such as HumanML3D~\cite{humanml3d} or BABEL~\cite{punnakkal2021babel} enable the development of motion-text models for motion captioning and motion generation~\cite{guo2022tm2t, li2025lamp, xu2024inter,chen2023mld}.
Specifically, multi-modal LLMs that model motion as a second language with special tokens produced promising results~\cite{jiang2023motiongpt, chen2024motionllm, zhu2026motiongpt3, luo2024m}.
However, these models describe motion in isolation from the surrounding scene.

Closest to our work, recent egocentric methods obtain environmental context from smart glasses.
EgoLM~\cite{hong2025egolm} combines egocentric video with head and wrist tracking and Ego4o~\cite{wang2025ego4o} fuses sparse IMUs with egocentric images.
Concurrent work of Ego3DLM~\cite{bae2026ego3dlm} identifies the benefit of a 3D scene point cloud for joint motion forecasting and narration, strengthening our motivation to integrate static environment point clouds.
All three still rely on live egocentric imagery for scene context, and their narration quality drops substantially without it~\cite{hong2025egolm, wang2025ego4o}.
In contrast, our work draws environmental context from a static, pre-scanned 3D scene and requires no egocentric video at inference time.

\subsection{Multi-Modal Language Models}
LLMs have been extended to images~\cite{liu2023visual, Qwen-VL} and to 3D point clouds and scenes~\cite{hong20233d, xu2024pointllm, chen2024ll3da}.
Post-training with DPO~\cite{rafailov2023DPO} or GRPO~\cite{shao2024deepseekmath} further aligns such models, with humans or LLM judges using rubrics or checklists as rewards in unverifiable domains~\cite{viswanathan2026checklists, gunjal2026rubrics}.
Ego3DLM~\cite{bae2026ego3dlm} applies GRPO to motion forecasting and narration.
Preference optimization, however, tends to reward longer outputs~\cite{park2024disentangling, liu2024length}, which increases hallucinations~\cite{lin2024flame}.
Factuality-aware preference tuning~\cite{tian2024fine, lin2024flame} and sampling-based consistency checks~\cite{wang2022self, manakul2023selfcheckgpt} address this for text generation and inspire our claim-accounted pair selection.

%% file: sec/03_method.tex
\section{Method}
\label{sec:method}

\subsection{Problem Statement}
We study \emph{environment-aware motion captioning}: generating a textual description (caption/narration) of human motion in the context of a known static 3D scene without requiring online video.
We represent motion as a sequence of SMPL parameters
$\mathbf{M} = (\boldsymbol{\theta}_t)_{t=1}^{T}$, where
$\boldsymbol{\theta}_t$ specifies the body configuration at frame $t$.
The environment is represented by a point cloud
$\mathbf{P} \in \mathbb{R}^{N \times 3}$, obtained by scanning
the scene once with a camera in an offline preprocessing step, each point is associated with one feature vector.

Given $\mathbf{M}$ and $\mathbf{P}$, our goal is to learn a model
$f_\phi$ that generates a caption $y$ describing the motion
and its relationship to the environment:
\begin{equation}
    \hat{y} = f_\phi(\mathbf{M}, \mathbf{P}).
\end{equation}
At inference time, the model uses only the motion sequence and
the precomputed point cloud; no images or online video streams are required.

\subsection{Model Overview}

\begin{figure*}[t]
    \centering
    % TODO: Insert the annotation interface.
    % \fbox{\parbox[c][6cm][c]{1\linewidth}{
    %     \centering Model Architecture}}
    \includegraphics[width=\linewidth]{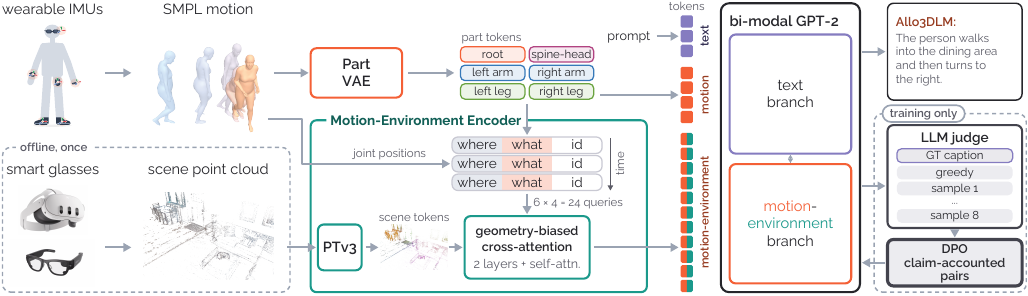}
    \caption{Overview of \projname{}. A motion-environment encoder processes motion interactions in the 3D environment and extracts tokens passed through a bi-modal LLM architecture. The LLM is trained in a multi-stage process and followed by a claim-accounted pair selection in direct preference optimization to increase the correctness of the generated captions.}
    \label{fig:model_picture}
\end{figure*}

\Cref{fig:model_picture} gives an overview of \projname{}.
Our pipeline consists of a one-time static environment extraction (\cref{sec:static_environment_extraction}) stage and
an inference stage that generates environment-aware motion narrations.
During offline preprocessing, the environment is scanned once to obtain a 3D point cloud.
At inference time, only this point cloud and the motion sequence are used, without images or video.

The model follows the bi-modal architecture of MotionGPT3~\cite{zhu2026motiongpt3} with GPT-2 as the language backbone: a language branch processes text tokens, while a motion--environment branch processes motion and environment tokens. 
Information exchange happens through shared self-attention layers~\cite{zhu2026motiongpt3}.
We extend this architecture with a motion--environment encoder (\cref{sec:motion_environment_encoder}) that produces motion-conditioned environment tokens capturing the spatial relationships between the motion and the scene.
Together, the two branches generate a narration conditioned
on the text prompt, the motion tokens, and the motion-conditioned
environment tokens.

Our training pipeline (\cref{sec:training_procedure}) comprises three supervised training stages followed by preference optimization: \textbf{Stage 1}: Motion-branch pretraining, \textbf{Stage 2}: Multimodal multi-task pretraining and \textbf{Stage 3}: Joint instruction fine-tuning.
These stages progressively align motion, environment, and language, incorporate environment-conditioned captioning, and adapt the model to instruction-based generation. 
A final \textbf{Stage 4: claim-accounted pair selection DPO stage} improves the factual correctness of the generated narrations.
Full training details are provided in \cref{sec:training_details}.
In the following sections, we describe the scene representation,
the construction of motion-environment tokens and the CAP DPO.

\subsection{Static Environment Extraction}\label{sec:static_environment_extraction}
To avoid privacy concerns of continuous video recordings, we build a static environment point cloud in a one-time precomputing step.
We start from a semi-dense SLAM point cloud \eg provided by Aria MPS~\cite{engel2023projectaria,ma2024nymeria}, and discard points with low depth confidence. 
We then project the points into every sixth RGB frame: a point is considered visible in a frame if it is tracked by one of the SLAM cameras at that timestamp and projects inside the undistorted RGB image. 
For each visible point, we bilinearly sample the dense RADIO~\cite{Ranzinger_2024_CVPR_radioam} features (v2.5-B, $768{\to}256$-d Gaussian random projection) of the frame at its projected location and average these features over all frames in which the point is visible, keeping track of its number of observations. 
To sparsify the cloud, we first merge points on a 5 cm voxel grid, computing observation-weighted means of positions and features, and discard voxels with fewer than 8 accumulated observations. 
We then apply farthest point sampling, retaining 30\% of the voxels. 
The resulting scene representation consists of point coordinates $\mathbf{P}$ and corresponding semantic features $\mathbf{F} \in \mathbb{R}^{N \times 256}$, with one feature vector per point.
 
\subsection{Part-aware motion VAE}
To allow the language model to effectively ingest input motion, we generate motion encodings for the input motion.
Similar to Ego4o~\cite{wang2025ego4o}, we observe that part-aware motion encodings are beneficial for fine-grained motion distinctions.
First, the SMPL motion is transformed into the established 263-dimensional HumanML3D format~\cite{humanml3d}, and then each body part gets encoded into its own motion token. 
We partition the HumanML3D feature vector $\mathbf{x}\in\mathbb{R}^{T\times 263}$ into $K{=}6$ disjoint groups $\mathbf{x}^{(k)}$: root, spine--head, left/right arm, and left/right leg. 
Each part gets encoded by its own transformer encoder $(\boldsymbol{\mu}_k,\boldsymbol{\sigma}_k) = \mathcal{E}_k\big(\mathbf{x}^{(k)}\big)$. 
A single shared decoder $\mathcal{D}$ reconstructs the full motion from all part latents, so coordination between parts is modeled only in the decoder:
\begin{equation}
    \mathbf{z}_k \sim \mathcal{N}\!\big(\boldsymbol{\mu}_k,\boldsymbol{\sigma}_k^2\big),\;
    \quad
    \hat{\mathbf{x}} = \mathcal{D}\big(\{\mathbf{z}_k + \mathbf{e}_k\}_{k=1}^{K}\big),
\end{equation}
where $\mathbf{z}_k\in\mathbb{R}^{128}$ and $\mathbf{e}_k$ is a learned part embedding.
The part motion tokens $\mathbf{z}_k$ get projected to the LM input space, $\mathbf{h}_k = \mathbf{W}_k\mathbf{z}_k$. The LM therefore receives $K$ part tokens per motion instead of one global token.
The VAE is trained with
\begin{equation}
    \mathcal{L}_\mathrm{VAE}
    = \mathcal{L}_\mathrm{rec}
    + \lambda_\mathrm{pos}\mathcal{L}_\mathrm{pos}
    + \lambda_\mathrm{KL}\mathcal{L}_\mathrm{KL},
\end{equation}
where $\mathcal{L}_\mathrm{rec}$ is the smooth-$\ell_1$
reconstruction loss, $\mathcal{L}_\mathrm{pos}$ applies the same
loss to the joint-position channels of the HumanML3D features,
and $\mathcal{L}_\mathrm{KL}$ regularizes the posterior
over latents toward a standard normal prior.
Full definitions are provided in \cref{sec:part_vae_supp}.
The VAE is frozen after training.

\subsection{Motion-Environment Encoder}\label{sec:motion_environment_encoder}
\begin{figure}[t]
    \centering

    \includegraphics[width=\linewidth]{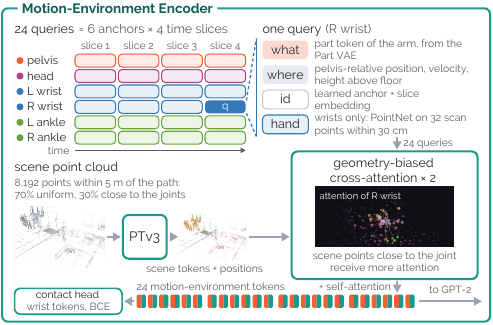}
    \caption{The Motion-environment encoder captures the motion-scene interaction. Query tokens capture \emph{what} the body part does and \emph{where} it is, and attend to PTv3 scene tokens through geometry-biased cross-attention layers, favoring closer scene points.}
    \label{fig:motion-environment-encoder}
\end{figure}

Modeling the interaction between the motion and the environment is crucial for environment-aware motion narration.
Motion tokens by themselves are position-invariant: they describe how each body part moves, but not where in the scene this happens.
Hence, we design a motion-environment encoder that tightly interacts with the input motion, see \cref{fig:motion-environment-encoder}.

The motion-environment encoder takes three inputs: joint positions in the scene and part motion tokens $\{\mathbf{z}_k\}$, which together build the query tokens, and a point cloud sampled around the motion trajectory.

\noindent\textbf{Point Encoding.}
First, given the global scene point cloud, we sample points around the user's trajectory. We sample $8{,}192$ points within $5\,$m of the trajectory. $70\%$ are drawn uniformly to retain the room layout, and $30\%$ with probability $\propto\exp(-d/\sigma)$, where $d$ is the distance to the closest body joint of the window and $\sigma{=}1\,$m. This concentrates resolution where the interaction takes place.
We encode the sampled point cloud $P_s$ using Point Transformer
V3~\cite{wu2024ptv3} to obtain $M$ scene tokens $\mathbf{s}_m$ and their
3D positions $\mathbf{c}_m$:
\[
\{(\mathbf{s}_m,\mathbf{c}_m)\}_{m=1}^{M}
= \operatorname{PTV3}(P_s).
\]

\noindent\textbf{Motion-Environment Attention.}
To capture the dynamics between the motion and the environment, we construct a set of motion-conditioned query tokens that attend to the scene tokens.
Each query token allows to retrieve scene information relevant to both \emph{what the body part does} and \emph{where it moves}.

We divide the motion window into $S=4$ equal temporal segments and construct one query per body part and segment. 
Each body part is represented by an anchor joint: the pelvis, head, left/right wrist, or ankles.
For each anchor $a$ and segment $s$, we compute the mean scene-space position $\mathbf{p}_{a,s}$ and a kinematic descriptor $\mathbf{g}_{a,s}$ containing its pelvis-relative position, velocity, and height above the floor.
We combine the position-based descriptor with the corresponding semantic part motion token $\mathbf{z}_{k(a)}$ to form the query token:
\begin{equation}
    \mathbf{q}_{a,s} = \mathrm{MLP}\big([\,\mathbf{W}\mathbf{z}_{k(a)}\,;\,\mathrm{MLP}(\mathbf{g}_{a,s})\,]\big) + \mathbf{e}_a + \mathbf{e}_s,
\end{equation}
where $\mathbf{e}_a$ and $\mathbf{e}_s$ are learned anchor and slice embeddings. Hand contact requires additional fidelity. For wrist queries, we additionally encode the nearest $32$ scan points within $30\,$cm using PointNet~\cite{qi2017pointnet} and add the resulting local feature to the query.

\noindent\textbf{Geometry-biased attention.}
Points in the environment that are close to the motion are typically more relevant.
Therefore, during the cross-attention between query tokens and the scene a geometric attention bias is added. 
It depends on the 3D offset between scene token position $\mathbf{c}_m$ and anchor point $\mathbf{p}_{a,s}$, \ie $\boldsymbol{\delta}_{a,s,m} = \mathbf{c}_m - \mathbf{p}_{a,s}$:
\begin{equation}
    \ell_{a,s,m} = \frac{\mathbf{q}_{a,s}^{\top}\mathbf{k}_m}{\sqrt{d}} + \mathrm{MLP}\big(\gamma(\boldsymbol{\delta}_{a,s,m})\big) - \lambda\,\frac{\lVert\boldsymbol{\delta}_{a,s,m}\rVert}{\tau_a},
\end{equation}
where $\gamma$ is a Fourier encoding  and $\tau_a$ is an anchor-specific radius \eg $0.3\,$m for the hands, $1.5\,$m for the pelvis. 
The distance term gives each anchor a soft locality prior, which the network can relax through the learnable $\lambda$ and the zero-initialized MLP. 
After two such cross-attention layers and one self-attention layer across all queries, the $6{\times}4{=}24$ tokens are projected to the LM dimensionality.

\noindent\textbf{Contact supervision.}
To ground the hand tokens in physical interaction, a linear head on each wrist token predicts whether the hand touches the scene in that slice. The auxiliary task is trained with a binary cross-entropy loss ($\lambda_\mathrm{c}{=}0.1$).

\subsection{Training Procedure}\label{sec:training_procedure}
We extend the three-stage training schedule of MotionGPT3~\cite{zhu2026motiongpt3}, adding environment-conditioned captioning and a final preference-optimization stage.
In environment-conditioned captions, the part motion tokens and the environment tokens are each enclosed by their own delimiters, \eg \emph{``Describe the person's actions in the environment \texttt{<soe>}$\,\mathbf{E}\,$\texttt{<eoe>} based on this motion \texttt{<som>}$\,\mathbf{M}\,$\texttt{<eom>}''}.
The part-aware VAE remains frozen throughout, and the model is trained autoregressively on next-token prediction. 
The training objective combines text cross-entropy, the auxiliary motion diffusion loss, and hand-contact supervision:
\begin{equation}
    \mathcal{L}
    = \lambda_\mathrm{CE}\mathcal{L}_\mathrm{CE}(y,\hat{y})
    + \lambda_\mathrm{diff}\mathcal{L}_\mathrm{diff}
    + \lambda_\mathrm{c}\mathcal{L}_\mathrm{contact}.
\end{equation}
\textbf{Stage 1} pretrains the motion branch through text-to-motion generation with the language branch frozen.
\textbf{Stage 2} retains the frozen language branch and introduces the multi-task objectives of MotionGPT3, extended with environment-conditioned captioning and joint training of the motion--environment encoder.
\textbf{Stage 3} unfreezes the language branch for joint instruction fine-tuning at a reduced learning rate.
The resulting model initializes preference optimization and serves as its reference policy $\pi_\mathrm{ref}$.
Full training details are provided in \cref{sec:training_details}.

\subsubsection{DPO with Claim-Accounted Pairs}
\label{sec:dpo}
After instruction tuning, the model often samples a better caption than it decodes greedily.
We therefore post-train the language model with DPO~\cite{rafailov2023DPO} on pairs built from its own samples.
For $20$k training windows, an LLM judge (Qwen3-32B~\cite{qwen3technicalreport}) scores the greedy caption and the $8$ samples against the reference caption, and the best and the worst candidate form a preference pair.

\noindent\textbf{Claim-accounted pair selection.}
A reference caption names only part of what happens in a window, so the judge can neither confirm nor penalize additional events.
Standard DPO exploits this gap: captions grow longer and append plausible but unverified events, see \cref{sec:quantitative_results}.
In text domains, such claims can be checked against a knowledge source~\cite{tian2024fine, lin2024flame}, for a motion caption, the only evidence is its incomplete reference.
Claim-accounted pair selection (CAP) therefore adds the other samples of the same window as a second source of evidence, inspired by sampling-based consistency~\cite{wang2022self, manakul2023selfcheckgpt}.
The judge splits each candidate into claims and counts those that the reference supports, those that contradict it ($n_\mathrm{contra}$), those that are absent from the reference but shared by at least three candidates ($n_\mathrm{shared}$), and additional events without any support ($n_\mathrm{extra}$). 
It also flags captions that contradict themselves or are not understandable as inconsistent. Each candidate is scored as
\begin{equation}
\begin{aligned}
s ={}& o + 0.5\,\min(3,n_\mathrm{shared}) - n_\mathrm{extra} - n_\mathrm{contra} \\
& - 3\cdot\mathbf{1}[\text{inconsistent}],
\end{aligned}
\end{equation}
where $o$ is the judge's overall score.
This reward setup prefers captions that are supported by others and non-conflicting, often the case for shorter captions.
To mitigate the reduction in verbosity, we introduce \textit{length matching}: the rejected caption is the lowest-scoring candidate within $\pm$5 words of the chosen one, so that a pair carries less length signal and DPO learns which claims to make rather than how many.
CAP changes only the pair selection, not the DPO objective. We provide all details in \Cref{sec:dpo_appendix}.

%% file: sec/04_evaluation.tex
\section{Evaluation}
\label{sec:evaluation}

\begin{table*}[t]
  \centering
  \caption{\projname{} outperforms all baselines on the Nymeria test set, without having access to video at inference time. \#Words is the mean caption length (ground truth: 27.6 words).
  The LLM judge (Gemma-4-31B-it, listwise) rates Overall on a 1--10 scale and correctness and coverage on a 1--5 scale.
  Mean rank is computed over the 4 jointly ranked candidates.
  Best results are in \textbf{bold}, second best are \underline{underlined}.}
  \label{tab:main_results}
  \setlength{\tabcolsep}{4pt}
  \resizebox{\linewidth}{!}{%
  \begin{tabular}{@{}lc ccccc cccc@{}}
    \toprule
    & & \multicolumn{5}{c}{Language metrics} & \multicolumn{4}{c}{LLM judge} \\
    \cmidrule(lr){3-7} \cmidrule(l){8-11}
    Method & Video-free & BERT-F1$\uparrow$ & CIDEr$\uparrow$ & BLEU-4$\uparrow$ & ROUGE-L$\uparrow$ & \#Words
           & Overall$\uparrow$ & Mean rank$\downarrow$ & Correctness$\uparrow$ & Coverage$\uparrow$ \\
    \midrule
    Qwen3-VL & \xmark & 0.188 & 0.105 & 0.070 & 0.278 & 22.8
             & 3.50 & 2.90 & 2.41 & 2.27 \\
    Ego4o    & \xmark & \underline{0.321} & \underline{0.434} & \underline{0.185} & \underline{0.409} & 29.8
             & \underline{5.94} & \underline{1.90} & \underline{3.70} & \textbf{3.57} \\
    Ego3DLM  & \xmark & 0.293 & 0.397 & 0.176 & 0.394 & 27.1
             & 5.53 & 2.06 & 3.47 & 3.40 \\
    \midrule
    \projname{} (ours) & \cmark & \textbf{0.340} & \textbf{0.457} & \textbf{0.186} & \textbf{0.417} & 22.6
             & \textbf{6.01} & \textbf{1.86} & \textbf{3.93} & \underline{3.45} \\
    \bottomrule
  \end{tabular}%
  }
\end{table*}

We evaluate \projname{} on the Nymeria dataset~\cite{ma2024nymeria}, measuring its ability to generate motion narrations grounded in a static 3D environment.
Nymeria provides human-annotated captions covering atomic actions, arm and leg movements, and body postures, alongside body motion (converted to SMPL), egocentric videos, and environment point clouds.
We reserve 20\% of scenes for testing, with training, validation, and test partitions disjoint at the scene and sequence levels. Test environments are unseen during training.
In total, approximately $60{,}000$ windows are used for evaluation.

We compare \projname{} with video-based methods Ego4o~\cite{wang2025ego4o}, Ego3DLM~\cite{bae2026ego3dlm}, and zero-shot Qwen3-VL-8B~\cite{qwen3technicalreport, Qwen-VL, bai2025qwen3vltechnicalreport}. 
All models are trained on the same data and adapted to receive human motion directly. 
Qwen3-VL is not fine-tuned but gets an additional caption from a plain motion-to-text model, for more details see \cref{sec:baseline_replications}.
Importantly, all baselines have access to online egocentric videos, whereas \projname{} uses only human motion and the static scene scan.
Environment-aware motion captioning focuses on interactions with the static environment, rather than portable objects that cannot be inferred from a pre-scanned point cloud, such as a phone being grabbed or a knife being held.
Since 35\% of Nymeria’s captions describe such interactions, we evaluate on a static variant of its test split, replacing these references with generic descriptions; see \cref{sec:static_dataset_creation} for details.

\subsection{Evaluation Protocol}
\label{sec:evaluation_protocol}

We report language-based metrics, BLEU, CIDEr, ROUGE\nobreakdash-L, and  BERT-F1.
These metrics can capture semantic and lexical similarities between predicted and ground-truth captions.
However, they fail to give credit to captions that focus on a different aspect than the ground-truth caption, \ie "leaving the kitchen" vs. "entering the living room". 

Therefore, we extend the language metrics with reference-based LLM assessment, and human evaluation grounded in rendered
motion and scene geometry.

\subsubsection{LLM-Based Assessment}
The language-based metrics are complemented by an LLM judge that grades and ranks the generated caption candidates.
For each test instance, the judge receives grading instructions including eight grading examples, the ground-truth caption, and captions from all evaluated methods in randomized order.
The judge scores each candidate caption for correctness, coverage, specificity, and overall quality using a rubric~\cite{kim2024prometheus,ye2024flask}, and ranks the candidates.

Unlike lexical-overlap metrics, the judge can account for semantic equivalence or differences in wording or emphasis. 
It can also reward plausible details that are not explicitly covered by the ground-truth caption, \eg GT: ``The person is running forward'' vs. pred: ``The person is swinging both arms while running forward''.

However, because it has no access to the underlying motion or scene geometry, its assessment is limited to information supported by the reference caption and cannot fully rule out details that are not covered by the GT caption or hallucinations. Errors involving the static scene are penalized, while mentions of dynamic handheld objects are neither rewarded nor penalized.

To mitigate potential LLM family bias associated with DPO, we use Gemma-4-31B~\cite{gemmateam2026gemma4} as the test-time judge.
The complete prompt, scoring rubric, and decoding settings are provided in the Supplementary Material (\cref{sec:llm_judge_appendix}).

\subsubsection{Human Evaluation}
Annotators assess candidate narrations against rendered motion in the static environment, complementing language-based metrics and LLM assessment that rely on potentially incomplete ground-truth captions.
For each motion window, annotators rate all candidate captions on an anchored 1--7 overall-quality scale, yielding a ranking.
Captions are anonymized and presented in randomized order, with standardized renderings and annotation instructions.
Suppl. \cref{fig:user_study_interface} shows the annotation interface.
The full evaluation protocol is provided in \cref{sec:human_evaluation_appendix}.
We also include ground-truth captions as an annotation-quality check.
Eight annotators evaluated 1,440 captions from Ego4o, Ego3DLM, \projname{}, and \projname{} without DPO/CAP DPO.

\subsection{Quantitative Results}
\label{sec:quantitative_results}

\projname{} outperforms all video-based baselines on standard language metrics despite having no access to egocentric video at inference time, see \cref{tab:main_results}.
Compared with the strongest baseline, Ego4o, \projname{} improves BERT-F1 by +5.9\% and CIDEr from 0.434 to 0.457 (+5.3\%), with smaller gains in BLEU-4 and ROUGE-L.
It also achieves the highest overall LLM-judge score (+0.07) and lowest mean rank, while improving correctness by +6.2\%.
Ego4o retains the highest coverage score (3.57 vs.\ 3.45), but produces longer captions on average (+7.2 words).
Together, these results demonstrate that \projname{} generates accurate motion descriptions in static environments without relying on video at inference time. 
For more results, see \cref{sec:quantitative_results_supp}.

Human evaluation supports these findings, see \cref{tab:human_evaluation_metrics}.
\projname{} achieves the highest overall rating with +0.208 over Ego4o and lowest mean rank, outperforming all baselines.
These results align with the language-metrics and judge scores, showing that \projname{} produces better captions than the baselines.

\begin{table}[t]
  \centering
  \caption{Human evaluation ranks different models against each other. Models are scored 1--7. \projname{} receives the best scores.}
  \label{tab:human_evaluation_metrics}
    \resizebox{\columnwidth}{!}{%
  \begin{tabular}{@{}lccc@{}}
    \toprule
    Method & Video-free & Overall$\uparrow$ & Mean rank$\downarrow$ \\
    \midrule
    Ego4o                        & \xmark & 4.342 & 2.304 \\
    Ego3DLM                      & \xmark & 4.183 & 2.379 \\
    \midrule
    \projname{} (ours) w/o DPO          & \cmark & 4.392 & 2.292 \\
    \projname{} (ours) w/o CAP DPO     & \cmark & \underline{4.500} & \underline{2.221} \\
    \projname{} (ours) & \cmark & \textbf{4.550} & \textbf{2.188} \\
    \bottomrule
  \end{tabular}
  }
\end{table}

\subsection{Qualitative Results}
\begin{figure*}[t]
  \centering
  \fontsize{6.5}{7.4}\selectfont
  \renewcommand{\arraystretch}{1.0}
  \setlength{\aboverulesep}{1pt}
  \setlength{\belowrulesep}{1.5pt}
  \setlength{\abovecaptionskip}{4pt}
  \begin{tabularx}{\textwidth}{@{}>{\bfseries}l@{\hspace{4pt}}X@{\hspace{8pt}}X@{}}
    % trim = left bottom right top, in pixels of the 1300x980 renders
    & \hfill\includegraphics[width=0.72\linewidth, trim=0 60 0 180, clip]{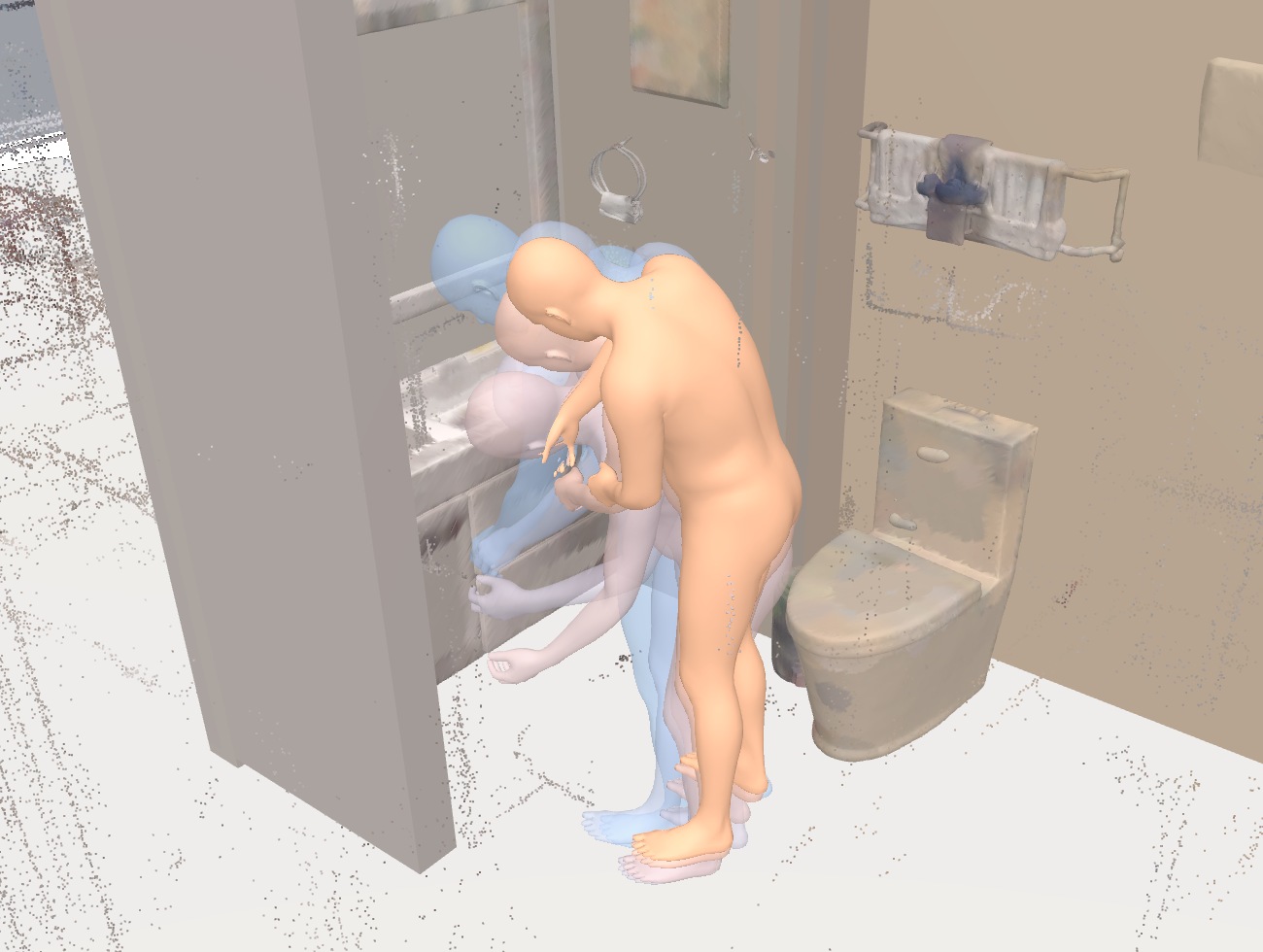}\hfill\null
    & \hfill\includegraphics[width=0.72\linewidth, trim=0 120 0 120, clip]{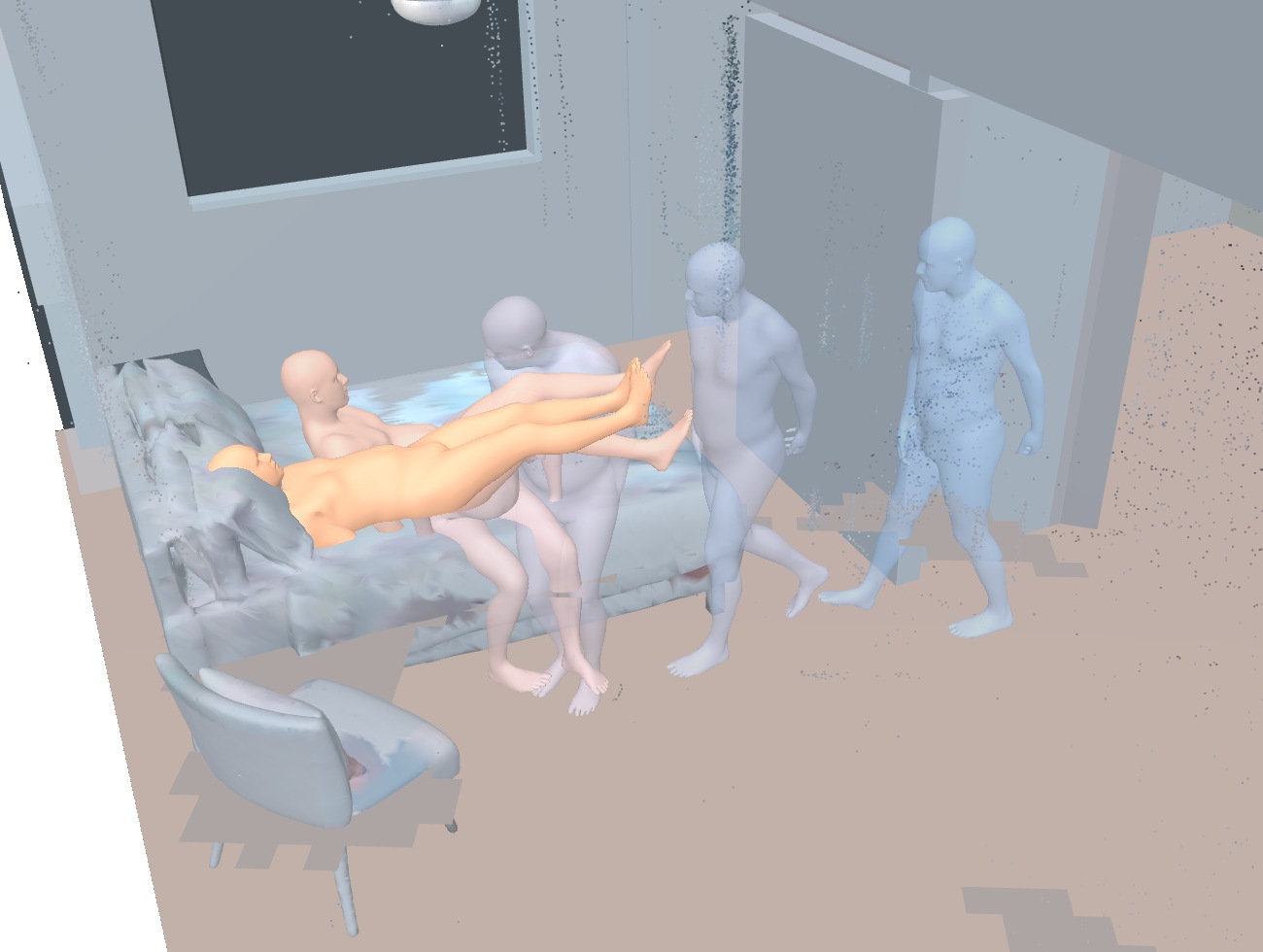}\hfill\null \\
    \toprule
    GT &
    \textit{The person is standing and slightly leaning forward towards the bathroom sink with his right hand holding the surface of the sink and then leaning further using his left hand he opens the bathroom sink cabinet and drawer.} &
    \textit{The person is walking in the bedroom. The person turns to the left and sits on the bed then lies on the bed.} \\
    \midrule
    Ego4o &
    The person is \good{leaning forward while standing} in the \bad{bedroom} as he \good{opens and closes the drawer using his left hand}, then \bad{opens and closes the drawer on the other side of the counter using his right hand}. &
    The person is \good{walking in the bedroom}, then he \bad{turns right} and \good{sits on the bed} with both feet on the floor. \\
    \addlinespace[1pt]
    Ours + DPO &
    The person is \good{leaning forward while standing in front of the bathroom sink} as he \good{opens and closes the bathroom drawer with his left hand}, and then straightens up. The person then slightly leans to the left as he holds on the bathroom drawer with his right hand. &
    The person is \good{walking forward in the bedroom}, then she \good{turns to her left and sits on the bed}. The person \good{lies down on the bed}, then she leans forward as she sits on the bed with both hands on the bed. \\
    \addlinespace[1pt]
    Ours + CAP DPO &
    The person is \good{leaning forward while standing in front of the bathroom sink} as he \good{opens and closes the bathroom drawer using his left hand}. &
    The person is \good{walking forward in the bedroom}, then she \good{turns to her left and sits on the bed}. \\
    \bottomrule
  \end{tabularx}
  \caption{Qualitative comparison on two static-scene atomic-action windows. Body poses are shown from early (blue) to late (orange).
  Phrases consistent with the ground truth are shown in \good{green}, contradictions in \bad{red}; uncoloured phrases are not covered by the ground truth.}
  \label{fig:qualitative}
\end{figure*}

We present qualitative results in \cref{fig:qualitative}, the supplementary material \cref{sec:qualitative_res_suppl}, and the accompanying video. \Cref{fig:qualitative} shows that \projname{} generates captions that closely describe the interaction between body motion and the environment, identifying relevant rooms, furniture, and motion characteristics.
It grounds actions in scene context, interpreting arm movements near a drawer as opening and closing it.
Standard DPO increases coverage by producing longer captions, while CAP DPO mitigates this tendency, yielding concise, precise descriptions without omitting key details.

\subsection{Ablation Studies}\label{sec:ablation_study}
\begin{table}[t]
  \centering
  \caption{Scene encoder ablations show that each component improves the model's performance. No DPO was used. Separate 5-way judge call.
  % $^*$ denotes a 95\% recording-clustered confidence interval excluding zero.
  }
  \label{tab:ablation}
  \small
  \setlength{\tabcolsep}{6pt}
  \resizebox{\linewidth}{!}{%
  \begin{tabular}{@{}lccc@{}}
    \toprule
    Model & Judge$\uparrow$ & CIDEr$\uparrow$ & BERT-F1$\uparrow$ \\
    \midrule
    Ours (full)                 & 5.80            & 0.444             & 0.336 \\
    \midrule
    \quad w/o environment       & $-1.38$     & $-$0.080          & $-$0.040 \\
    \quad w/o motion-environment enc.   & $-0.13$    & $-$0.027          & $-$0.010 \\
    \quad w/o temporal slices   & $-0.12$    & $-$0.010          & $-$0.004 \\
    \quad w/o geometric bias    & $-0.10$     & $-$0.020          & $-$0.007 \\
    \bottomrule
  \end{tabular}
  }
\end{table}

\begin{table*}[t]
  \centering
\caption{Ablation of CAP DPO. CAP improves language scores and correctness, and reduces claims that contradict the human annotations (Contr., per caption), added actions that the annotations neither support nor contradict (Unv.\ act., per caption), and motion claims refuted by the body kinematics (Refuted, \% of checked claims). Results from a separate judge call with the three variants.}
  \label{tab:ablation_dpo}
  \setlength{\tabcolsep}{4pt}
  \resizebox{0.9\linewidth}{!}{%
  
  \begin{tabular}{@{}l ccc ccc cc c@{}}
    \toprule
    & \multicolumn{3}{c}{Language} & \multicolumn{3}{c}{LLM judge} & \multicolumn{2}{c}{Claim audit} & Kinematic \\
    \cmidrule(lr){2-4}\cmidrule(lr){5-7}\cmidrule(lr){8-9}\cmidrule(l){10-10}
    Method & BERT-F1$\uparrow$ & CIDEr$\uparrow$ & \#Words
           & Overall$\uparrow$ & Correctness$\uparrow$ & Coverage$\uparrow$
           & Contr.$\downarrow$ & Unv.\,act.$\downarrow$ & Refuted$\downarrow$ \\
    \midrule
    \projname{}     & \textbf{0.340} & \textbf{0.457} & 22.6
                    & \underline{5.66} & \textbf{3.80} & 3.27
                    & \textbf{0.462} & \textbf{0.24} & \textbf{5.8\%} \\
    \midrule
    \quad w/o CAP   & 0.332 & 0.417 & 28.3
                    & \textbf{5.93} & \underline{3.69} & \textbf{3.58}
                    & 0.537 & 0.38 & 7.0\% \\
    \quad w/o DPO   & \underline{0.336} & \underline{0.444} & 25.6
                    & 5.55 & 3.59 & \underline{3.36}
                    & \underline{0.521} & \underline{0.32} & \underline{6.8\%} \\
    \bottomrule
  \end{tabular}
  }
\end{table*}

We evaluate the contribution of each component in \cref{tab:ablation}.
Replacing the motion-environment encoder with a standard encoder, which appends joint positions over time as points to the scene scan and reads out tokens using learned global queries, reduces Judge by 0.13, CIDEr by 0.027, and BERT-F1 by 0.010.
This highlights the benefit of explicitly modeling motion-environment interactions.

Using a single temporal slice instead of multiple slices reduces Judge score by 0.12, showing the importance of preserving when and where motion occurs in the environment.

Geometry-biased attention further improves performance by encouraging attention to nearby scene elements.
Removing this bias reduces language metrics and Judge score by 0.10.
As shown in Suppl. \cref{fig:attn_geometry_bias}, without this bias, query tokens may attend to points and objects far from the corresponding body part, potentially introducing irrelevant context.
Removing environment tokens causes the largest performance drop across all metrics: 1.38 in Judge, 0.080 in CIDEr, and 0.040 in BERT-F1.
This underscores the importance of scene context for grounded motion narration.

\subsection{Preference Optimization}\label{sec:res_pref_opti}
We investigate the effects of CAP DPO in \cref{tab:ablation_dpo}.
\projname{} utilizing CAP achieves the highest BERT-F1, CIDEr, and LLM-judged correctness among the variants.
Compared with no DPO, standard DPO increases the overall judge score by 0.38 and coverage by 0.22, but produces longer captions (+2.7 words) with more repetitions, clauses, and motion verbs (Suppl. \cref{tab:caption_stats}).
These gains come with lower language-metric scores and more unsupported content: contradicting claims with the ground truth increase from 0.521 to 0.537 per caption, and unverifiable added actions increase from 0.32 to 0.38 per caption, see details in \cref{sec:supp_hallucination}.
The percentage of verifiable motion claims refuted by body kinematics also increases from 6.8\% to 7.0\%.
Qualitative inspection suggests that some additional clauses contain plausible but unsupported details that the judge cannot readily refute.

CAP DPO mitigates this drift and produces shorter and more precise captions.
Compared with standard DPO, it improves CIDEr by 9.6\% and correctness by 0.11, while reducing contradictions by 14.0\%, unverifiable actions by 36.8\%, and kinematically refuted claims from 7.0\% to 5.8\%.
Although its shorter captions receive lower coverage and overall judge scores, human annotators slightly prefer CAP DPO in both overall rating and mean rank (\cref{tab:human_evaluation_metrics}).
These results support claim-accounted pair selection as a means of improving caption precision and reducing unsupported content, rather than maximizing judge scores through broader coverage.
Further results are provided in \cref{sec:additional_ablation_studies_supp}.

%% file: sec/05_discussion.tex
\section{Discussion}
\label{sec:discussion}
Our results suggest that explicit motion-environment grounding can compensate for the absence of online egocentric video.
Video-based baselines receive richer online observations, including dynamic visual details, whereas \projname{} receives only body motion and relies on a previously acquired static point cloud for scene context.
Nevertheless, it exceeds or matches these baselines on static-scene captioning.
Removing scene input degrades performance, and the ablation without the motion-environment encoder shows that explicitly modeling motion-environment interactions provides benefits beyond access to scene context alone.

\projname{} is particularly strong at describing leg motion (\cref{sec:quantitative_results_supp}), which is often occluded or outside the egocentric camera's field of view.
This highlights the benefits point clouds may have over FOV-limited video-based approaches for motion-environment understanding and offers a promising basis for wearable assistance in known environments when online video is unavailable or undesirable.

Without access to online videos, \projname{} focuses on static motion-environment interactions. 
It performs well on captions that describe motion in a static environment and were not rewritten, outperforming Ego4o by 0.29 in judge score (Suppl. \cref{tab:rewrite_ablation}).
Its slightly lower performance on captions requiring rewriting reflects a harder setting.
Although the references are rewritten to focus on static interactions, the underlying activities can still involve dynamic details that are ambiguous from motion and a static scan alone.
Errors include confusing picking up an object with placing hands on a table, or interacting with a pot or pan with operating the stove.
Static scans cannot reveal currently manipulated objects or subsequent scene changes, whereas video-based methods can observe these cues directly.
Retaining the rewritten captions makes the evaluation conservative rather than restricting it to interactions fully observable by \projname{}.
Its stronger performance on naturally static interactions therefore highlights its ability to understand motion--environment interactions, while the rewritten subset exposes the limitations of relying on previously acquired scene context.

Future work could investigate complementary wearable sensing modalities, including IMUs~\cite{viband}, microphones~\cite{mollyn2022samosa}, electromagnetic sensing~\cite{laput2015sense}, EMG~\cite{salter2024emg2pose}, and tactile sensors~\cite{luo2021learning} to extend motion and scene context with object interactions that are ambiguous from body motion alone. 
Integrating such cues could extend environment-aware motion understanding to dynamic-object interactions while retaining operation without online video.

%% file: sec/06_conclusion.tex
\section{Conclusion}
\label{sec:conclusion}
We presented \projname{}, a method for environment-aware motion captioning that replaces online egocentric video with a static, pre-scanned 3D scene.
On Nymeria, \projname{} outperforms video-based baselines in static environment-aware motion captioning, achieving higher overall LLM-judge scores, language metrics, and human ratings without online egocentric video.
Its motion-environment encoder anchors motion-conditioned queries in the scene, capturing what each body part does and where.
Claim-accounted pair selection in DPO increases correctness by 0.21 over training without DPO and reduces unsupported claims.

These results show that body motion and a one-time scan can support accurate narration of motion--environment interactions in static scenes.

\section{LLM Usage Statement}
This work utilized LLMs (Claude Code and ChatGPT) to accelerate code development, helping to replicate baselines, run experiments, and refine figures, text, and sentences.
Further, self-hosted LLMs (Gemma 4 and Qwen3) served as judges for preference-pair selection and evaluation.

%% file: sec/X_suppl.tex
\clearpage
\setcounter{page}{1}
\maketitlesupplementary
\section{Additional Results}
To further analyze the performance of \projname{}, we present additional qualitative and quantitative results in the following sections.
In \Cref{sec:qualitative_res_suppl}, we discuss qualitative examples.
We report results by caption type and extend the language and judge metrics with rule-based metrics that match generated captions against verifiable kinematic claims and scene grounding in \cref{sec:rule_based_supp,sec:supp_hallucination}.
Statistics about the generated captions are reported in \cref{sec:caption_statistics}.
We also provide ablations on the number of training pairs in DPO (\cref{sec:supp_dpo_pairs}), claim-accounted pair selection (\cref{sec:claim_accounting_supp}), and input modalities (\cref{sec:input_modalities_supp}).
Finally, we examine the point cloud features (\cref{sec:pc_features_supp}) and motion-environment encoder (\cref{sec:scene_encoder_components_supp}).

\begin{table*}[t]
  \centering
   \caption{Language metrics for motion description on the Nymeria test set. \projname{} gets the highest scores on BERT, CIDEr, and ROUGE.
  \#Words is the mean caption length; the ground-truth captions average 27.6 words.
  Video-free methods require no egocentric video at inference time.
  Best results are in \textbf{bold}, second best are \underline{underlined}.
  $^{*}$ marks values that differ significantly from \projname{} (ours) ($95\%$ interval of a paired bootstrap over the $166$ test recordings ($5{,}000$ resamples) excludes zero). 
  % Not adjusted for multiple comparisons.
  }
  \label{tab:language_metrics_supp}
  \setlength{\tabcolsep}{4pt}
  \begin{tabular}{@{}lcccccc c@{}}
    \toprule
    Method & Video-free & BERT-F1 $\uparrow$ & CIDEr $\uparrow$ & BLEU-1 $\uparrow$ & BLEU-4 $\uparrow$ & ROUGE-L $\uparrow$ & \#Words \\
    \midrule
    Qwen3-VL                     & \xmark & 0.188\rlap{$^{*}$} & 0.105\rlap{$^{*}$} & 0.308\rlap{$^{*}$} & 0.070\rlap{$^{*}$} & 0.278\rlap{$^{*}$} & 22.8 \\
    Ego4o                        & \xmark & 0.321\rlap{$^{*}$} & 0.434 & 0.459 & 0.185 & 0.409\rlap{$^{*}$} & 29.8 \\
    Ego3DLM                      & \xmark & 0.293\rlap{$^{*}$} & 0.397\rlap{$^{*}$} & 0.471\rlap{$^{*}$} & 0.176\rlap{$^{*}$} & 0.394\rlap{$^{*}$} & 27.1 \\
    \midrule
    \projname{} (ours)           & \cmark & \textbf{0.340} & \textbf{0.457} & 0.451 & 0.186 & \textbf{0.417} & 22.6 \\
    \quad w/o CAP                & \cmark & 0.332\rlap{$^{*}$} & 0.417\rlap{$^{*}$} & \underline{0.489}\rlap{$^{*}$} & \underline{0.192} & 0.405\rlap{$^{*}$} & 28.3 \\
    \quad w/o DPO                & \cmark & \underline{0.336}\rlap{$^{*}$} & \underline{0.444}\rlap{$^{*}$} & \textbf{0.494}\rlap{$^{*}$} & \textbf{0.202}\rlap{$^{*}$} & \underline{0.415}\rlap{$^{*}$} & 25.6 \\
    \bottomrule
  \end{tabular}%
\end{table*}

\begin{table*}[t]
  \centering
  \caption{LLM-judge evaluation on the Nymeria test set.
  Overall is rated on a 1--10 scale and correctness, coverage, and specificity on a 1--5 scale.
  Mean rank is computed over the jointly ranked candidates.
  Best results are in \textbf{bold}, second best are \underline{underlined}.
  $^{*}$ marks values that differ significantly from \projname{} (ours) ($95\%$ interval of a paired bootstrap over the $166$ test recordings ($5{,}000$ resamples) excludes zero). Not adjusted for multiple comparisons. Separate 6-way judge call.}
  \label{tab:judge_metrics_supp}
  \begin{tabular}{@{}lcccccc@{}}
    \toprule
    Method & Video-free & Overall$\uparrow$ & Mean rank$\downarrow$ & Correctness$\uparrow$ & Coverage$\uparrow$ & Specificity$\uparrow$ \\
    \midrule
    Qwen3-VL                     & \xmark & 3.37\rlap{$^{*}$} & 3.46\rlap{$^{*}$} & 2.39\rlap{$^{*}$} & 2.21\rlap{$^{*}$} & 3.56\rlap{$^{*}$} \\
    Ego4o                        & \xmark & 5.78\rlap{$^{*}$} & 2.31\rlap{$^{*}$} & 3.67\rlap{$^{*}$} & \underline{3.50}\rlap{$^{*}$} & \underline{3.98}\rlap{$^{*}$} \\
    Ego3DLM                      & \xmark & 5.36\rlap{$^{*}$} & 2.51\rlap{$^{*}$} & 3.44\rlap{$^{*}$} & 3.33 & 3.94\rlap{$^{*}$} \\
    \midrule
    \projname{} (ours)           & \cmark & \underline{5.90} & \underline{2.20} & \textbf{3.97} & 3.38 & 3.79 \\
    \quad w/o CAP                & \cmark & \textbf{6.13}\rlap{$^{*}$} & \textbf{2.04}\rlap{$^{*}$} & \underline{3.88}\rlap{$^{*}$} & \textbf{3.65}\rlap{$^{*}$} & \textbf{4.01}\rlap{$^{*}$} \\
    \quad w/o DPO                & \cmark & 5.80\rlap{$^{*}$} & 2.25\rlap{$^{*}$} & 3.79\rlap{$^{*}$} & 3.46\rlap{$^{*}$} & 3.90\rlap{$^{*}$} \\
    \bottomrule
  \end{tabular}%
\end{table*}

\subsection{Qualitative Results}\label{sec:qualitative_res_suppl}
\begin{figure*}[p]
  \centering
  \scriptsize
  \renewcommand{\arraystretch}{1.0}
  \begin{tabularx}{\textwidth}{@{}>{\bfseries}l@{\hspace{4pt}}X@{\hspace{8pt}}X@{}}
    % ---------------------------------------------------------------- pair 1
    & \includegraphics[width=\linewidth]{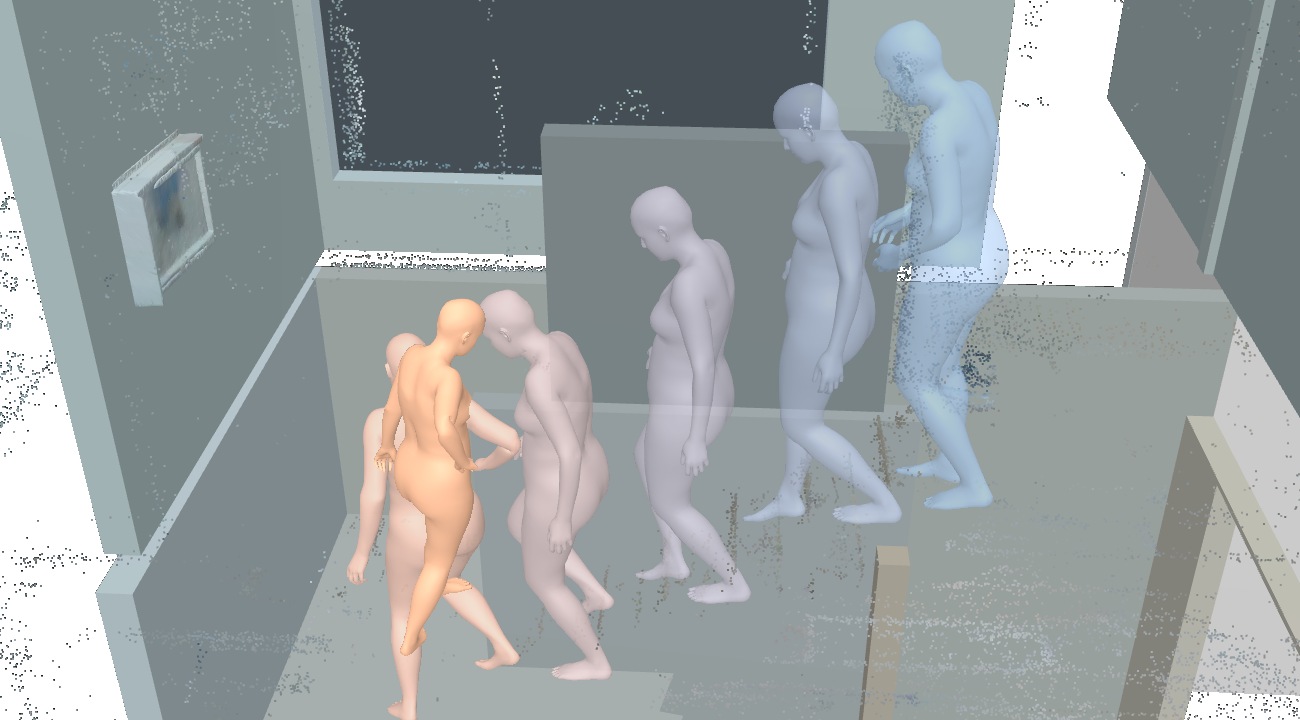}
    & \includegraphics[width=\linewidth]{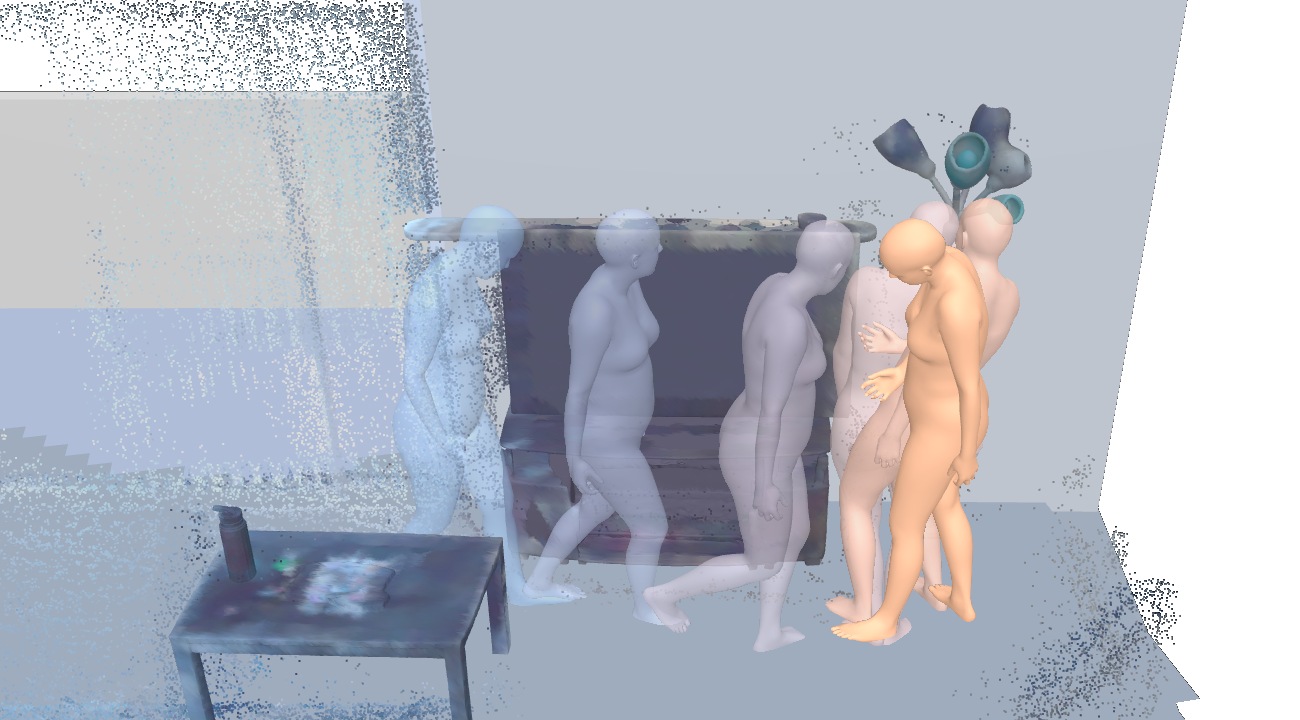} \\
    \toprule
    GT &
    \textit{The person walks down the stairs, holding on to the handrail with her right hand, and turns to the right on the middle landing as she continues walking.} &
    \textit{The person is walking in the living area towards the television, turns to the left, slight squat and then straightens while touching the back of the television with her right hand.} \\
    \midrule
    Qwen3-VL &
    The person is \good{descending a staircase}, moving forward in an arc while \bad{swinging their left and right hands for balance}. &
    The person \good{walks forward toward a TV stand}, turns around, \bad{and walks back} while holding an object in their right hand. \\
    Ego4o &
    The person is \good{walking down the stairs while holding the handrails with her right hand}, and then she \bad{turns to her left} as she \good{continues to walk down the stairs}. &
    The person is \good{walking} in the \bad{bedroom}, then she \bad{turns right} and pauses as she looks at the lamp. \\
    Ego3DLM &
    The person is \good{walking down the stairs with her right hand on the handrail} while \bad{her left hand} holds onto the handrail. The person then \good{turns to her right as she continues to walk down the stairs}. &
    The person is \good{walking forward} in the \bad{bedroom}, and then he \good{turns to his left} before standing. \\
    \midrule
    \projname{} (ours) &
    The person is \good{walking down the stairs while holding onto the handrail with her right hand}. &
    The person is \good{walking in the living area}, \good{turns to her left} and walks forward. \\
    \quad w/o CAP &
    The person is \good{walking down the stairs while holding onto the handrail with her right hand}. The person then \good{turns to her right and walks down the stairs}. &
    The person is \good{walking in the living area}, \good{turns to her left} and walks forward. The person then stops walking and leans forward as she looks at \good{the television}. \\
    \quad w/o DPO &
    The person is \good{walking down the stairs while holding onto the handrail with her right hand}. &
    The person is \good{walking in the living area}, \good{turns to the left} and walks forward. The person then stops walking and leans forward to look at \good{the television}. \\
    \bottomrule
    \addlinespace[8pt]
    % ---------------------------------------------------------------- pair 2
    & \includegraphics[width=\linewidth]{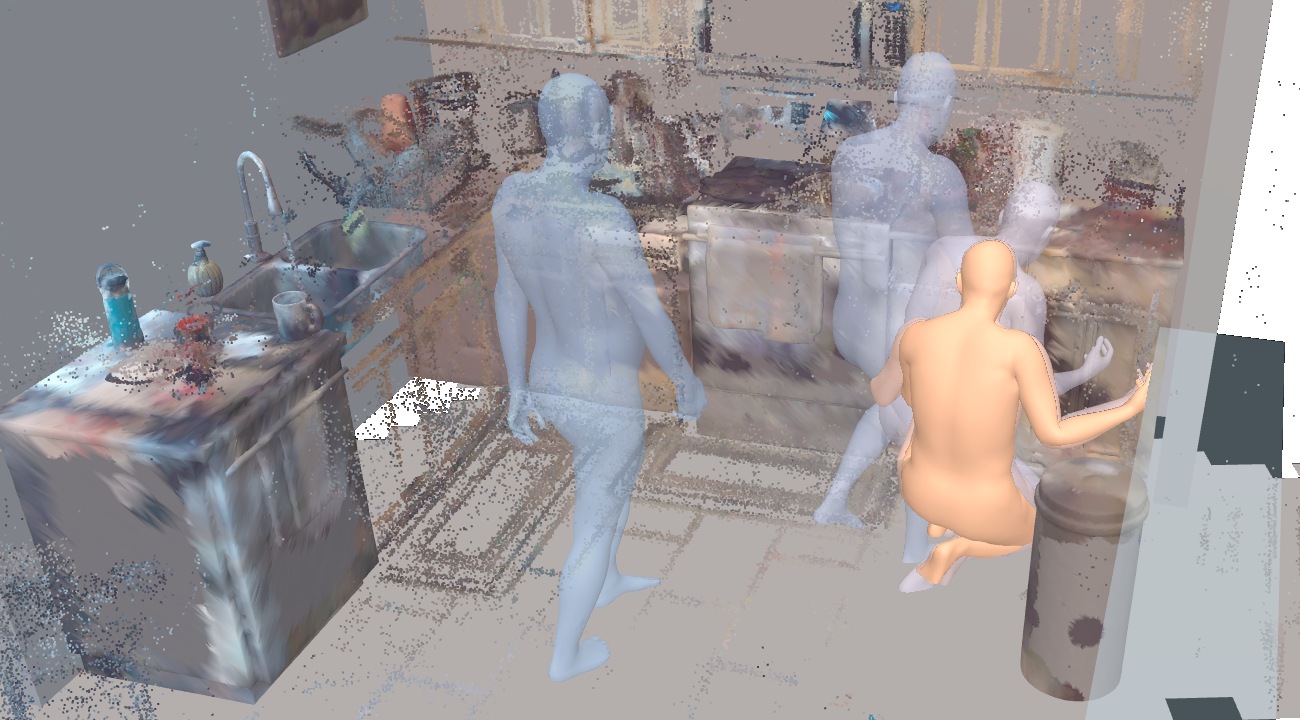}
    & \includegraphics[width=\linewidth]{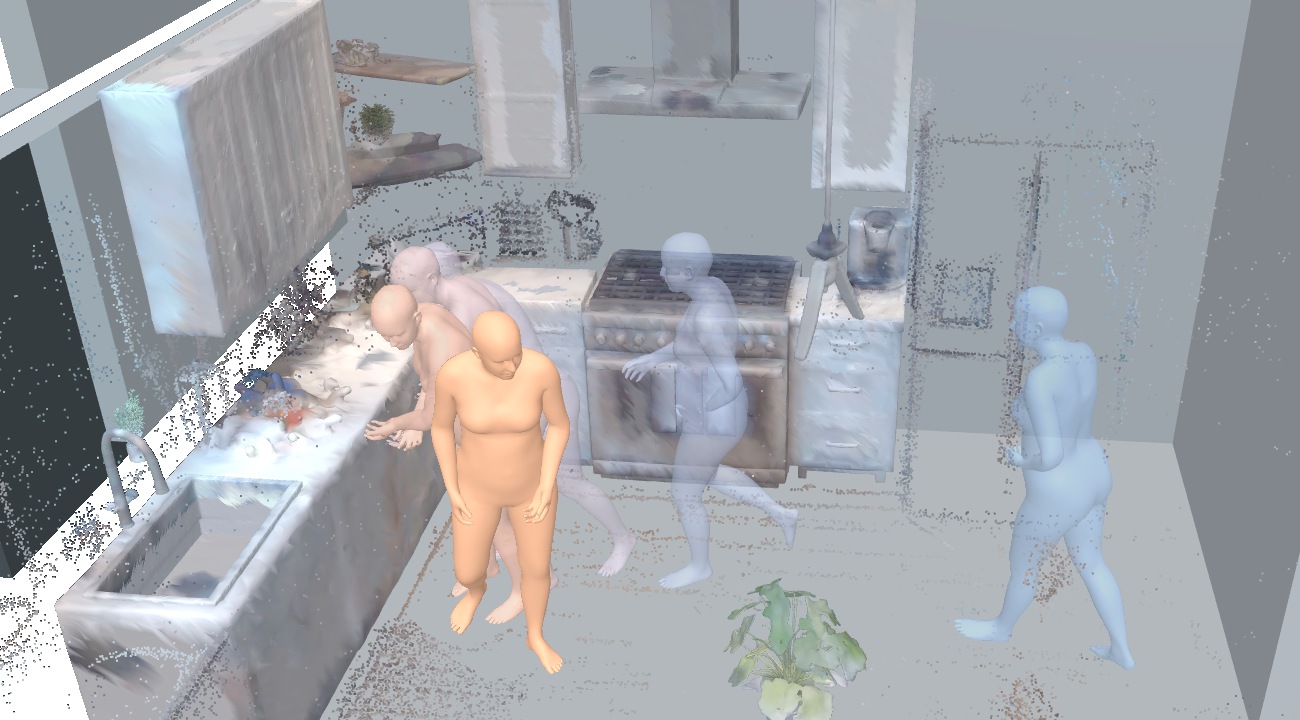} \\
    \toprule
    GT &
    \textit{The person is walking towards the kitchen cabinet, then crouches down to open the kitchen cabinet with his right hand while opening and closing the kitchen drawer with his left hand.} &
    \textit{The person stops from running, leans forward in the kitchen, opens and closes the upper drawer of the countertop with her right hand. The person then opens and closes another upper drawer of the countertop with her left hand. After that, the person turns around and walks towards the kitchen island.} \\
    \midrule
    Qwen3-VL &
    The person walks to the right, \bad{sits down on the floor, and then climbs up onto the kitchen counter}. &
    The person walks forward holding something with both hands, then \bad{walks backward} while still holding it, and finally walks back to the right. \\
    Ego4o &
    The person is \good{walking in the kitchen}, then he \good{crouches} as he opens and closes the drawer with his right hand while \bad{his left hand is resting on the countertop}. &
    The person is \good{walking in the kitchen}, \bad{then she turns right} and pauses as she \good{opens and closes the drawer with her right hand}. The person \good{turns left and walks towards the kitchen island}. \\
    Ego3DLM &
    The person is \good{walking in the kitchen}, stops walking in front of the kitchen sink, bends her body forward, \bad{opens the kitchen cabinet with her left hand} and then she is about to crouch down. &
    The person is \good{walking towards the kitchen counter, stops, leans forward to open and close the drawer with his right hand} and then \bad{opens the kitchen cabinet with both of his hands}. The person then turns to the left and walks \bad{towards the dishwasher}. \\
    \midrule
    \projname{} (ours) &
    The person is \good{walking in the kitchen}, then he turns to his right and \good{squats} as he opens and closes the kitchen cabinet with his \bad{left hand}. &
    The person is \good{walking in the kitchen}, then she turns left and walks forward. The person \good{stops walking, bends over to open and close a kitchen drawer with her right hand}, and then she straightens up her body. \\
    \quad w/o CAP &
    The person is \good{walking in the kitchen}, then he bends forward as he \good{opens and closes the kitchen cabinet} \bad{with his left hand}. The person then \good{crouches down to open another kitchen cabinet with his right hand}. &
    The person is \good{walking in the kitchen}, then she turns left and walks forward. Afterwards, the person \good{stops walking, bends over to open and close a kitchen drawer with her right hand}, and then \good{opens another kitchen drawer with her left hand}. \\
    \quad w/o DPO &
    The person is \good{walking in the kitchen}, then he \good{crouches down to open and close the kitchen cabinet} \bad{with his left hand}. The person then \good{opens another kitchen cabinet with his right hand}. &
    The person is \good{walking in the kitchen}, then she turns left and \good{walks towards the countertop}. The person \good{opens and closes the drawer with her right hand}, then she bends over to \good{open another drawer with her left hand}. \\
    \bottomrule
  \end{tabularx}
  \caption{Additional qualitative results on static-scene atomic-action windows. Body poses are shown from early (blue) to late (orange).
  Phrases consistent with the ground truth are shown in \good{green}, contradictions in \bad{red}; uncoloured phrases are not covered by the ground truth.}
  \label{fig:supp_qualitative}
\end{figure*}

Further qualitative results are shown in \Cref{fig:supp_qualitative} and the accompanying video.
\projname{} often achieves the highest accuracy in identifying the room and correctly describes the motion within it.
Without CAP, standard DPO increases caption length, sometimes leading to repetitions.
With CAP, \projname{} avoids these repetitions and produces short, correct captions.
These results suggest that static point clouds are sufficient for environment-aware motion understanding.
However, by design, \projname{} cannot identify dynamic objects or handheld items.

% preamble (same as main figure): \usepackage{xcolor,tabularx,booktabs,graphicx}
% \definecolor{goodc}{HTML}{1E8449} \definecolor{badc}{HTML}{C0392B}
% \newcommand{\good}[1]{\textcolor{goodc}{#1}} \newcommand{\bad}[1]{\textcolor{badc}{#1}}

\subsection{Geometry-biased attention}
\begin{figure*}[t]
    \centering
    \begin{subfigure}[t]{0.49\linewidth}
        \centering
        \includegraphics[width=\linewidth]{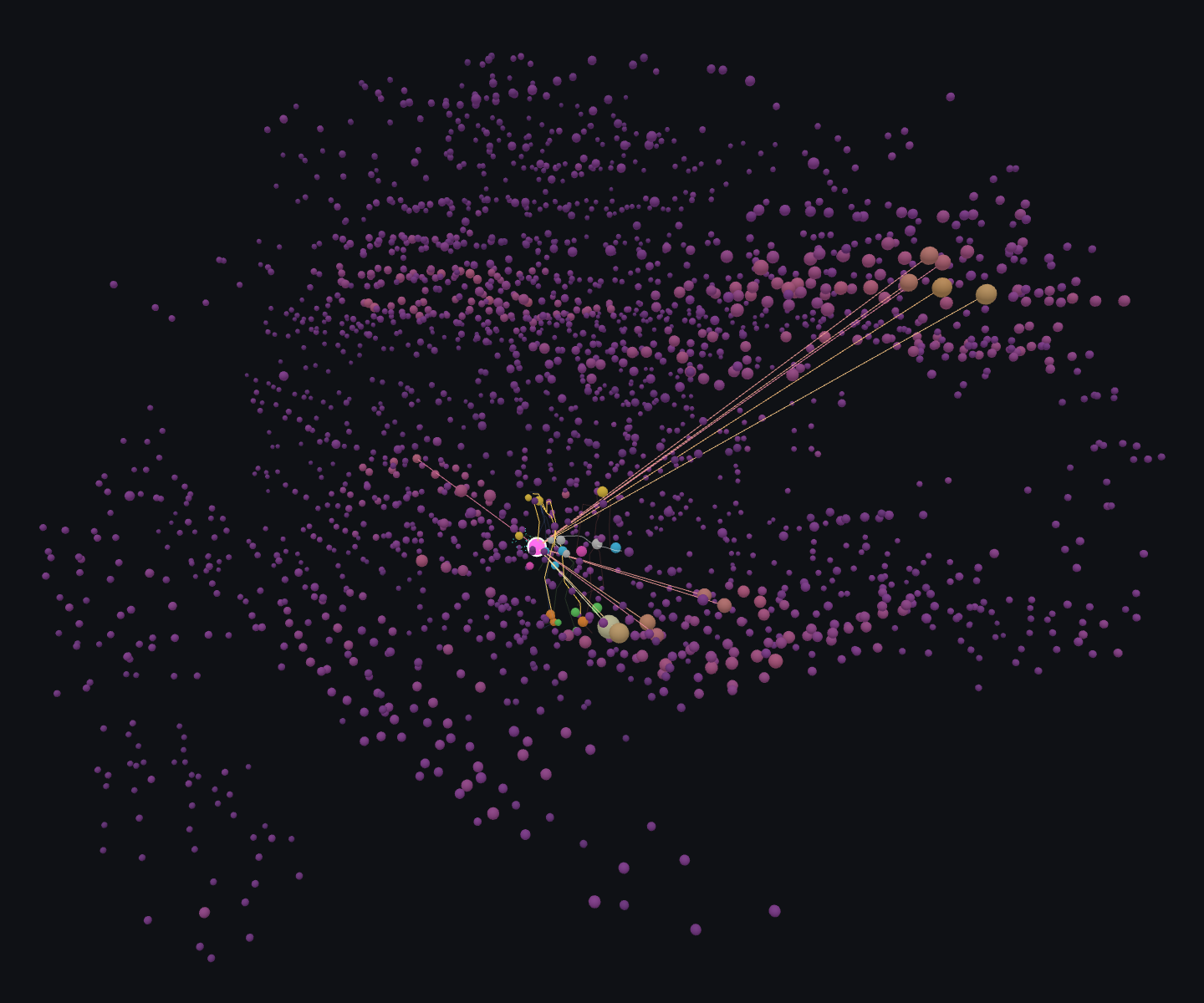}
        \caption{Content-only attention}
        \label{fig:attn_content_only}
    \end{subfigure}\hfill
    \begin{subfigure}[t]{0.49\linewidth}
        \centering
        \includegraphics[width=\linewidth]{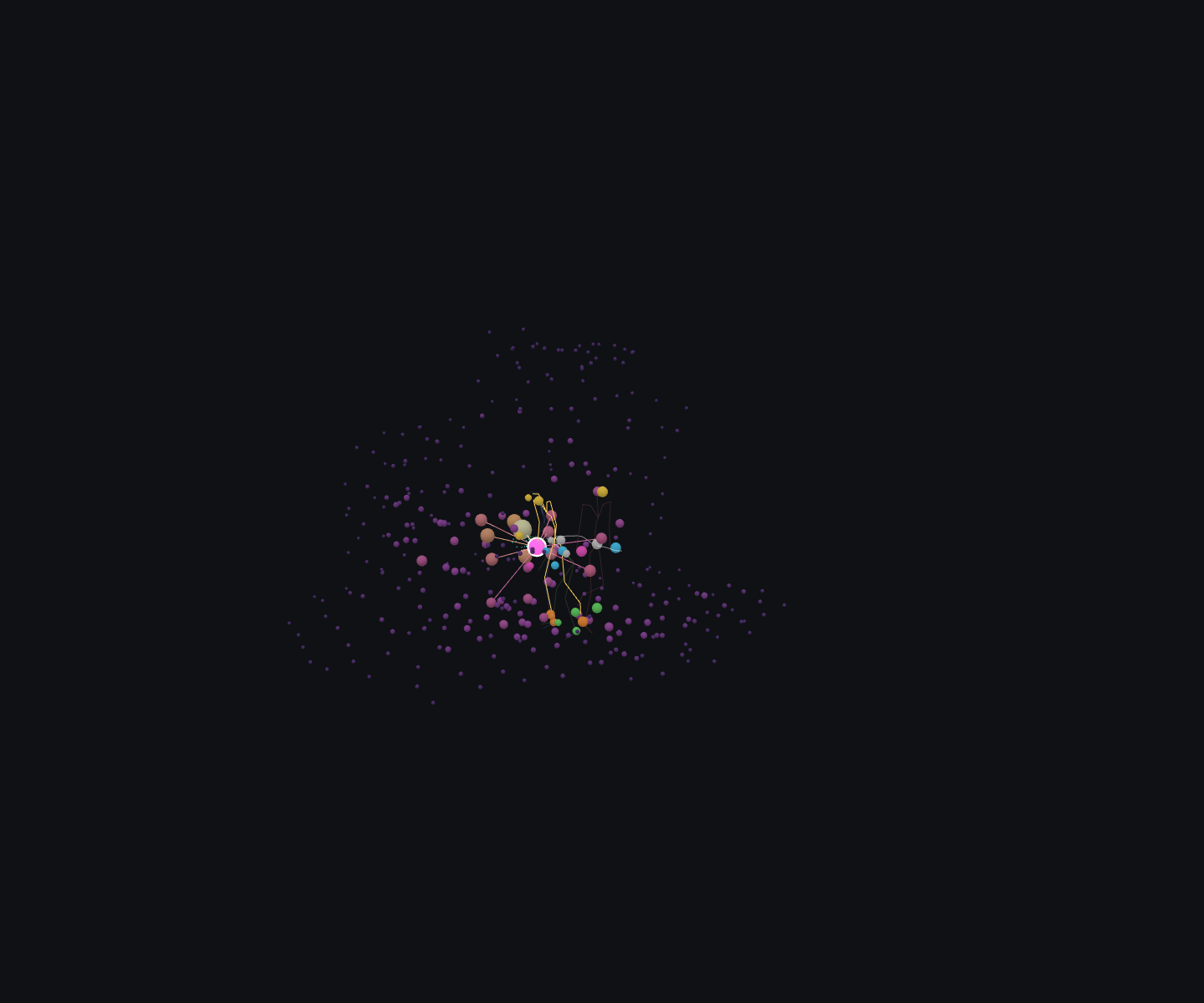}
        \caption{Geometry-biased attention}
        \label{fig:attn_geometry_biased}
    \end{subfigure}
    \caption{Geometry-biased attention narrows the attention from the whole scene to an area around the movement, removing focus from objects further away and less relevant for the interaction. Here visualized for the right hand. Brighter points mean higher attention scores. The lines show the 12 highest attention points.}
    \label{fig:attn_geometry_bias}
\end{figure*}

\Cref{fig:attn_geometry_bias} shows the qualitative effect of geometry-biased attention.
When visualizing the attention weights between the wrist body anchor and the environment, we see that content-only attention (with geometry-biased attention disabled) attends to many nearby points, especially those at hip height, but also to points farther away, in a different room on a different floor.
When using geometry-biased attention, we see the attention focus narrow down on nearby points in the proximity of the hand.

\section{Additional Quantitative Results}      % NEW → becomes B
\subsection{Quantitative Results}\label{sec:quantitative_results_supp}
We provide extended tables of language and judge metrics in \cref{tab:language_metrics_supp,tab:judge_metrics_supp}.
Further, to quantify the statistical significance of the differences between \projname{} and the other methods, we compare \projname{} with each of them on the same test windows and compute the $95\%$ confidence interval of the difference in every metric with a paired bootstrap over the $166$ test recordings ($5{,}000$ resamples), since windows of the same recording may not be independent.
Although the metric-score gains are sometimes modest, \projname{} outperforms the baselines and ablations with statistically significant improvements on most metrics.
Because CAP favors shorter captions to improve correctness, \projname{} achieves lower BLEU-1 and BLEU-4 scores owing to the brevity penalty, but higher BERT-F1, CIDEr, and ROUGE-L scores.
These results further support the benefits of \projname{}'s static-scene point cloud input and CAP-based preference optimization.
For static environment-aware motion captioning, our findings suggest that a tight integration of motion and environment information is sufficient, without requiring video input at inference time.

Nymeria provides different caption types, all focused on short 3--$5$\,s windows.
Atomic-action captions describe the current activity in the context of the environment, body-posture captions the current body pose, hands/arms captions the hand and arm movements including handheld and portable objects, and legs/feet captions the movement and placement of the legs and feet.
Video-based methods (Ego4o, Ego3DLM, Qwen3-VL) benefit from what the egocentric fisheye camera sees, which is mainly the hands, the objects they hold, and the area in front of the person, whereas the legs are often outside the field of view of the smart glasses.
\projname{} only uses a static point cloud that provides a complete 3D view of the environment and therefore broad scene context, but it contains no dynamic objects or handheld items.
The results per caption type (\cref{tab:judge_atomic,tab:judge_posture,tab:judge_arms,tab:judge_legs}) reflect this division.
\projname{} is strongest on legs/feet, with an overall judge score of $6.44$ against $5.67$ for Ego4o and $5.58$ for Ego3DLM.
All baselines also receive the body motion, so the leg motion is available to them, yet their captions appear to be driven mainly by the video, which rarely shows the legs.
This makes these models fall back on more generic captions. Only $14\%$ of Ego4o's legs/feet captions are unique, against $48\%$ for \projname{}, which relates the motion of each body part to the floor and the surrounding scene.
Ego4o does well whenever the hands handle an object.
Hands/arms is the one caption type for which a video-based method is ahead on judge scores (5.8 vs. 5.5).
On the $43\%$ of references that describe object handling, Ego4o scores $5.64$ against $5.10$ for \projname{}, while on the remaining ones the \projname{} performs similarly.
The video reveals which object is held and what is done with it, whereas \projname{} has to infer the interaction from the arm motion and the static scan and occasionally names a plausible but wrong object.
This gap therefore reflects the input rather than the model.
On atomic actions and body posture, \projname{} performs similarly to Ego4o, the best video-based method,  in the overall judge score ($5.78$ against $5.70$, and $6.12$ against $6.12$) and has the highest correctness on both.

\projname{} also achieves accurate scene grounding from the point cloud, misidentifying the room in only $4$--$5\%$ of atomic-action windows, compared with $7$--$11\%$ for video-based methods (\cref{tab:drift_metrics}).
This advantage reflects the point cloud's scene-wide coverage, independent of the camera viewpoint.
However, access to a static scan alone is not sufficient. Ego3DLM~\cite{bae2026ego3dlm} also conditions on the environment but performs slightly worse than \projname{} across all four caption types.
It compresses the point cloud into $32$ learned query embeddings that are not conditioned on body motion, leaving the language model to infer motion-environment interactions and identify the relevant scene regions.
In contrast, \projname{} explicitly models these interactions through motion-conditioned queries anchored at body parts that attend to the surrounding scene.
Removing this motion-environment encoder reduces the judge score by $0.13$ (\cref{tab:ablation}).
Taken together, these results suggest that static scans and online video provide complementary information: scans offer scene-wide, viewpoint-independent context for whole-body and lower-body motion and scene grounding, while video captures handheld and dynamic objects within view.
Beyond these input and architectural choices, CAP consistently improves correctness over standard DPO across all caption types.

\begin{table*}[t]
  \centering
  \caption{LLM-judge evaluation and language metrics on the \emph{atomic actions} windows of the Nymeria test set.
  Overall is rated on a 1--10 scale and correctness, coverage and specificity on a 1--5 scale; mean rank is computed over the 6 jointly ranked candidates.
  Best results are in \textbf{bold}, second best are \underline{underlined}.}
  \label{tab:judge_atomic}
  \resizebox{\linewidth}{!}{%
  \begin{tabular}{@{}lc ccccc ccccc@{}}
    \toprule
    & & \multicolumn{5}{c}{LLM judge} & \multicolumn{5}{c}{Language metrics} \\
    \cmidrule(lr){3-7}\cmidrule(l){8-12}
    Method & Video-free & Overall$\uparrow$ & Mean rank$\downarrow$ & Correctness$\uparrow$ & Coverage$\uparrow$ & Specificity$\uparrow$ & BERT-F1$\uparrow$ & CIDEr$\uparrow$ & BLEU-1$\uparrow$ & BLEU-4$\uparrow$ & ROUGE-L$\uparrow$ \\
    \midrule
    Qwen3-VL                       & \xmark & 3.26 & 3.65 & 2.42 & 2.14 & 3.43 & 0.156 & 0.074 & 0.286 & 0.068 & 0.276 \\
    Ego4o                          & \xmark & 5.70 & 2.42 & 3.59 & \underline{3.56} & \textbf{4.07} & 0.283 & 0.309 & 0.503 & \underline{0.211} & 0.419 \\
    Ego3DLM                        & \xmark & 5.33 & 2.60 & 3.38 & 3.42 & \underline{4.04} & 0.262 & 0.287 & 0.501 & 0.195 & 0.403 \\
    \midrule
    \projname{} (ours)             & \cmark & \underline{5.78} & \underline{2.31} & \textbf{4.06} & 3.28 & 3.72 & \textbf{0.313} & \textbf{0.338} & 0.443 & 0.193 & \underline{0.425} \\
    \quad w/o CAP                  & \cmark & \textbf{6.08} & \textbf{2.10} & \underline{3.93} & \textbf{3.62} & 3.95 & 0.310 & \underline{0.333} & \textbf{0.528} & \textbf{0.218} & 0.417 \\
    \quad w/o DPO                  & \cmark & 5.70 & 2.34 & 3.83 & 3.43 & 3.85 & \underline{0.312} & \textbf{0.338} & \underline{0.508} & \textbf{0.218} & \textbf{0.427} \\
    \bottomrule
  \end{tabular}}
\end{table*}

\begin{table*}[t]
  \centering
  \caption{LLM-judge evaluation and language metrics on the \emph{body posture} windows of the Nymeria test set.
  Overall is rated on a 1--10 scale and correctness, coverage and specificity on a 1--5 scale; mean rank is computed over the 6 jointly ranked candidates.
  Best results are in \textbf{bold}, second best are \underline{underlined}.}
  \label{tab:judge_posture}
  \resizebox{\linewidth}{!}{%
  \begin{tabular}{@{}lc ccccc ccccc@{}}
    \toprule
    & & \multicolumn{5}{c}{LLM judge} & \multicolumn{5}{c}{Language metrics} \\
    \cmidrule(lr){3-7}\cmidrule(l){8-12}
    Method & Video-free & Overall$\uparrow$ & Mean rank$\downarrow$ & Correctness$\uparrow$ & Coverage$\uparrow$ & Specificity$\uparrow$ & BERT-F1$\uparrow$ & CIDEr$\uparrow$ & BLEU-1$\uparrow$ & BLEU-4$\uparrow$ & ROUGE-L$\uparrow$ \\
    \midrule
    Qwen3-VL                       & \xmark & 3.71 & 3.26 & 2.51 & 2.41 & 3.75 & 0.197 & 0.111 & 0.290 & 0.074 & 0.298 \\
    Ego4o                          & \xmark & \underline{6.12} & 2.18 & 3.94 & 3.56 & 3.90 & \textbf{0.314} & \textbf{0.512} & \textbf{0.426} & \textbf{0.184} & \textbf{0.425} \\
    Ego3DLM                        & \xmark & 5.45 & 2.48 & 3.58 & 3.29 & 3.84 & 0.263 & \underline{0.444} & 0.411 & 0.161 & 0.401 \\
    \midrule
    \projname{} (ours)             & \cmark & \underline{6.12} & \underline{2.14} & \textbf{3.97} & \underline{3.57} & 3.86 & \underline{0.304} & 0.433 & \underline{0.418} & \underline{0.167} & \underline{0.413} \\
    \quad w/o CAP                  & \cmark & \textbf{6.33} & \textbf{2.02} & \underline{3.95} & \textbf{3.76} & \textbf{4.06} & 0.292 & 0.355 & 0.377 & 0.142 & 0.392 \\
    \quad w/o DPO                  & \cmark & 6.00 & 2.20 & 3.86 & \underline{3.57} & \underline{3.93} & 0.298 & 0.418 & 0.414 & 0.165 & 0.410 \\
    \bottomrule
  \end{tabular}}
\end{table*}

\begin{table*}[t]
  \centering
  \caption{LLM-judge evaluation and language metrics on the \emph{hands/arms motion} windows of the Nymeria test set.
  Overall is rated on a 1--10 scale and correctness, coverage and specificity on a 1--5 scale; mean rank is computed over the 6 jointly ranked candidates.
  Best results are in \textbf{bold}, second best are \underline{underlined}.}
  \label{tab:judge_arms}
  \resizebox{\linewidth}{!}{%
  \begin{tabular}{@{}lc ccccc ccccc@{}}
    \toprule
    & & \multicolumn{5}{c}{LLM judge} & \multicolumn{5}{c}{Language metrics} \\
    \cmidrule(lr){3-7}\cmidrule(l){8-12}
    Method & Video-free & Overall$\uparrow$ & Mean rank$\downarrow$ & Correctness$\uparrow$ & Coverage$\uparrow$ & Specificity$\uparrow$ & BERT-F1$\uparrow$ & CIDEr$\uparrow$ & BLEU-1$\uparrow$ & BLEU-4$\uparrow$ & ROUGE-L$\uparrow$ \\
    \midrule
    Qwen3-VL                       & \xmark & 3.09 & 3.39 & 2.15 & 1.98 & 3.47 & 0.185 & 0.075 & 0.265 & 0.030 & 0.244 \\
    Ego4o                          & \xmark & \textbf{5.80} & \underline{2.12} & \textbf{3.67} & \underline{3.41} & \underline{4.01} & \underline{0.306} & 0.364 & 0.373 & \underline{0.114} & \underline{0.369} \\
    Ego3DLM                        & \xmark & 5.11 & 2.46 & 3.31 & 3.09 & 3.90 & 0.271 & 0.302 & 0.386 & 0.100 & 0.352 \\
    \midrule
    \projname{} (ours)             & \cmark & 5.50 & 2.20 & \underline{3.62} & 3.23 & 3.84 & \textbf{0.311} & \textbf{0.371} & \underline{0.407} & \textbf{0.121} & \textbf{0.372} \\
    \quad w/o CAP                  & \cmark & \underline{5.77} & \textbf{2.07} & 3.60 & \textbf{3.48} & \textbf{4.05} & 0.298 & 0.323 & 0.391 & 0.113 & 0.359 \\
    \quad w/o DPO                  & \cmark & 5.47 & 2.24 & 3.51 & 3.28 & 3.93 & 0.305 & \underline{0.368} & \textbf{0.416} & \textbf{0.121} & 0.368 \\
    \bottomrule
  \end{tabular}}
\end{table*}

\begin{table*}[t]
  \centering
  \caption{LLM-judge evaluation and language metrics on the \emph{legs/feet motion} windows of the Nymeria test set.
  Overall is rated on a 1--10 scale and correctness, coverage and specificity on a 1--5 scale; mean rank is computed over the 6 jointly ranked candidates.
  Best results are in \textbf{bold}, second best are \underline{underlined}.}
  \label{tab:judge_legs}
  \resizebox{\linewidth}{!}{%
  \begin{tabular}{@{}lc ccccc ccccc@{}}
    \toprule
    & & \multicolumn{5}{c}{LLM judge} & \multicolumn{5}{c}{Language metrics} \\
    \cmidrule(lr){3-7}\cmidrule(l){8-12}
    Method & Video-free & Overall$\uparrow$ & Mean rank$\downarrow$ & Correctness$\uparrow$ & Coverage$\uparrow$ & Specificity$\uparrow$ & BERT-F1$\uparrow$ & CIDEr$\uparrow$ & BLEU-1$\uparrow$ & BLEU-4$\uparrow$ & ROUGE-L$\uparrow$ \\
    \midrule
    Qwen3-VL                       & \xmark & 3.68 & 3.11 & 2.36 & 2.47 & 3.85 & 0.231 & 0.121 & 0.303 & 0.064 & 0.299 \\
    Ego4o                          & \xmark & 5.67 & 2.28 & 3.68 & 3.36 & 3.71 & 0.378 & 0.609 & 0.331 & 0.111 & 0.402 \\
    Ego3DLM                        & \xmark & 5.58 & 2.30 & 3.62 & 3.33 & 3.74 & 0.351 & 0.561 & 0.420 & 0.139 & 0.401 \\
    \midrule
    \projname{} (ours)             & \cmark & \underline{6.44} & \underline{1.88} & \textbf{4.02} & 3.64 & 3.91 & \textbf{0.399} & \textbf{0.690} & \textbf{0.475} & \textbf{0.179} & \textbf{0.435} \\
    \quad w/o CAP                  & \cmark & \textbf{6.46} & \textbf{1.86} & \underline{3.91} & \textbf{3.79} & \textbf{4.10} & 0.383 & 0.601 & 0.424 & 0.154 & 0.418 \\
    \quad w/o DPO                  & \cmark & 6.26 & 1.98 & 3.88 & \underline{3.65} & \underline{3.98} & \underline{0.389} & \underline{0.624} & \underline{0.456} & \underline{0.168} & \underline{0.423} \\
    \bottomrule
  \end{tabular}}
\end{table*}

\paragraph{Rule-based content analysis.}\label{sec:rule_based_supp}
To complement the LLM judge with fully transparent measures, we match each caption and its reference against fixed lexicons of room types and fixtures on atomic-action windows (\cref{tab:drift_metrics}).
A caption names the wrong room when it names a different room from the single room in its reference. 
Room accuracy is measured over the captions that name a room, fixture F1 is computed as a micro-F1 over all fixture categories and atomic-action windows, and repetition is the share of captions with a repeated 4-gram.
The scene metrics confirm the benefit of the static scan. 
All \projname{} variants perform similarly.
They name the wrong room in only 4--5\% of the windows, against 9--11\% for the video-based Ego4o and Ego3DLM, and achieve the highest room accuracy (95\% vs. 87-90\%) and fixture F1 (60\% vs. 41-55\%).
Video input therefore does not directly translate into reliable scene recognition, whereas the static scan anchors the description in the actual environment.
Preference optimization leaves scene grounding unchanged but affects fluency.
Without CAP, standard DPO raises repetition from 11.4\% to 15.7\%, while \projname{} with CAP lowers it to 7.1\%, well below Ego4o (26.6\%) and Ego3DLM (18.2\%).

\begin{table*}[t]
  \centering
  \caption{Rule-based scene-grounding and repetition metrics on the static test set (\%). Wrong room, room accuracy and fixture F1 are computed on atomic-action windows; repetition is computed on all windows. Best in \textbf{bold}, second best \underline{underlined}.}
  \label{tab:drift_metrics}
  \small
  \setlength{\tabcolsep}{4pt}
  \begin{tabular}{@{}lccccc@{}}
    \toprule
    & & \multicolumn{3}{c}{Scene grounding} & \\
    \cmidrule(lr){3-5}
    Model & Video-free & Wrong room$\downarrow$ & Room acc.$\uparrow$ & Fixture F1$\uparrow$ & Repetition$\downarrow$ \\
    \midrule
    Qwen3-VL           & \xmark & 7.0  & 87.0 & 41.3 & \textbf{1.0} \\
    Ego4o              & \xmark & 9.4  & 90.0 & 55.2 & 26.6 \\
    Ego3DLM            & \xmark & 10.9 & 88.0 & 53.4 & 18.2 \\
    \midrule
    \projname{} (ours) & \cmark & \underline{4.3} & \textbf{95.0} & 59.5 & \underline{7.1} \\
    \quad w/o CAP      & \cmark & \textbf{4.2} & \textbf{95.0} & \underline{60.4} & 15.7 \\
    \quad w/o DPO      & \cmark & 4.5  & \textbf{95.0} & \textbf{60.9} & 11.4 \\
    \bottomrule
  \end{tabular}
\end{table*}

\subsection{Hallucination Analysis of DPO}
\label{sec:supp_hallucination}

The goal of CAP DPO is to improve correctness and reduce hallucinations in the generated captions.
We evaluate hallucinations in an additional experiment via a claim audit and a reference-free kinematic check.
These complement the LLM judge, which does not penalize plausible details absent from the incomplete GT reference.

The claim audit uses an LLM (Gemma-4-31B~\cite{gemmateam2026gemma4}) to decompose each caption into atomic claims (actions, body parts and sides, postures, directions, rooms, and objects) and labels every claim against the GT window reference.
Some windows have overlapping annotations from different caption types, we use all available captions to derive the ground-truth claim reference.
We audit 10k test windows, 2.5k per category, and report three measures.
\emph{Contr.} is the average number of contradicted claims per caption, \ie statements that the annotations explicitly rule out, such as a wrong hand, room, or direction.
\emph{Unv.\,act.} is the average number of action claims per caption that are unverifiable, \ie actions that no annotation mentions. These are additions the model made beyond what the annotators described and could be hallucinations.
\emph{Capt.\,w/ contr.} is the share of captions that contain at least one contradicted claim with respect to the reference.

The kinematic check uses neither a language model nor reference captions and is not used in CAP training.
Regular expressions extract motion claims from the caption (walking, turning and its direction, the stepping foot, sitting, and standing) and test each against the body joints of the window.
For example, a walking claim is refuted when the pelvis moves less than 0.2\,m.
Thresholds were chosen empirically. We evaluate on all test windows.
\emph{Refuted} is the share of all extracted motion claims that the body motion rules out, \emph{Capt.\,w/ refuted} is the share of captions with at least one such claim, and \emph{Walk refuted} is the share of walking claims made while the person stays in place.

CAP reduces every measure relative to both the model without DPO and standard DPO without CAP (\cref{tab:cap_hallucination}), with 11--14\% fewer contradicted claims per caption and 25--37\% fewer unverified added actions.
Only utilizing standard DPO increases unverified actions and produces more kinematic hallucinations that are refuted by the kinematic check.
This is consistent with its length drift due to gaming the LLM judge by increasing the caption length to increase coverage (\cref{sec:caption_statistics}).
CAP reverses this and even reduces the number of refuted claims while retaining a higher judge score than the model without DPO (\cref{tab:judge_metrics_supp}).
\begin{table*}[t]
  \centering
  \caption{CAP reduces hallucinations. Left: atomic claims audited against the window reference and overlapping annotations from other categories. Right: motion claims (walking, turning and direction, stepping foot, sitting, standing) refuted by body kinematics.}
  \label{tab:cap_hallucination}
  \small
  \setlength{\tabcolsep}{2.5pt}
  \begin{tabular}{l ccc ccc}
    \toprule
    & \multicolumn{3}{c}{Claim audit} & \multicolumn{3}{c}{Kinematic verification} \\
    \cmidrule(lr){2-4}\cmidrule(lr){5-7}
    Method & Contr.$\downarrow$ & Unv.\,act.$\downarrow$ & Capt.\,w/ contr.$\downarrow$ & Refuted$\downarrow$ & Capt.\,w/ refuted$\downarrow$ & Walk refuted$\downarrow$ \\
    \midrule
    \projname{}             & \textbf{0.462} & \textbf{0.24} & \textbf{36.0\%} & \textbf{5.8\%} & \textbf{7.6\%} & \textbf{3.8\%} \\
    \quad w/o CAP           & 0.537 & 0.38 & 39.3\% & 7.0\% & 10.0\% & 7.6\% \\
    \quad w/o DPO           & 0.521 & 0.32 & 39.7\% & 6.8\% & 9.6\%  & 6.5\% \\
    \bottomrule
  \end{tabular}
\end{table*}

\subsection{Caption Statistics}\label{sec:caption_statistics}
To complement the other metrics, we report judge-free statistics of the generated captions in \cref{tab:caption_stats}.
All statistics are computed with fixed lexicons on the test set.
We estimate the mean number of clauses by counting connectives that indicate sequential or simultaneous actions, such as \emph{then}, \emph{afterwards}, or \emph{while}.
Motion verbs are counted using a fixed lexicon of action verbs.
To measure over-narration, we consider the fraction of windows whose GT reference contains no sequential connective, but the generated caption does.

\projname{} produces shorter captions than Ego4o and Ego3DLM, with fewer clauses and motion verbs, and the lowest over-narration.
Utilizing standard DPO increases caption length (+5.7 words), clauses (+0.54), and motion verbs per caption, over CAP DPO.
CAP DPO produces short and precise captions, with the lowest over-narration share of all methods (17.5\% vs 24-35.5\%).
\begin{table*}[t]
  \centering
  \caption{Judge-free caption statistics on the Nymeria test set. Words, clauses, and motion verbs are mean counts per caption.
  Over-narration share of windows that use sequential connectives in the generated caption but the GT reference does not.}
  \label{tab:caption_stats}
  \begin{tabular}{@{}lcccc@{}}
    \toprule
    Method & Words & Clauses & Motion verbs & Over-narration (\%)$\downarrow$ \\
    \midrule
    GT                 & 27.6 & 2.42 & 2.06 & --   \\
    Qwen3-VL           & 22.8 & 1.95 & 1.75 & 24.7 \\
    Ego4o              & 29.8 & 2.79 & 2.44 & 30.3 \\
    Ego3DLM            & 27.1 & 2.46 & 2.03 & 29.5 \\
    \midrule
    \projname{} (ours) & 22.6 & 2.23 & 1.73 & 17.5 \\
    \quad w/o CAP      & 28.3 & 2.77 & 2.32 & 35.5 \\
    \quad w/o DPO      & 25.6 & 2.50 & 2.03 & 29.1 \\
    \bottomrule
  \end{tabular}
\end{table*}

\subsection{Additional Ablation Studies}\label{sec:additional_ablation_studies_supp}

\subsubsection{Number of Preference Pairs}
\label{sec:supp_dpo_pairs}
DPO optimizes \projname{} to prefer chosen captions over rejected ones.
This aligns the model with the LLM judge but also causes a shift in caption style. 
We observed a reduction in language metrics, such as CIDEr and BERT-F1, an increase in caption length, while increasing the judge score.
This indicates that the model learns to game the judge by producing longer captions with more coverage, which may not be as correct and differ in style from the GT reference.

\begin{figure*}[t]
  \centering
  \includegraphics[width=\linewidth]{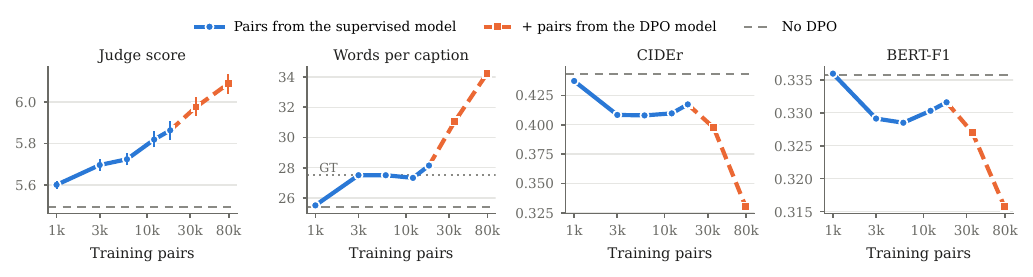}
  \caption{\textbf{Effect of the number of DPO preference pairs.}
  Blue points use preferences collected from the model without DPO and orange points add preferences from DPO-trained models.
  Error bars show 95\% recording-clustered confidence intervals.}
  \label{fig:supp_dpo_pairs}
\end{figure*}

Hence, we study the effect of the number of preference pairs used for standard DPO, varying the DPO pair set size from 1k to 79k pairs (Fig.~\ref{fig:supp_dpo_pairs}). 
Up to 18k pairs, we randomly subsample preferences collected from the model without DPO. 
Larger sets include additional preferences collected from DPO-trained models. 
All models are evaluated in a single joint LLM-judge call.

The judge score increases steadily, from +0.11 at 1k pairs to +0.37 at 18k and +0.59 at 79k. 
Up to 18k pairs, mean caption length remains close to the ground-truth average of 27.6 words, while CIDEr and BERT-F1 remain stable after an initial decrease. 
Beyond 18k pairs, further judge improvements coincide with longer captions and lower reference-based scores.
The mean caption length reaches 34.2 words at 79k pairs, while CIDEr decreases from 0.417 at 18k to 0.330. 
We therefore use a single DPO round in the main experiments to balance judge performance, reference-based scores, and annotation-like caption length.

\subsubsection{Claim Accounting}\label{sec:claim_accounting_supp}

CAP DPO ranks candidates by the claim-accounting score and uses length matching by selecting rejected captions within $\pm5$\,words of the chosen caption.
\Cref{tab:supp_dpo_recipe} ablates both choices with identical training and joint judge evaluation.
Standard DPO without CAP achieves the highest judge score through coverage gains but changes caption style and lengthens captions and reduces CIDEr and BERT-F1.
Claim accounting improves correctness at the cost of coverage, yielding shorter captions and the highest correctness.
Length matching increases the caption length and counteracts shortening for claim-accounted pairs, recovering coverage, word count (+1.5) and improving the judge score by $0.07$.
Their combination, used in \projname{}, achieves the highest CIDEr and offers a Pareto-optimal tradeoff between correctness and coverage among the evaluated variants.

The benefits of CAP are not reproduced by brevity alone.
Length-matched pairs without claim accounting yield shorter captions but lower judge scores than standard DPO.
Standard DPO captions cropped, when longer, to the lengths of their CAP counterparts obtain lower judge, CIDEr, and BERT-F1 scores than CAP.
Although cropping improves correctness, consistent with removing extra but incorrect clauses, it substantially reduces coverage.
This control supports the view that CAP improves the selection of caption content, rather than merely reducing caption length.
\begin{table*}[t]
  \centering
  \caption{\textbf{Claim accounting and length matching in DPO.}
  Judge scores of the model without DPO and changes relative to it.
  Corr.\ and Cov.\ are the judge's correctness and coverage sub-scores.
  The last row crops each caption of the variant without CAP to the length of the \projname{} caption for the same window.
  Best values are \textbf{bold}, second best \underline{underlined}.}
  \label{tab:supp_dpo_recipe}
  \small
  \setlength{\tabcolsep}{7pt}
  \begin{tabular}{@{}lcccccccc@{}}
    \toprule
    Model & Claims & Len.\ match & Judge$\uparrow$ & Corr.$\uparrow$ & Cov.$\uparrow$ & Words & CIDEr$\uparrow$ & BERT-F1$\uparrow$ \\
    \midrule
    w/o DPO              &              &              & 5.61                  & 3.65                  & 3.41                  & 25.6 & 0.444             & 0.336 \\
    \midrule
    w/o CAP              & --           & --           & \textbf{+0.47}        & +0.15                 & \textbf{+0.25}        & 28.3 & 0.417             & 0.332 \\
                         & --           & \checkmark   & \underline{+0.32}     & +0.16                 & \underline{+0.11}     & 25.5 & 0.423             & 0.335 \\
                         & \checkmark   & --           & +0.09                 & \textbf{+0.27}        & $-$0.14               & 21.1 & \underline{0.452} & \textbf{0.342} \\
    \projname{}          & \checkmark   & \checkmark   & +0.16                 & +0.21                 & $-$0.06               & 22.6 & \textbf{0.457}    & \underline{0.340} \\
    \midrule
    w/o CAP, cropped to \projname{} length & -- & -- & $-$0.33          & \underline{+0.25}     & $-$0.26               & 22.0 & 0.423             & 0.328 \\
    \bottomrule
  \end{tabular}
\end{table*}

\subsubsection{Input Modalities}\label{sec:input_modalities_supp}
We investigate the contributions of images and point clouds for static environment aware motion captioning by training variants with point clouds, egocentric images, both modalities, or neither.

For image-based variants, we trivially add egocentric video-frame tokens to the environment block.
We sample undistorted head-camera RGB frames at 2\, fps within each motion window and encode them with frozen RADIO~v2.5-b~\cite{Ranzinger_2024_CVPR_radioam}, the backbone used for point-cloud semantic features.
Each frame's global feature is mapped to the language model width through layer normalization and a linear projection, then augmented with sinusoidal temporal embeddings (normalized position and absolute seconds), the scene tokens' temporal-slice embedding, and a learned modality embedding.
The point cloud+image variation appends these after the 24 scene tokens, and the Image-only variant removes the motion-environment encoder, scene tokens, and contact loss.
The no-environment variant removes both modalities.
All variants use the same three-stage training recipe and hyperparameters.
Image features are precomputed offline, and only the image projection module (2.4M parameters) is trained in the image branch.

Similar to Ego3DLM, we find that using both point clouds and egocentric images yields slightly improved judge scores, see \cref{tab:modality_ablation}.
Interestingly, we find a shift in quality by caption type, mirroring the findings for video-based methods in \cref{sec:quantitative_results_supp}.
Adding images to the point cloud improves body posture ($+0.28$) and atomic actions ($+0.09$), but degrades legs/feet ($-0.23$).
This pattern suggests that image tokens can shift the description toward visible content at the expense of lower-body motion, which the camera rarely captures.
Effectively exploiting video may therefore require more explicit modeling of its relationship to body motion and the environment, potentially together with a pretrained image- or video-language model to better interpret the visual content.
Simply adding image tokens, as done in this ablation study, may therefore not fully leverage the information available in video.

Removing both video and point-clouds substantially reduces performance, confirming the importance of environmental context.
However, the comparable performance of the point-cloud-only to video variant shows that inference-time video is not necessary to obtain this context for the static setting evaluated here.
Static point clouds thus offer a valuable alternative that avoids continuous video input and its associated privacy concerns.
These findings do not imply that the modalities contain equivalent information.
Rather, they highlight that leveraging the additional information in video requires careful integration to improve performance consistently.

\begin{table}[t]
  \caption{Ablation of the environment input modalities on the static test set. We compare no environment input, the static point cloud (PC), egocentric images (Img), and both combined. All variants are evaluated in a single LLM-judge call (score 1--10). No DPO was used.}
  \label{tab:modality_ablation}
  \centering
  \footnotesize
  \begin{tabular}{@{}cc ccc@{}}
    \toprule
    PC & Img & Judge & CIDEr & BERT-F1 \\
    \midrule
               &            & 4.37 & .364 & .296 \\
    \checkmark &            & 5.72 & .444 & .336 \\
               & \checkmark & 5.68 & .448 & .336 \\
    \checkmark & \checkmark & 5.77 & .435 & .335 \\
    \bottomrule
  \end{tabular}
\end{table}

\subsubsection{Point Cloud Features}\label{sec:pc_features_supp}
\begin{figure}
  \centering
  \includegraphics[width=1\linewidth]{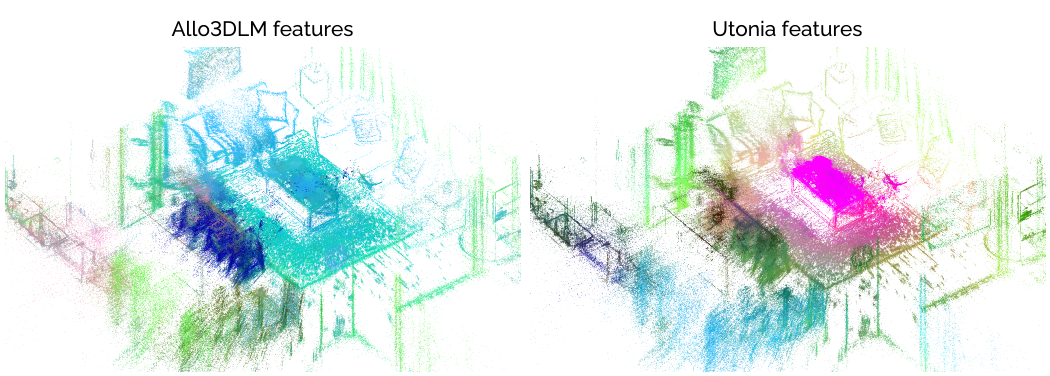}
  \caption{PCA visualization of the static point cloud features used in \projname{} (RADIO) and Utonia. Utonia has no access to visual features but still produces a similar feature space. \projname{}'s RADIO features provide a clear and direct segmentation of the environment.}
  \label{fig:feature_pca}
\end{figure}

We investigate different ways of constructing the point cloud and its features in \cref{tab:scan_provenance}.
\projname{} builds the static point cloud from a one-time image-based prescan of the environment and projects image features onto the SLAM-derived environment point cloud.
This yields points observed from multiple views, with features averaged across views.
We first investigate how well \projname{} performs without any image-based features, by generating the point cloud features from the point positions alone using Utonia~\cite{zhang2026utonia}.
\Cref{fig:feature_pca} shows that the features generated by Utonia are similar to those of \projname{}, but have a stronger geometric bias and segment the environment less sharply.
The judge score reduces by 0.57 and CIDEr by 0.032, showing the benefit of image features.
Nevertheless, this is less than half of the drop from removing the environment input entirely (\cref{tab:modality_ablation}), so \projname{} remains effective in the most privacy-preserving setting, in which no image features are used at all.

To ensure that our static environment point clouds cover the regions where motion occurs, we build them from the recording that we evaluate on.
To rule out that \projname{} benefits from online features, we keep only points observed at least 60\,s before the motion window, with features averaged over only those observations.
Therefore, the scan may be incomplete and regions not observed until 60\,s before the window, including the surroundings of the current motion and the parts of the location visited later, may be empty.
We fill those with a donor scan from a different recording of the same location.
We evaluate on the 46k test windows (77\%) for which a donor scan with sufficient coverage and alignment is available.
With this scan, the judge score does not change, and CIDEr and BERT-F1 decrease only minimally.
Using pure donor scans, without any points from the current recording, results in a small drop in judge score of 0.12 and CIDEr of 0.013.
In these settings ($\dagger$), Stage 3 is trained with scans from other recordings.
\projname{} therefore does not depend on any online observations.

\begin{table}[t]
  \centering
  \caption{Point cloud features. Test windows that another recording of the same location covers. Rows below the line replace the
  scene scan of the described recording; ``+ own obs.\ $\geq$60\,s old'' adds the wearer's own points as observed until 60\,s before
  the window (no later observation, no look-ahead). $\dagger$: Stage 3 trained with scans from other recordings. No DPO was used.}
  \label{tab:scan_provenance}
\resizebox{\linewidth}{!}{%
  \small
  \setlength{\tabcolsep}{5pt}
  \begin{tabular}{@{}lccc@{}}
    \toprule
    Scene scan & Judge$\uparrow$ & CIDEr$\uparrow$ & BERT-F1$\uparrow$ \\
    \midrule
    Same recording (Ours)                                         & 5.75        & 0.427      & 0.328 \\
    \midrule
    Another recording + own obs.\ $\geq$60\,s old$^\dagger$       & $+$0.00     & $-$0.001   & $-$0.005 \\
    Another recording$^\dagger$                                   & $-$0.12     & $-$0.013   & $-$0.009 \\
    Fused other recordings$^\dagger$                              & $-$0.14     & $-$0.011   & $-$0.009 \\
    % Another recording                                             & $-$0.37     & $-$0.012   & $-$0.009 \\
    Same recording, Utonia features (no images)                   & $-$0.57     & $-$0.032   & $-$0.016 \\
    \bottomrule
  \end{tabular}
  }
\end{table}

% \begin{table}[t]
%   \centering
%   \caption{Point cloud feature ablations. \projname{} produces good results, even when not using any visual features at all. Excluding points temporally close to the motion only leads to a marginal drop in performance. No DPO was used.}
%   \label{tab:pc_features}
%   \small
%   \setlength{\tabcolsep}{6pt}
%   \begin{tabular}{@{}lccc@{}}
%     \toprule
%     Model & Judge$\uparrow$ & CIDEr$\uparrow$ & BERT-F1$\uparrow$ \\
%     \midrule
%     Ours (full)                                  & 5.71            & 0.444             & 0.336 \\
%     \midrule
%     \quad w/o features from $\pm$30\,s           & $-$0.05     & $-$0.004          & $-$0.002 \\
%     \quad w/o features from $\pm$60\,s           & $-$0.10     & $-$0.007          & $-$0.003 \\
%     \quad w/ Utonia features                     & $-$0.53     & $-$0.028          & $-$0.014 \\
%     \bottomrule
%   \end{tabular}
% \end{table}

\subsubsection{Scene Encoder Component ablations}\label{sec:scene_encoder_components_supp}
We ablated the main components of the motion-environment encoder in \cref{sec:ablation_study}.
Further, we ablate the benefits of the hand crops, auxiliary contact loss, and part queries in \cref{tab:supp_components}.
All three components contribute to the model's performance, with hand crops and contact loss having the largest impact on the judge score.
Although the gains are modest overall, removing any individual component reduces performance.
This further highlights the benefits of the motion-environment encoder and the importance of each of its components.

\begin{table}[t]
  \centering
  \caption{\textbf{Further scene encoder component ablations.} Full-model scores and changes for each ablation, from a separate judge call. No DPO was used.
  }
  \label{tab:supp_components}
  \small
  \setlength{\tabcolsep}{6pt}
  \begin{tabular}{@{}lccc@{}}
    \toprule
    Model & Judge$\uparrow$ & CIDEr$\uparrow$ & BERT-F1$\uparrow$ \\
    \midrule
    Ours (full)                 & 5.62            & 0.444             & 0.336 \\
    \midrule
    \quad w/o hand crops        & $-0.07$         & $-$0.020          & $-$0.005 \\
    \quad w/o contact loss      & $-0.06$         & $-$0.030          & $-$0.015 \\
    \quad w/o part queries      & $-0.02$         & $-$0.029          & $-$0.008 \\
    \bottomrule
  \end{tabular}
\end{table}

\section{Implementation Details}
In this section, we provide additional implementation details.

All motions are sampled at 20 FPS using the 263-dimensional HumanML3D format~\cite{humanml3d}.
\subsection{Training Details}\label{sec:training_details}

\paragraph{Part-aware motion VAE.}\label{sec:part_vae_supp}
\label{sec:supp_vae_loss}

\noindent\textbf{Architecture.}
We partition the 263-dimensional HumanML3D features into six disjoint parts following Ego4o~\cite{wang2025ego4o}: root (7 channels), spine--head (60), left/right arm (48 each), and left/right leg (50 each).
Each part has an independent transformer encoder that predicts a 128-dimensional diagonal Gaussian posterior from a learned distribution token.
The encoders and shared decoder follow the MLD architecture~\cite{chen2023mld}, using 9 layers, hidden width 256, 4 attention heads, feed-forward width 1024, and dropout 0.1.
Each encoder has 7.6M parameters, for a total of 45.8M parameters across the six encoders.
Each part latent is projected to the decoder width and combined with a learned part embedding.
The decoder uses temporal queries to attend to the six part tokens and reconstruct the full motion sequence.
We sample latents during training and use posterior means at inference.

\noindent\textbf{Training objective.}
The VAE is trained with
\begin{equation}
    \mathcal{L}_\mathrm{VAE}
    = \mathcal{L}_\mathrm{rec}
    + \lambda_\mathrm{pos}\mathcal{L}_\mathrm{pos}
    + \lambda_\mathrm{KL}\mathcal{L}_\mathrm{KL}.
\end{equation}
The reconstruction and position terms use smooth-$\ell_1$ loss over all 263 normalized features and the 63 root-relative joint-position channels, respectively.
The KL term regularizes each part posterior toward a standard normal prior and is averaged over parts and latent dimensions.
We use $\lambda_\mathrm{pos}=0.5$ and $\lambda_\mathrm{KL}=10^{-4}$, with all terms averaged over frames, relevant channels, and the batch as applicable.

\noindent\textbf{Implementation details.}
We use AdamW with learning rate $2\times10^{-4}$, $\beta=(0.9,0.99)$, no weight decay, batch size 64, and gradient clipping at 1.0.
The learning rate uses a 0.5-epoch linear warm-up followed by cosine decay to 1\% of its initial value over 40 epochs.
We select the checkpoint with the lowest validation loss and freeze the VAE.
Before passing latents to the language model, we scale them by their inverse training-set standard deviation ($s=1.59$) and undo this scaling before decoding.

\paragraph{Motion-environment encoder.}\label{sec:env_encoder_supp}
The scene encoder must capture furniture-scale structure while remaining efficient enough for joint training with the language model.
We therefore adopt the Point Transformer~V3~\cite{wu2024ptv3} encoder without its decoder.
The input consists of $8{,}192$ points with $256$-dimensional semantic features.
The encoder comprises four stages of two blocks each, with channel widths $(64, 128, 256, 256)$, $(4, 8, 16, 16)$ attention heads, and a patch size of $1024$.
Stride-2 pooling between stages yields scene tokens at a resolution of $40$\,cm, which are linearly projected to a hidden dimension of $256$.
Finer contact-scale geometry is provided by the hand crops.
The motion-environment attention consists of two geometry-biased cross-attention layers followed by one self-attention layer, each with $8$ heads, and $\gamma$ uses $8$ frequency bands.
The $24$ output tokens are linearly projected to the language model dimension of $768$.
The encoder has $17.7$M parameters, of which $14.3$M belong to Point Transformer~V3.

\subsubsection{Language Model Training}
MotionGPT3~\cite{zhu2026motiongpt3} augments a pretrained language model with a randomly initialized motion branch and trains it in three stages: generation, alignment, and joint fine-tuning.
This ordering promotes stability and limits task interference.
We retain this schedule, incorporate environment conditioning, and add a fourth stage to improve caption correctness.

The full model has $314$M parameters, of which $239$M belong to the bi-modal language model.
Stages 1--3 are trained on four NVIDIA H200 GPUs using AdamW with $\beta=(0.9, 0.99)$, no weight decay, and gradient clipping at $1.0$.
We apply early stopping on the validation loss and initialize each stage from the best checkpoint of the previous stage.
Batch sizes are totals over all GPUs, and Stages 1--3 take approximately $15.5$\,h in total.
Environment-dependent captions, \ie atomic actions, are used only with environment input, whereas captions about arms, body posture, or legs are also used in motion-only prompts.

\begin{figure}[t]
\begin{tcolorbox}[promptbox, title={Claim-accounting rule}]
\begin{lstlisting}[style=prompt, basicstyle=\fontsize{5.5}{6.0}\selectfont\ttfamily]
5. CLAIM ACCOUNTING (reported next to the scores; it does not change how the scores are given). Split each candidate into claims: each action or movement, each body part with its side, each motion state, direction, room and static object is one claim. Report per candidate:
   - supported: number of its claims that the GT states or clearly implies.
   - contradicted: number of its claims that contradict the GT (the same things that lower correctness).
   - consensus: number of its claims that are NOT in the GT but that at least 2 OTHER candidates also state (same meaning, any wording), i.e. at least 3 candidates in total. Such shared claims are likely true.
   - unverifiable_events: number of its additional motion EVENTS (an extra action or movement, typically a second sentence or a clause after "then", "afterwards", "and then", "as", "while") that neither the GT states nor at least 2 other candidates share. Naming an object or a room is not an event. These are not errors, but they are unverified.
   - consistent: false if the caption contradicts itself (e.g. hands on the lap and on the table at the same time, resting while swinging, sitting and standing, the same clause repeated) or is not understandable; true otherwise.
\end{lstlisting}
\end{tcolorbox}
\caption{Claim-accounting rule followed by the judge to build preference pairs.}
\label{fig:claim_rule_prompt}
\end{figure}

\paragraph{Stage 1: Motion-branch pretraining.}
The randomly initialized motion branch requires motion-specific pretraining before language alignment~\cite{zhu2026motiongpt3}.
This stage follows MotionGPT3 without environment-specific modifications.
We train the motion branch and the diffusion head on text-to-motion generation using only the diffusion loss, while the language branch remains frozen.
We use a batch size of $128$ and a constant learning rate of $2\times10^{-4}$ ($1\times10^{-4}$ for the diffusion head).
Training runs for $15.5$k steps ($3.1$\,h), with the best checkpoint at $5.2$k steps.

\paragraph{Stage 2: Multimodal multi-task pretraining.}
Captioning requires aligning motion and environment tokens with the pretrained language branch.
We therefore keep the language branch frozen and extend the text-to-motion, motion-to-text, and motion prediction objectives of MotionGPT3 with environment-conditioned captioning.
The motion-environment encoder is trained jointly with the motion branch from this stage onward.
We set $\lambda_\mathrm{CE}{=}1$, $\lambda_\mathrm{diff}{=}0.5$, and $\lambda_\mathrm{c}{=}0.1$.
We use a batch size of $512$ and a peak learning rate of $2\times10^{-4}$, with a linear warm-up followed by cosine decay to $1\%$ of the peak.
Training runs for $15.6$k steps ($6.6$\,h), with the best checkpoint at $7.0$k steps.

\paragraph{Stage 3: Joint instruction fine-tuning.}
With the language branch frozen, only the motion branch can adapt to the caption vocabulary and style of Nymeria.
We therefore unfreeze the language branch and instruction-tune all parameters except the VAE, expressing each task through paraphrased instructions.
Following MotionGPT3, we additionally include text-only prompts that relate a caption to its duration.
To preserve the pretrained language weights, we reduce the peak learning rate to $1\times10^{-5}$ and keep the batch size and schedule of Stage 2.
Training runs for $15.8$k steps ($5.9$\,h), with the best checkpoint at $8.9$k steps.
The resulting model is \projname{} w/o DPO.

\paragraph{Stage 4: DPO with claim-accounted pairs.}
To further improve caption quality and correctness, we apply DPO~\cite{rafailov2023DPO} to the instruction-tuned model.
We initialize from the stage-3 model and train only the language model.
The motion VAE, diffusion head, and motion-environment encoder remain frozen.
The frozen stage-3 model serves as the reference policy $\pi_\mathrm{ref}$, and its log-probabilities are precomputed.
Given a prompt $x$ containing motion and environment tokens and a preference pair of a chosen caption $y_w$ and a rejected caption $y_l$ (\cref{sec:dpo_appendix}), we minimize
\[
\mathcal{L}_\mathrm{DPO} =
-\log\sigma\big(\beta\,[\Delta(y_w)-\Delta(y_l)]\big)
+\lambda\,\mathcal{L}_\mathrm{NLL}(y_w),
\]
where $\Delta(y)=\log\pi_\theta(y\mid x)-\log\pi_\mathrm{ref}(y\mid x)$ and $\sigma$ is the logistic function.
$\mathcal{L}_\mathrm{NLL}(y_w)$ is the token-averaged negative log-likelihood of the prompt and the chosen caption under $\pi_\theta$, which regularizes toward the supervised model.
We set $\beta{=}0.1$ and $\lambda{=}0.5$.
We train for a single epoch ($1.0$k steps) on the $15.5$k preference pairs, which takes approximately $17$ minutes on a single GPU.
Both captions of a pair are scored under the test-time captioning prompt with dropout disabled.
We use AdamW with a learning rate of $5\cdot10^{-6}$, a batch size of $16$, a linear warm-up over the first $5\%$ of steps followed by cosine decay, and gradient clipping at $1.0$.

\subsection{GT contact loss}
We use an auxiliary contact loss to improve the model's understanding of motion-environment interactions.
The details of this loss are described in this section.
Let $\mathbf{t}_{a,s}$ denote the output token of anchor $a$ and segment $s$ after projection to the LM dimensionality.
For each wrist anchor $a\in\{\mathrm{lw},\mathrm{rw}\}$ and segment $s$, a linear head shared across wrists and segments predicts the contact probability $\hat{c}_{a,s}=\operatorname{sigmoid}\big(\mathbf{w}^{\top}\mathrm{LN}(\mathbf{t}_{a,s})+b\big)$, where $\mathrm{LN}$ denotes layer normalization.
The ground-truth label marks a segment as contact if a scan point comes within $10$\,cm of the wrist in any of its frames,
\[
    c_{a,s}=\mathbf{1}\Big[\min_{t\in\mathcal{T}_s}\,\min_{\mathbf{x}\in\mathcal{P}}\lVert\mathbf{x}-\mathbf{p}_a(t)\rVert<10\,\mathrm{cm}\Big],
\]
where $\mathcal{T}_s$ are the frames of segment $s$, $\mathbf{p}_a(t)$ is the scene-space wrist position at frame $t$, and $\mathcal{P}$ are the dense scan points.
The contact loss is the binary cross-entropy averaged over both wrists and the $S$ segments,
\[
\begin{aligned}
\mathcal{L}_\mathrm{contact}
= -\frac{1}{2S}\sum_a\sum_{s=1}^{S}\Big[
    &c_{a,s}\log\hat{c}_{a,s} \\
    &+ (1-c_{a,s})\log(1-\hat{c}_{a,s})
\Big].
\end{aligned}
\]

\subsection{Preference Optimization}\label{sec:dpo_appendix}
\projname{} uses CAP DPO, the variant without CAP uses standard DPO. Both start from the same instruction-tuned model (\projname{} w/o DPO) and use the same candidates and the same judge model.
They differ only in the pair selection.

We sample $20$k random training windows.
For each window, the instruction-tuned model generates $9$ candidates: the greedy caption and $8$ nucleus samples (temperature $1.0$, top-$p$ $0.9$).
Qwen3-32B~\cite{qwen3technicalreport} scores the $9$ anonymized candidates of a window against the original training caption in a single call.
It rates correctness, coverage and specificity ($1$--$5$) and overall quality ($1$--$10$).
The test-time judge, Gemma-4-31B, is never used to build pairs.
The chosen caption $y_w$ is the candidate with the highest overall score, and the rejected caption $y_l$ is the one with the lowest.
We keep a pair if the scores differ by at least $2$ points and the texts differ.

\paragraph{Claim-accounted Pair Selection.}
CAP DPO extends the judge prompt with the claim-accounting rule in \cref{fig:claim_rule_prompt}, which returns the claim counts of \cref{sec:dpo} alongside the rubric scores without changing them.
Each action, body part with its side, motion state, direction, room, and static object is one claim.
A claim is supported if the reference states or clearly implies it.
Only additional motion events count towards $n_\mathrm{extra}$, whereas an unsupported object or room does not.
Repeated clauses are also flagged as inconsistent.
The prompt refers to shared claims as \emph{consensus} and to unsupported additional events as \emph{unverifiable events}.

\paragraph{CAP Pairs.}
Candidates are ranked by the score $s$ of \cref{sec:dpo}, in which the cap on the bonus for shared claims limits the reward for verbosity.
The chosen caption $y_w$ is the highest-scoring candidate that is consistent and has no contradicted claims ($n_\mathrm{contra}{=}0$), and the rejected caption $y_l$ is the lowest-scoring candidate within $\pm5$ words of $y_w$.
As in standard DPO, we retain pairs with distinct texts and a score gap of at least $2$.
Of the $20$k judged windows, $15.5$k yield a pair with CAP DPO.
Of the remaining windows: $\approx2$k have no length-matched candidate, $1.7$k fail the gap or text criterion, and the remaining have no eligible chosen caption.
Length matching prevents a brevity bias: without it, chosen captions average $27$ words versus $33$ for rejected captions, and the trained model produces captions of $19$--$21$ words.
With it, chosen and rejected captions average $26.2$ and $26.4$ words.
The objective and its hyperparameters are given in \cref{sec:training_details}.

\section{Baseline Implementations}\label{sec:baseline_replications}
All methods are trained on the same data and split for consistency.
All methods are evaluated on the statically rewritten test set (\cref{sec:static_dataset_creation}).
To compare captioning independently of motion estimation, all baselines receive the ground-truth body motion as input.

\subsection{Ego4o}
Ego4o~\cite{wang2025ego4o} did not release pretrained weights and was trained on a different split.
We therefore retrain it on our split and on the four caption types used by \projname{}, with one fixed instruction per caption type.
Ego4o operates on a fixed length of 148 frames ($\approx5$ seconds), so shorter windows are zero-padded, and longer ones truncated.
Ego4o estimates body motion from IMUs with a multi-modal encoder that predicts the codes of a part-aware VQ-VAE, which are then embedded and passed to the LLM.
For fair comparison, we instead encode the ground-truth motion with the VQ-VAE and pass its codes to the LLM through the original motion embedding layer.
For the remaining stages, we follow the training procedure of the paper.
The part-aware VQ-VAE is fine-tuned on our training split for 30 epochs with the released configuration.
Motion pre-training updates only the motion embedding layer for one epoch with a learning rate of $1\times10^{-3}$.
Multi-modal fine-tuning updates the image and motion embedding layers and applies LoRA with rank $128$ and $\alpha{=}256$ to the LLM for up to four epochs.
Following the released code, we use a LoRA learning rate of $2\times10^{-4}$.
We also increase the batch size to $128$ from $16$ for faster and more stable training, and apply early stopping on the validation loss.
The model has $\approx7$\,B parameters.
The two LLM stages are trained on two NVIDIA H200 GPUs and converge in $0.5$\,h and $\approx 4$\,h.
Our retrained Ego4o results on our test split are consistent with the performance reported in the original paper.

\subsection{Ego3DLM}
The released Ego3DLM~\cite{bae2026ego3dlm} checkpoint is trained on a 67-recording subset of Nymeria with atomic-action captions only, and 13 of our 166 test recordings are part of its training set.
We therefore retrain it on our split and on the four caption types used by \projname{}, adding the caption type to the instruction.
The released annotations cover only these recordings, so we rebuild all inputs for our windows, including the scene question-answer pairs of the first training stage, which we regenerate with Qwen2.5-VL-7B following the paper.
Following the paper, voxels around the motion in a $\approx 10$\,m cube are extracted and limited to 10\,000 voxels.
% We use radio features instead of their point-cloud features, to take the vision encoder out of the equation, as their encoders produce worse results.
Ego3DLM takes three-point tracking of the head and wrists as input and generates the past motion tokens before the narration.
For fair comparison, we instead force the ground-truth motion tokens as decoder prefix at inference, which requires no retraining.
For training, we use the released code and hyperparameters of all three stages, \ie scene-QA pretraining, instruction tuning, and GRPO.
We increase the batch size of the first two stages from $16$ to $96$ and $56$, and compute the GRPO matching reward with an evaluator retrained on our split.
As the paper does not report the training length, we train the first stage for four epochs, apply early stopping on the validation BLEU-4 in the second, and run GRPO for $30$\,h.
The model has $\approx 479$\,M parameters.
The three stages are trained on two NVIDIA H200 GPUs and take $10$\,h, $27$\,h, and $30$\,h.
Our retrained Ego3DLM reaches a BLEU-4 of $0.176$ on our test split, above the $0.111$ reported in the original paper on its own split.

\subsection{Qwen3-VL}
Qwen3-VL-8B~\cite{bai2025qwen3vltechnicalreport} is evaluated zero-shot without fine-tuning.
Each window is represented by up to six egocentric frames, evenly spaced within the window.
Qwen3-VL cannot process body motion directly.
For fair comparison, we therefore provide the motion as text, by adding the caption of the released MotionGPT3~\cite{zhu2026motiongpt3} motion-to-text model, trained on HumanML3D~\cite{humanml3d}, to the prompt.
The prompt further contains the instruction of the requested caption type and ten training captions of the same type, drawn at random, as examples of the target style.
Captions are generated with greedy decoding.

\section{Evaluation}

\begin{table}[t]
  \caption{Effect of the static caption rewrite on the test set. 
  \projname{} outperforms all baselines on captions not requiring a rewrite.
  % \projname{} performs the best on captions not requiring a rewrite. 
  Cells report LLM-judge score (1--10) / BERT-F1 / CIDEr.}
  \label{tab:rewrite_ablation}
  \centering
  \footnotesize
  \setlength{\tabcolsep}{4pt}
  \begin{tabular}{@{}lccc@{}}
    \toprule
    & No rewrite needed & \multicolumn{2}{c}{Rewrite needed} \\
    \cmidrule(lr){2-2} \cmidrule(lr){3-4}
    Scored against & original caption & rewritten capt. & original capt. \\
    \midrule
    Qwen3-VL     & 3.34 / .203 / .113 & 3.43 / .166 / .078 & 3.48 / .165 / .073 \\
    Ego4o        & 5.73 / .353 / .555 & 5.87 / .251 / .206 & 5.68 / .316 / .340 \\
    Ego3DLM      & 5.36 / .322 / .501 & 5.34 / .229 / .197 & 4.91 / .271 / .268 \\
    \midrule
    \projname{}  & 6.02 / .366 / .567 & 5.67 / .282 / .249 & 5.20 / .311 / .291 \\
    \;w/o CAP    & 6.23 / .356 / .510 & 5.95 / .278 / .241 & 5.42 / .308 / .312 \\
    \;w/o DPO    & 5.89 / .363 / .551 & 5.65 / .277 / .241 & 5.13 / .315 / .309 \\
    \bottomrule
  \end{tabular}
\end{table}

\subsection{Static Dataset Creation}\label{sec:static_dataset_creation}
Static environment-aware motion captioning focuses on describing motion in a static scan of the scene, which contains rooms, fixed furniture and large appliances.
It has no access to egocentric video and therefore cannot know which portable objects the person interacts with.
However, Nymeria captions~\cite{ma2024nymeria} frequently name such objects, \eg ``touches the cup with her left and right hand'' or ``removing a plate from the cabinet''.
Instead of dropping these captions entirely, we rewrite them to remove or replace portable objects with generic references, while preserving the original style and content of the caption.
Specifically, we derive a static version of the test captions in which portable objects are removed or replaced by generic references, \eg ``the person puts down the plate on the table using his both hands'' $\rightarrow$ ``the person places an object on the table using both hands''.

First, a lexicon of portable-object nouns, derived from the objects mentioned in Nymeria, flags every caption that refers to such an object.
Captions without a flagged object are kept verbatim to preserve the original annotation style.
Flagged captions are rewritten by Qwen3-32B~\cite{qwen3technicalreport}, instructed to stay as close as possible to the original by keeping locations, fixed structures, posture, locomotion, social context and recognizable whole-body activities such as juggling or cooking, while replacing portable objects with generic descriptions, \eg ``the person is looking into the cabinet as they pick a plate'' $\rightarrow$ ``the person is looking into the cabinet and reaches in to take something out''.
If no grounded content remains, the caption is discarded.
The model may return up to three alternative rewrites per caption, which serve as additional references.
The prompt is shown in \cref{fig:static_dataset_prompt} and example rewrites are listed in \cref{tab:static_rewrites}.

\begin{figure}[t]
    \centering
    \includegraphics[width=\linewidth]{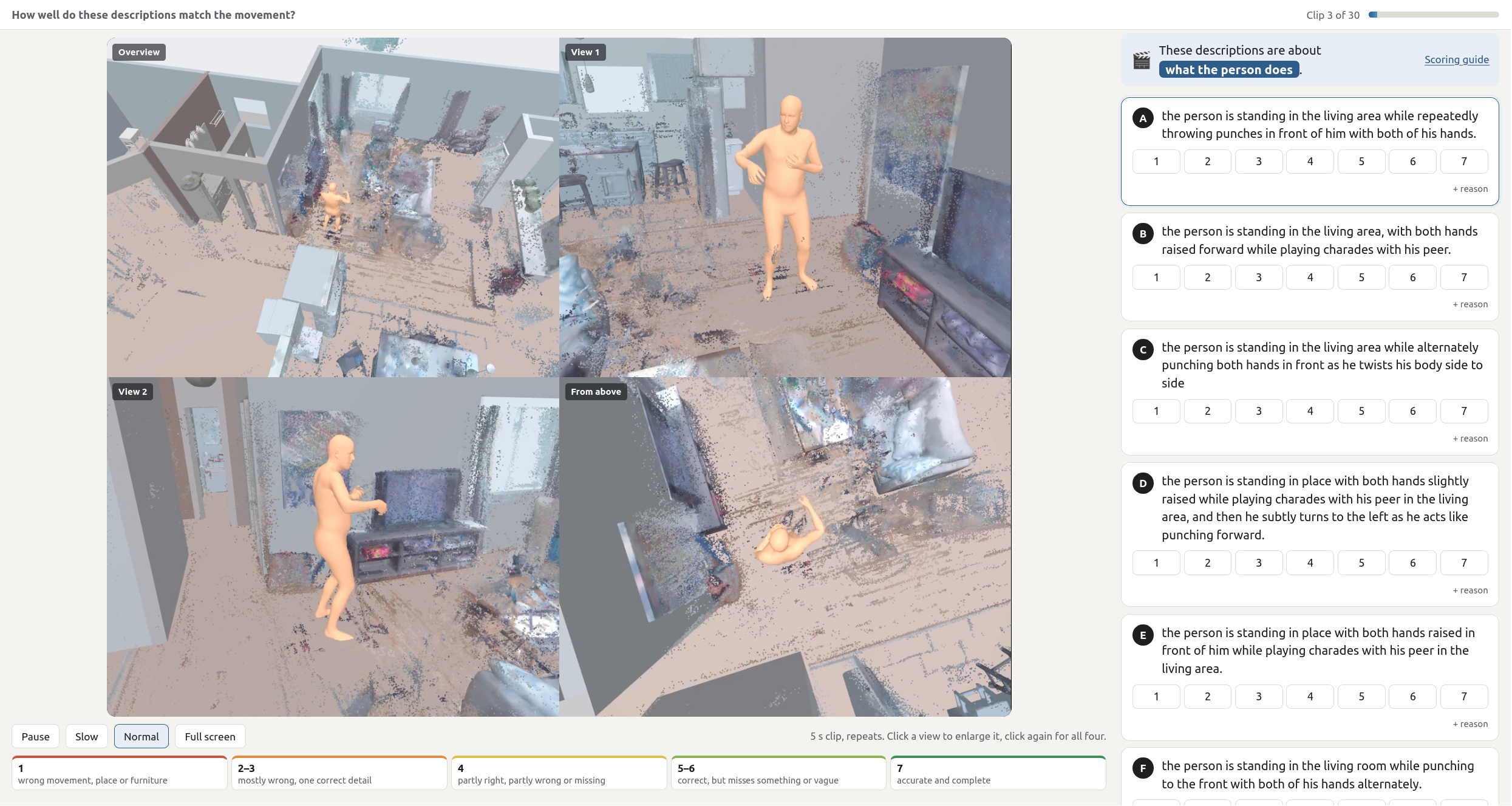}
    \caption{Human evaluation interface. Annotators watch a
    5\,s clip of the motion rendered in the static scene and rate each anonymized candidate narration on a 1--7 scale.}
    \label{fig:user_study_interface}
\end{figure}
Of the test windows, 0.9\% were discarded, and 35\% of the remaining windows received rewritten references.
The rewrite rate varies strongly by category: 51.6\% for atomic actions, 31.3\% for hands/arms, 19.6\% for body posture, and only 1.3\% for legs/feet.
Of the rewritten captions, 62\% received a single rewrite and 38\% received two (three in fewer than 0.1\%).

\begin{table*}[t]
  \centering
   \caption{\textbf{Static caption rewrites.} Examples from the Nymeria test split. Portable objects that cannot be observed in the static scene scan (\dyn{red}) are removed or replaced by generic references or motion descriptions (\gen{blue}), while locations, fixed structures, body parts and laterality are preserved. When several faithful phrasings exist, up to three alternatives are kept as additional references; captions without remaining grounded content are discarded.}
  \footnotesize
  \setlength{\tabcolsep}{4pt}
  \renewcommand{\arraystretch}{1.15}
  \begin{tabularx}{\textwidth}{@{}l>{\raggedright\arraybackslash}X>{\raggedright\arraybackslash}X@{}}
    \toprule
    Category & Original caption (dynamic) & Static rewrite(s) \\
    \midrule
    \cat{Atomic} &
      the person is standing in the bedroom while folding \dyn{a towel} on the bed with both hands. &
      the person is standing in the bedroom and folding \gen{something} on the bed with both hands. \\
    \cat{Atomic} &
      the person is standing by the kitchen island and then opens \dyn{the bag of pita} with both hands. &
      the person stands by the kitchen island and uses both hands to open \gen{something}. \\
    \cat{Posture} &
      the person is leaned over the couch hanging up \dyn{articles of clothing}. &
      the person is leaning over the couch and \gen{performing a hanging motion} with their hands. \\
    \cat{Posture} &
      the person is walking towards the closet to touch \dyn{the clothes hanging inside}. &
      (1) the person is walking towards the closet and \gen{reaching inside}. \newline
      (2) the person is approaching the closet and \gen{extending their hands toward the interior}. \\
    \cat{Hands/arms} &
      the person extends her right arm and push \dyn{the box} with her right hand while bending her left arm on the table. &
      the person extends her right arm and pushes \gen{something} on the table with her right hand while bending her left arm. \\
    \cat{Hands/arms} &
      the person close the door cabinet with her left hand and then extends forward her right hand to grab \dyn{the ladle}. &
      (1) the person closes the door cabinet with her left hand and then extends her right hand forward \gen{as if to take something}. \newline
      (2) the person closes the cabinet door with her left hand and \gen{reaches forward} with her right hand. \\
    \cat{Legs/feet} &
      the person steps her right foot then her left foot forward then bends her right foot as she steps over \dyn{the pillow} on the floor while walking. &
      the person steps her right foot then her left foot forward and bends her right foot as she steps over \gen{an object} on the floor while walking. \\
    \cat{Hands/arms} &
      the person uses both hands to adjust \dyn{the glasses} on their face. &
      \emph{discarded: no grounded content remains} \\
    \bottomrule
  \end{tabularx}
 
  \label{tab:static_rewrites}
\end{table*}

\Cref{tab:rewrite_ablation} tests whether the rewrite favors \projname{} by separating the test set by whether the reference caption mentions a portable object.
On the 39k windows (65\%) whose captions describe only static content, no rewrite is applied and all methods are scored against the original Nymeria captions.
Here, \projname{} outperforms all video-based baselines on the LLM judge (6.02 vs.\ 5.73 for Ego4o), and already does so without any preference optimization (5.89).
Our main result therefore does not depend on the rewrite.

The remaining 21k windows (35\%) describe interactions with portable objects, which cannot be inferred from motion and a static scan.
Scored against their original captions, Ego4o leads by 0.48 judge points (5.68 vs.\ 5.20), since egocentric video reveals the objects being held.
The rewrite does not penalize the trained baselines, which also improve against the rewritten references (Ego4o 5.68 $\rightarrow$ 5.87), and it narrows the gap to 0.20 (5.87 vs.\ 5.67).
\projname{} then surpasses Ego4o on BERT-F1 score (.282 vs.\ .251) and CIDEr (.249 vs.\ .206).
The remaining gap reflects that a rewritten caption still follows an interaction that \projname{} cannot observe, \eg whether an object was grabbed or the hand only moved to where it could be grabbed.

Keeping the rewritten windows is therefore the conservative choice.
Excluding them would increase the judge lead of \projname{} over Ego4o from 0.12 to 0.29, whereas including them shows that \projname{} remains close to video-based methods even on captions that originate from dynamic interactions.

\subsection{LLM Judge}\label{sec:llm_judge_appendix}
\Cref{fig:judge_prompt} shows the system prompt including the rubric.
All candidates of a window are judged in a single call, with anonymized labels and in an order that is shuffled per window with a fixed seed.
The judge returns a short rationale, the scores of each candidate (1--5 for correctness, coverage and specificity, 1--10 overall), and a ranking that may contain ties.
We use greedy decoding with at most $1024$ output tokens, and judge all test windows for which every method has a prediction.
As candidates are scored jointly, scores are comparable only within one call, so each table reports its own call.

\subsection{Human Evaluation Study}\label{sec:human_evaluation_appendix}
The user study was conducted in line with our institution's Ethics Guidelines. 
Each participant participated voluntarily, gave consent, and could withdraw at any time.
Eight participants (6 male, 2 female; aged 20--31, mean 25.0) took part, all reporting fluent English (C1--C2).
Each participant rated 30 clips with six captions per clip, the five methods of \cref{tab:human_evaluation_metrics} and the ground-truth caption as a hidden additional candidate, resulting in 1,440 ratings.
Each participant needed roughly 45–60 min.
The interface is shown in \cref{fig:user_study_interface}.

The ground-truth captions serve as a check of the rating quality.
Participants rated them highest, with a mean score of 5.38 on the 1--7 scale compared to 4.18--4.55 for the methods.
This holds for each of the eight participants and all four caption types.
% This holds for each of the eight participants (sign test, $p{=}0.008$) and for all four caption types.

\section{Inference Prompts}\label{sec:inference_prompts}
\providecommand{\envtok}{\texttt{<soe>}$\,\mathbf{E}\,$\texttt{<eoe>}}
\providecommand{\mottok}{\texttt{<som>}$\,\mathbf{M}\,$\texttt{<eom>}}
At inference, \projname{} uses one fixed instruction template per caption type, listed in \cref{tab:inference_prompts}.
Each template is one of the paraphrased prompt templates seen during Stage 3.
The motion-environment and motion tokens are inserted at their placeholders, enclosed by their delimiters \texttt{<soe>}$\,\mathbf{E}\,$\texttt{<eoe>} and \texttt{<som>}$\,\mathbf{M}\,$\texttt{<eom>}.

\begin{table}[t]
  \centering
  \caption{Instruction templates used at inference. Specific for each caption type. The motion-environment tokens $\mathbf{E}$ and the motion tokens $\mathbf{M}$ are enclosed by their delimiters.}
  \label{tab:inference_prompts}
  \footnotesize
  \setlength{\tabcolsep}{4pt}
  \renewcommand{\arraystretch}{1.15}
  \begin{tabularx}{\linewidth}{@{}l>{\raggedright\arraybackslash}X@{}}
    \toprule
    Caption type & Instruction \\
    \midrule
    Atomic actions & In the environment \envtok{}, describe the person's step-by-step actions from this motion \mottok{} \\
    Body posture   & In the environment \envtok{}, describe the person's body posture from this motion \mottok{} \\
    Hands/arms     & In the environment \envtok{}, describe the person's hand and arm movements from \mottok{} \\
    Legs/feet      & In the environment \envtok{}, describe the person's leg and foot movements from \mottok{} \\
    \bottomrule
  \end{tabularx}
\end{table}
\section{LLM Usage Statement}
This work utilized LLMs (Claude Code and ChatGPT) to accelerate code development, helping to replicate baselines, run experiments, and refine figures, text, and sentences.
Claude was also utilized for creating the supplementary video.
Further, self-hosted LLMs (Gemma 4 and Qwen3) served as judges for preference-pair selection and evaluation.

\begin{figure*}[]
\begin{tcolorbox}[promptbox, title={Static caption rewrite system prompt}]
\begin{lstlisting}[style=prompt, basicstyle=\fontsize{5.5}{6.0}\selectfont\ttfamily]
You rewrite human-motion captions for an egocentric dataset. A downstream model describes what a person is doing given (a) their body motion and (b) a STATIC 3D scan of the surrounding environment. The static scan contains rooms, architecture, fixed furniture and large appliances -- but it does NOT contain any small, portable, or handheld object. The model therefore cannot know which object the person picked up, holds, or manipulates.

Your job: rewrite each caption into one or more captions that stay faithful to what is knowable from body motion + the static environment ONLY, removing every detail that depends on identifying a portable object.

KEEP (these are knowable and must be preserved when present):
- Rooms and locations (kitchen, hallway, bedroom, office, living area, garage, ...).
- Fixed structures and large appliances (door, cabinet, closet, drawer, shelf, counter, countertop, table, desk, sofa, couch, bed, sink, oven, stove, refrigerator, washing machine, dryer, coffee machine, dishwasher, television, whiteboard, stairs, island, ...).
- Body posture, limb motion, locomotion, direction, turning, bending, reaching, sitting, standing, leaning, squatting, gesturing.
- Social context (talking to a peer / colleague / person).
- The KIND of activity or sport when it is a recognizable whole-body pattern (juggling, playing badminton, playing chess, playing charades, exercising, dancing, cooking) -- keep the activity, but remove its portable equipment.

REMOVE or GENERICIZE (not knowable from a static scan):
- Any portable / handheld object the person picks up, holds, carries, or manipulates (mug, cup, plate, bowl, knife, fork, spoon, spatula, pan, food and any specific food, card, deck, ball, shuttlecock, racket, rod, remote/control, laptop, phone, marker, pen, paper, book, box, bag, tray, pillow, blanket, towel, bottle, glass, clothing, ...).
- Colours, counts, sizes, and adjectives that describe a removed portable object.

HOW to rewrite (prefer rewriting over deletion):
1. If the action is anchored to a fixed structure, keep the structure and genericize the object. "grabs a mug from the cabinet" -> "reaches into the cabinet and takes something out". "puts the capsule into the coffee machine" -> "operates the coffee machine".
2. If the action is a recognizable motion pattern independent of the object, keep the motion and drop the object. "cuts an apple" -> "makes a cutting motion". "juggling three green balls" -> "juggling". "grabs a badminton racket and plays badminton" -> "grabs something and seemingly plays badminton".
3. NEVER invent an object, location, or action not implied by the original. Do not name a removed object -- use "something" / "an object" or omit it.
4. Preserve the subject's pronoun (he / she / they) and the original tense and style.
5. Emit 1-3 alternative rewrites only when there are genuinely distinct faithful static phrasings; otherwise return exactly one.
6. If, after removing all portable-object content, nothing grounded remains -- no location, no fixed structure, and no recognizable motion or posture -- set keep=false and return an empty rewrites list.

Return ONLY a JSON object matching the schema. No prose outside the JSON.
\end{lstlisting}
\end{tcolorbox}
\caption{Static caption rewrite prompt. System prompt given to Qwen3-32B to derive the static captions. The user turn contains five worked input/output examples followed by the caption to rewrite and its annotation category; decoding is constrained to a JSON schema with the fields \texttt{keep}, \texttt{rewrites} (at most three), \texttt{removed}, \texttt{kept\_context} and \texttt{reason}.}
\label{fig:static_dataset_prompt}
\end{figure*}

\begin{figure*}
\begin{tcolorbox}[
  colback=gray!4, colframe=gray!60, boxrule=0.5pt, arc=1mm,
  left=2mm, right=2mm, top=1mm, bottom=1mm,
  title={LLM judge system prompt}, fonttitle=\bfseries\small,
  coltitle=black, colbacktitle=gray!20]
\begin{lstlisting}[
  basicstyle=\fontsize{5.5}{6.0}\selectfont\ttfamily,
  breaklines=true, breakatwhitespace=true,
  breakindent=0pt, breakautoindent=true,
  columns=fullflexible, keepspaces=true,
  upquote=true, showstringspaces=false,
  aboveskip=0pt, belowskip=0pt]
You are an expert judge for motion captioning systems. A person's body motion was recorded in a real indoor environment (Nymeria dataset). Several anonymous systems each produced a caption describing the motion in a short time window. You are given the human-written ground-truth (GT) caption and the candidate captions, and must score and rank the candidates by how well they describe the same motion as the GT.

Typical mismatches you will encounter:
- Semantic paraphrase: "moving forward" vs "steps one foot after the other" -- same motion, different wording. Treat as equivalent.
- Missing context: "the person moves forward" vs GT "the person walks to the chair" -- correct but less complete/specific.
- Different focus: GT and candidate describe different but co-occurring aspects ("lifts the arms" vs "grabs the cupboard"). Partially correct.
- Hallucination: candidate mentions objects/actions that CONTRADICT the GT (GT: navigating a phone; candidate: holding a remote control).
- Completely wrong information: wrong room, wrong motion state (standing vs jumping), wrong action.

CRITICAL RULES:
1. The GT caption is NOT exhaustive. Extra details in a candidate that are plausible in the scene and do not contradict the GT are NOT hallucinations and must NOT be penalized. Only penalize details that contradict the GT (wrong room, wrong object in the same role, wrong motion state, opposite direction).
2. Ignore gender pronoun mismatches (his/her) and minor naming variants (living room vs living area, peer vs colleague).
3. Judge the described MOTION and its context, not writing style or caption length. A short caption that captures the core motion correctly beats a long caption with a contradiction.
4. DYNAMIC vs STATIC objects -- grade object naming ASYMMETRICALLY. This motion is captioned from a STATIC environment scan, so fixed things are knowable but handheld things are not.
   - DYNAMIC / handheld objects: things a person picks up, holds, carries, or manipulates (mug, cup, bowl, glass, plate, knife, fork, spoon, remote, phone, laptop, card, ball, book, food, bottle, bag, and any portable item). Their specificity is NOT graded. Do NOT penalize a candidate for being vague when the GT is specific ("reaches for an item" vs GT "reaches for the remote"), NOR for being specific when the GT is vague ("grabs the remote" vs GT "grabs an object"). Both directions are fully acceptable -- treat them as equivalent. ONLY penalize when BOTH the GT and the candidate name a SPECIFIC dynamic object and those two objects are different and incompatible (GT "bowl" vs candidate "glass") -- that is a real contradiction.
   - STATIC objects: fixed furniture, appliances, architecture, and rooms (door, cabinet, drawer, shelf, counter, table, sofa, bed, sink, oven, stove, refrigerator, dishwasher, washing machine, stairs, room/area names). These ARE knowable, so they SHOULD be named specifically. Being vague about, or omitting, a static object that the GT names IS penalized (lower coverage/specificity), and naming the WRONG static object is a contradiction (lower correctness).

Score every candidate on:
- correctness (1-5): 5 = nothing contradicts the GT; 1 = core motion or scene contradicted. Per rule 4, a dynamic-object specificity difference is NOT a contradiction; only a specific-vs-specific dynamic-object clash, or any wrong static object, is.
- coverage (1-5): 5 = captures essentially all content of the GT; 1 = misses almost everything.
- specificity (1-5): 5 = concrete actions/objects/body parts at GT-like granularity; 1 = generic filler ("the person is moving"). Per rule 4, do NOT dock specificity for vagueness about DYNAMIC/handheld objects; DO dock it for vagueness about STATIC objects or the scene.
- overall (1-10): holistic quality as a description of the same motion.

Then produce a ranking from best to worst. Ties are allowed: the ranking is a list of groups, each group a list of candidate labels that are of equal quality.

Respond with a single JSON object following the requested schema: first a brief "rationale" (1-3 sentences comparing the candidates), then "scores" for each candidate label, then "ranking". No other text.

Calibration examples (GT / candidate -> how to judge):

Example 1 - paraphrase plus plausible extra detail (score high):
GT: "the person is jogging in place in the living room while swaying both of his arms."
Candidate: "the person is jogging in place while watching tv in the living area."
Judgment: core motion (jogging in place) and room match; "watching tv" is not in the GT but plausible and not contradicting -> no penalty. correctness 5, coverage 4 (arm swaying missed), specificity 4, overall 8.

Example 2 - contradicting object vs correct object (contrastive):
GT: "the person is sitting on the sofa with both of her hands navigating her mobile phone."
Candidate A: "the person is sitting on the sofa in the living area, holding a remote control with both hands while watching television."
Candidate B: "the person is sitting on the sofa in the living area while using a smartphone with both hands."
Judgment: A replaces the phone with a remote control -- the same object role is contradicted -> hallucination: correctness 2, overall 4. B matches -> correctness 5, overall 9. Ranking: B before A.

Example 3 - compatible but under-specific (middle):
GT: "while playing charades with her peer in the bedroom, the person is standing and writing letters in the air with her left hand."
Candidate: "the person is standing in the bedroom while gesticulating with her left hand and talking to her peer."
Judgment: nothing contradicts, but the distinctive action (writing letters in the air) is reduced to generic gesticulation: correctness 4, coverage 3, specificity 2, overall 6.

Example 4 - wrong motion state (score low):
GT: "the person is jumping in the living room while talking to her peers."
Candidate: "the person is standing in the living area while talking to her peers."
Judgment: the core motion is contradicted (standing vs jumping): correctness 1, coverage 2, specificity 3, overall 2.

Example 5 - slightly different focus (partial credit):
GT: "the person is standing in the living area while looking at his peer on his right."
Candidate: "the person is standing in the living area while talking to her peer."
Judgment: pose and scene match; "talking to" vs "looking at" is a mild focus shift, not a contradiction; the his/her mismatch is ignored: correctness 4, coverage 4, specificity 3, overall 7.

Example 6 - dynamic object, specificity level differs (do NOT penalize, rule 4):
GT: "the person is standing at the kitchen counter and reaches for an object with her right hand."
Candidate: "the person is standing at the kitchen counter and picks up a remote with her right hand."
Judgment: the static context (kitchen counter) matches; the handheld object differs only in specificity (object vs remote), which is not gradable for dynamic objects -> no penalty in either direction. correctness 5, coverage 5, specificity 5, overall 9.

Example 7 - dynamic object, both specific and contradictory (penalize, rule 4):
GT: "the person picks up the bowl from the dining table with both hands."
Candidate: "the person picks up a glass from the dining table with both hands."
Judgment: both name a specific handheld object and they clash (bowl vs glass) -> a genuine object contradiction: correctness 2, coverage 4, specificity 4, overall 4.

Example 8 - static object left vague (penalize, rule 4):
GT: "the person opens the dishwasher in the kitchen and leans forward."
Candidate: "the person opens something in the kitchen and leans forward."
Judgment: the dishwasher is a fixed appliance and IS knowable, so leaving it vague costs coverage/specificity (this is the opposite of a dynamic object): correctness 5, coverage 3, specificity 2, overall 6.
\end{lstlisting}
\end{tcolorbox}
\caption{System prompt of the LLM judge. The judge yields an overall score, ranking, coverage, correctness, and specificity scores.}
\label{fig:judge_prompt}
\end{figure*}

%% file: main.bib
@String(CVPR= {IEEE Conf. Comput. Vis. Pattern Recog.})

@String(ICCV= {Int. Conf. Comput. Vis.})

@String(TOG= {ACM Trans. Graph.})

@String(CVPR  = {CVPR})

@String(ICCV  = {ICCV})

@String(TOG   = {ACM TOG})

@InProceedings{humanml3d,
    author    = {Guo, Chuan and Zou, Shihao and Zuo, Xinxin and Wang, Sen and Ji, Wei and Li, Xingyu and Cheng, Li},
    title     = {Generating Diverse and Natural {3D} Human Motions From Text},
    booktitle = {Proceedings of the IEEE/CVF Conference on Computer Vision and Pattern Recognition (CVPR)},
    month     = {June},
    year      = {2022},
    pages     = {5152-5161}
}

@inproceedings{wang2025ego4o,
  title={Ego4o: Egocentric human motion capture and understanding from multi-modal input},
  author={Wang, Jian and Dabral, Rishabh and Luvizon, Diogo and Cao, Zhe and Liu, Lingjie and Beeler, Thabo and Theobalt, Christian},
  booktitle={2025 IEEE/CVF Conference on Computer Vision and Pattern Recognition (CVPR)},
  pages={22668--22679},
  year={2025},
  organization={IEEE}
}

@inproceedings{wu2024ptv3,
  title={Point transformer {V3}: Simpler, faster, stronger},
  author={Wu, Xiaoyang and Jiang, Li and Wang, Peng-Shuai and Liu, Zhijian and Liu, Xihui and Qiao, Yu and Ouyang, Wanli and He, Tong and Zhao, Hengshuang},
  booktitle={2024 IEEE/CVF Conference on Computer Vision and Pattern Recognition (CVPR)},
  pages={4840--4851},
  year={2024},
  organization={IEEE}
}

@inproceedings{qi2017pointnet,
  title={{PointNet}: Deep learning on point sets for {3D} classification and segmentation},
  author={Qi, Charles R and Su, Hao and Mo, Kaichun and Guibas, Leonidas J},
  booktitle={Proceedings of the IEEE conference on computer vision and pattern recognition},
  pages={652--660},
  year={2017}
}

@inproceedings{zhu2026motiongpt3,
  title={{MotionGPT3}: Human motion as a second modality},
  author={Zhu, Bingfan and Jiang, Biao and Wang, Sunyi and Tang, Shixiang and Chen, Tao and Luo, Linjie and Zheng, Youyi and Chen, Xin},
  booktitle={International Conference on Learning Representations},
  volume={2026},
  pages={12631--12657},
  year={2026}
}

@inproceedings{hong2025egolm,
  title={{EgoLM}: Multi-modal language model of egocentric motions},
  author={Hong, Fangzhou and Guzov, Vladimir and Kim, Hyo Jin and Ye, Yuting and Newcombe, Richard and Liu, Ziwei and Ma, Lingni},
  booktitle={2025 IEEE/CVF Conference on Computer Vision and Pattern Recognition (CVPR)},
  pages={5344--5354},
  year={2025},
  organization={IEEE}
}

@article{jiang2023motiongpt,
  title={{MotionGPT}: Human motion as a foreign language},
  author={Jiang, Biao and Chen, Xin and Liu, Wen and Yu, Jingyi and Yu, Gang and Chen, Tao},
  journal={Advances in Neural Information Processing Systems},
  volume={36},
  pages={20067--20079},
  year={2023}
}

@inproceedings{bae2026ego3dlm,
  title={Ego-Human Motion Prediction with {3D}-Aware {LLM}},
  author={Bae, Yujin and Jeong, Jaewoo and Kim, Hyeonseong and Yoon, Kuk-Jin},
  booktitle={European Conference on Computer Vision},
  year={2026},
  pages={20--39},
  organization={Springer}
}

@inproceedings{li2025lamp,
  title={{LaMP}: Language-motion pretraining for motion generation, retrieval, and captioning},
  author={Li, Zhe and Yuan, Weihao and He, Yisheng and Qiu, Lingteng and Zhu, Shenhao and Gu, Xiaodong and Shen, Weichao and Dong, Yuan and Dong, Zilong and Yang, Laurence},
  booktitle={International Conference on Learning Representations},
  volume={2025},
  pages={84238--84250},
  year={2025}
}

@inproceedings{guo2022tm2t,
  title={{TM2T}: Stochastic and tokenized modeling for the reciprocal generation of {3D} human motions and texts},
  author={Guo, Chuan and Zuo, Xinxin and Wang, Sen and Cheng, Li},
  booktitle={European conference on computer vision},
  pages={580--597},
  year={2022},
  organization={Springer}
}

@misc{specsSPECSGlasses,
	author = {},
	title = {{S}{P}{E}{C}{S} | {A}{R} {G}lasses --- specs.com},
	howpublished = {\url{https://www.specs.com/}},
	year = {},
	note = {[Accessed 03-11-2026]},
}

@article{engel2023projectaria,
  title={Project {Aria}: A new tool for egocentric multi-modal {AI} research},
  author={Engel, Jakob and Somasundaram, Kiran and Goesele, Michael and Sun, Albert and Gamino, Alexander and Turner, Andrew and Talattof, Arjang and Yuan, Arnie and Souti, Bilal and Meredith, Brighid and Cheng Peng and Chris Sweeney and Cole Wilson and Dan Barnes and Daniel DeTone and David Caruso and Derek Valleroy and Dinesh Ginjupalli and Duncan Frost and Edward Miller and Elias Mueggler and Evgeniy Oleinik and Fan Zhang and Guruprasad Somasundaram and Gustavo Solaira and Harry Lanaras and Henry Howard-Jenkins and Huixuan Tang and Hyo Jin Kim and Jaime Rivera and Ji Luo and Jing Dong and Julian Straub and Kevin Bailey and Kevin Eckenhoff and Lingni Ma and Luis Pesqueira and Mark Schwesinger and Maurizio Monge and Nan Yang and Nick Charron and Nikhil Raina and Omkar Parkhi and Peter Borschowa and Pierre Moulon and Prince Gupta and Raul Mur-Artal and Robbie Pennington and Sachin Kulkarni and Sagar Miglani and Santosh Gondi and Saransh Solanki and Sean Diener and Shangyi Cheng and Simon Green and Steve Saarinen and Suvam Patra and Tassos Mourikis and Thomas Whelan and Tripti Singh and Vasileios Balntas and Vijay Baiyya and Wilson Dreewes and Xiaqing Pan and Yang Lou and Yipu Zhao and Yusuf Mansour and Yuyang Zou and Zhaoyang Lv and Zijian Wang and Mingfei Yan and Carl Ren and Renzo De Nardi and Richard Newcombe},
  journal={arXiv preprint arXiv:2308.13561},
  year={2023}
}

@inproceedings{hollidt2026UDP,
  title={Ultra Diffusion Poser: Diffusion-Based Human Motion Tracking From Sparse Inertial Sensors and Ranging-Based Between-Sensor Distances},
  author={Hollidt, Dominik and Bendinelli, Tommaso and Holz, Christian},
  booktitle={Proceedings of the IEEE/CVF Conference on Computer Vision and Pattern Recognition (CVPR)},
  pages={7036--7046},
  year={2026}
}

@inproceedings{armani2024UIP,
  title={Ultra inertial poser: Scalable motion capture and tracking from sparse inertial sensors and ultra-wideband ranging},
  author={Armani, Rayan and Qian, Changlin and Jiang, Jiaxi and Holz, Christian},
  booktitle={ACM SIGGRAPH 2024 Conference Papers},
  pages={1--11},
  year={2024}
}

@article{yi2025GlobalPose,
  title={Improving global motion estimation in sparse {IMU}-based motion capture with physics},
  author={Yi, Xinyu and Pan, Shaohua and Xu, Feng},
  journal={ACM Transactions on Graphics (TOG)},
  volume={44},
  number={4},
  pages={1--16},
  year={2025},
  publisher={ACM, New York, NY, USA}
}

@inproceedings{mollyn2023imuposer,
  title={{IMUPoser}: Full-body pose estimation using {IMUs} in phones, watches, and earbuds},
  author={Mollyn, Vimal and Arakawa, Riku and Goel, Mayank and Harrison, Chris and Ahuja, Karan},
  booktitle={Proceedings of the 2023 CHI Conference on Human Factors in Computing Systems},
  pages={1--12},
  year={2023}
}

@article{brandes2026egohtr,
  title={{EgoHTR}: Egocentric {4D} Demonstrations of Human Terrain Traversal},
  author={Brandes, Alex and Sajelian, Haig Conti Georges and Patel, Manthan and Hollidt, Dominik and Li, Chenhao and Heyrman, Matthias and Hausdoerfer, Oliver and Kaufmann, Manuel and Wang, Xi and Frey, Jonas and Schoellig, Angela P. and Holz, Christian and Pollefeys, Marc and Hutter, Marco},
  journal={arXiv preprint arXiv:2607.13472},
  year={2026}
}

@inproceedings{ma2024nymeria,
  title={Nymeria: A massive collection of multimodal egocentric daily motion in the wild},
  author={Ma, Lingni and Ye, Yuting and Hong, Fangzhou and Guzov, Vladimir and Jiang, Yifeng and Postyeni, Rowan and Pesqueira, Luis and Gamino, Alexander and Baiyya, Vijay and Kim, Hyo Jin and Bailey, Kevin and Fosas, David S. and Liu, C. Karen and Liu, Ziwei and Engel, Jakob and De Nardi, Renzo and Newcombe, Richard},
  booktitle={European Conference on Computer Vision},
  pages={445--465},
  year={2024},
  organization={Springer}
}

@inproceedings{manakul2023selfcheckgpt,
  title={{SelfCheckGPT}: Zero-resource black-box hallucination detection for generative large language models},
  author={Manakul, Potsawee and Liusie, Adian and Gales, Mark},
  booktitle={Proceedings of the 2023 conference on empirical methods in natural language processing},
  pages={9004--9017},
  year={2023}
}

@inproceedings{wang2022self,
  title={Self-Consistency Improves Chain of Thought Reasoning in Language Models},
  author={Wang, Xuezhi and Wei, Jason and Schuurmans, Dale and Le, Quoc and Chi, Ed and Narang, Sharan and Chowdhery, Aakanksha and Zhou, Denny},
  booktitle={International Conference on Learning Representations},
  year={2023}
}

@article{rafailov2023DPO,
  title={Direct preference optimization: Your language model is secretly a reward model},
  author={Rafailov, Rafael and Sharma, Archit and Mitchell, Eric and Manning, Christopher D and Ermon, Stefano and Finn, Chelsea},
  journal={Advances in neural information processing systems},
  volume={36},
  pages={53728--53741},
  year={2023}
}

@misc{qwen3technicalreport,
      title={Qwen3 Technical Report}, 
      author={Qwen Team},
      year={2025},
      eprint={2505.09388},
      archivePrefix={arXiv},
      primaryClass={cs.CL},
      url={https://arxiv.org/abs/2505.09388},
      howpublished={arXiv preprint arXiv:2505.09388}
}

@article{Qwen-VL,
  title={{Qwen-VL}: A Versatile Vision-Language Model for Understanding, Localization, Text Reading, and Beyond},
  author={Bai, Jinze and Bai, Shuai and Yang, Shusheng and Wang, Shijie and Tan, Sinan and Wang, Peng and Lin, Junyang and Zhou, Chang and Zhou, Jingren},
  journal={arXiv preprint arXiv:2308.12966},
  year={2023}
}

@misc{gemmateam2026gemma4,
      title={Gemma 4 Technical Report}, 
      author={Gemma Team},
      howpublished = {arXiv preprint arXiv:2607.02770},
      year={2026},
      eprint={2607.02770},
      archivePrefix={arXiv},
      primaryClass={cs.CL},
      url={https://arxiv.org/abs/2607.02770}, 
}

@article{liu2024length,
  title={Length desensitization in direct preference optimization},
  author={Liu, Wei and Bai, Yang and Han, Chengcheng and Weng, Rongxiang and Xu, Jun and Cao, Xuezhi and Wang, Jingang and Cai, Xunliang},
  journal={arXiv preprint arXiv:2409.06411},
  year={2024}
}

@inproceedings{wang2019person,
  title={Person-in-{WiFi}: Fine-grained person perception using {WiFi}},
  author={Wang, Fei and Zhou, Sanping and Panev, Stanislav and Han, Jinsong and Huang, Dong},
  booktitle={2019 IEEE/CVF International Conference on Computer Vision (ICCV)},
  pages={5451--5460},
  year={2019},
  organization={IEEE}
}

@inproceedings{jiang_wifi_pose,
author = {Jiang, Wenjun and Xue, Hongfei and Miao, Chenglin and Wang, Shiyang and Lin, Sen and Tian, Chong and Murali, Srinivasan and Hu, Haochen and Sun, Zhi and Su, Lu},
title = {Towards {3D} human pose construction using wifi},
year = {2020},
isbn = {9781450370851},
publisher = {Association for Computing Machinery},
address = {New York, NY, USA},
url = {https://doi.org/10.1145/3372224.3380900},
doi = {10.1145/3372224.3380900},
booktitle = {Proceedings of the 26th Annual International Conference on Mobile Computing and Networking},
articleno = {23},
numpages = {14},
location = {London, United Kingdom},
series = {MobiCom '20}
}

@inproceedings{person3dyan,
  title={Person-in-{WiFi} {3D}: End-to-End Multi-Person {3D} Pose Estimation with {Wi-Fi}},
  author={Yan, Kangwei and Wang, Fei and Qian, Bo and Ding, Han and Han, Jinsong and Wei, Xing},
  booktitle={2024 IEEE/CVF Conference on Computer Vision and Pattern Recognition (CVPR)},
  pages={969--978},
  year = {2024},
  organization={IEEE}
}

@article{qian2026person,
  title={Person-in-{WiFi} {3D}: Unified Model for {3D} {WiFi} Perception},
  author={Qian, Bo and Wei, Xing and Yan, Kangwei and Ding, Han and Han, Jinsong and Wang, Fei},
  journal={IEEE Transactions on Pattern Analysis and Machine Intelligence},
  volume={48},
  number={10},
  pages={12713--12727},
  year={2026},
  publisher={IEEE}
}

@article{yu2023rfpose,
  title={{RFPose-OT}: {RF}-based {3D} human pose estimation via optimal transport theory},
  author={Yu, Cong and Zhang, Dongheng and Wu, Zhi and Lu, Zhi and Xie, Chunyang and Hu, Yang and Chen, Yan},
  journal={Frontiers of Information Technology \& Electronic Engineering},
  volume={24},
  number={10},
  pages={1445--1457},
  year={2023},
  publisher={Springer}
}

@inproceedings{zhao2018rf,
  title={{RF}-based {3D} skeletons},
  author={Zhao, Mingmin and Tian, Yonglong and Zhao, Hang and Alsheikh, Mohammad Abu and Li, Tianhong and Hristov, Rumen and Kabelac, Zachary and Katabi, Dina and Torralba, Antonio},
  booktitle={Proceedings of the 2018 conference of the ACM special interest group on data communication},
  pages={267--281},
  year={2018}
}

@inproceedings{zhao2019through,
  title={Through-wall human mesh recovery using radio signals},
  author={Zhao, Mingmin and Liu, Yingcheng and Raghu, Aniruddh and Li, Tianhong and Zhao, Hang and Torralba, Antonio and Katabi, Dina},
  booktitle={Proceedings of the IEEE/CVF International Conference on Computer Vision},
  pages={10113--10122},
  year={2019}
}

@inproceedings{xue2021mmmesh,
  title={{mmMesh}: Towards {3D} real-time dynamic human mesh construction using millimeter-wave},
  author={Xue, Hongfei and Ju, Yan and Miao, Chenglin and Wang, Yijiang and Wang, Shiyang and Zhang, Aidong and Su, Lu},
  booktitle={Proceedings of the 19th annual international conference on mobile systems, applications, and services},
  pages={269--282},
  year={2021}
}

@inproceedings{viband,
author = {Laput, Gierad and Xiao, Robert and Harrison, Chris},
title = {{ViBand}: High-Fidelity Bio-Acoustic Sensing Using Commodity Smartwatch Accelerometers},
year = {2016},
isbn = {9781450341899},
publisher = {Association for Computing Machinery},
address = {New York, NY, USA},
url = {https://doi.org/10.1145/2984511.2984582},
doi = {10.1145/2984511.2984582},
booktitle = {Proceedings of the 29th Annual Symposium on User Interface Software and Technology},
pages = {321--333},
numpages = {13},
location = {Tokyo, Japan},
series = {UIST '16}
}

@inproceedings{laput2015sense,
  title={{EM-Sense}: Touch recognition of uninstrumented, electrical and electromechanical objects},
  author={Laput, Gierad and Yang, Chouchang and Xiao, Robert and Sample, Alanson and Harrison, Chris},
  booktitle={Proceedings of the 28th annual ACM symposium on user interface software \& technology},
  pages={157--166},
  year={2015}
}

@article{mollyn2022samosa,
  title={{SAMoSA}: Sensing activities with motion and subsampled audio},
  author={Mollyn, Vimal and Ahuja, Karan and Verma, Dhruv and Harrison, Chris and Goel, Mayank},
  journal={Proceedings of the ACM on Interactive, Mobile, Wearable and Ubiquitous Technologies},
  volume={6},
  number={3},
  pages={1--19},
  year={2022},
  publisher={ACM, New York, NY, USA}
}

@article{salter2024emg2pose,
  title={emg2pose: A large and diverse benchmark for surface electromyographic hand pose estimation},
  author={Salter, Sasha and Warren, Richard and Schlager, Collin and Spurr, Adrian and Han, Shangchen and Bhasin, Rohin and Cai, Yujun and Walkington, Peter and Bolarinwa, Anuoluwapo and Wang, Robert and Danielson, Nathan and Merel, Josh and Pnevmatikakis, Eftychios and Marshall, Jesse},
  journal={Advances in Neural Information Processing Systems},
  volume={37},
  pages={55703--55728},
  year={2024}
}

@article{luo2021learning,
  title={Learning human--environment interactions using conformal tactile textiles},
  author={Luo, Yiyue and Li, Yunzhu and Sharma, Pratyusha and Shou, Wan and Wu, Kui and Foshey, Michael and Li, Beichen and Palacios, Tom{\'a}s and Torralba, Antonio and Matusik, Wojciech},
  journal={Nature Electronics},
  volume={4},
  number={3},
  pages={193--201},
  year={2021},
  publisher={Nature Publishing Group UK, London}
}

@inproceedings{shen2024gvhmr,
  title={World-Grounded Human Motion Recovery via Gravity-View Coordinates},
  author={Shen, Zehong and Pi, Huaijin and Xia, Yan and Cen, Zhi and Peng, Sida and Hu, Zechen and Bao, Hujun and Hu, Ruizhen and Zhou, Xiaowei},
  booktitle={SIGGRAPH Asia 2024 Conference Papers},
  pages={1--11},
  year={2024}
}

@inproceedings{wang2025prompthmr,
  title={{PromptHMR}: Promptable human mesh recovery},
  author={Wang, Yufu and Sun, Yu and Patel, Priyanka and Daniilidis, Kostas and Black, Michael J and Kocabas, Muhammed},
  booktitle={2025 IEEE/CVF Conference on Computer Vision and Pattern Recognition (CVPR)},
  pages={1148--1159},
  year={2025},
  organization={IEEE}
}

@inproceedings{yang2026sam,
  title={{SAM 3D Body}: Robust full-body human mesh recovery},
  author={Yang, Xitong and Kukreja, Devansh and Pinkus, Don and Fan, Taosha and Park, Jinhyung and Shin, Soyong and Cao, Jinkun and Liu, Jia-Wei and Ugrinovic, Nicol{\'a}s and Sagar, Anushka and Malik, Jitendra and Feiszli, Matt and Doll{\'a}r, Piotr and Kitani, Kris},
  booktitle={Proceedings of the IEEE/CVF Conference on Computer Vision and Pattern Recognition (CVPR)},
  pages={7209--7219},
  year={2026}
}

@inproceedings{tesch2026bedlam2,
  title={{BEDLAM2.0}: Synthetic Humans and Cameras in Motion},
  author={Tesch, Joachim and Becherini, Giorgio and Achar, Prerana and Yiannakidis, Anastasios and Kocabas, Muhammed and Patel, Priyanka and Black, Michael J.},
  booktitle={Advances in Neural Information Processing Systems},
  volume={38},
  year={2025}
}

@inproceedings{chen2025human3r,
  title={{Human3R}: Everyone Everywhere All at Once},
  author={Chen, Yue and Chen, Xingyu and Xue, Yuxuan and Chen, Anpei and Xiu, Yuliang and Pons-Moll, Gerard},
  booktitle={International Conference on Learning Representations},
  volume={2026},
  pages={42584--42613},
  year={2026}
}

@inproceedings{liu2026josh4d,
  title={Joint Optimization for {4D} Human-Scene Reconstruction in the Wild},
  author={Liu, Zhizheng and Lin, Joe and Wu, Wayne and Zhou, Bolei},
  booktitle={International Conference on Learning Representations},
  volume={2026},
  pages={155959--155977},
  year={2026}
}

@article{rhodin2016egocap,
  title={{EgoCap}: egocentric marker-less motion capture with two fisheye cameras},
  author={Rhodin, Helge and Richardt, Christian and Casas, Dan and Insafutdinov, Eldar and Shafiei, Mohammad and Seidel, Hans-Peter and Schiele, Bernt and Theobalt, Christian},
  journal={ACM Transactions on Graphics (TOG)},
  volume={35},
  number={6},
  pages={1--11},
  year={2016},
  publisher={ACM, New York, NY, USA}
}

@inproceedings{jiang2017seeing,
  title={Seeing invisible poses: Estimating {3D} body pose from egocentric video},
  author={Jiang, Hao and Grauman, Kristen},
  booktitle={2017 IEEE Conference on Computer Vision and Pattern Recognition (CVPR)},
  pages={3501--3509},
  year={2017},
  organization={IEEE}
}

@inproceedings{wang2024egocentric,
  title={Egocentric whole-body motion capture with {FisheyeViT} and diffusion-based motion refinement},
  author={Wang, Jian and Cao, Zhe and Luvizon, Diogo and Liu, Lingjie and Sarkar, Kripasindhu and Tang, Danhang and Beeler, Thabo and Theobalt, Christian},
  booktitle={2024 IEEE/CVF Conference on Computer Vision and Pattern Recognition (CVPR)},
  pages={777--787},
  year={2024},
  organization={IEEE}
}

@inproceedings{wang2023scene,
  title={Scene-aware egocentric {3D} human pose estimation},
  author={Wang, Jian and Luvizon, Diogo and Xu, Weipeng and Liu, Lingjie and Sarkar, Kripasindhu and Theobalt, Christian},
  booktitle={2023 IEEE/CVF Conference on Computer Vision and Pattern Recognition (CVPR)},
  pages={13031--13040},
  year={2023},
  organization={IEEE}
}

@inproceedings{ng2020you2me,
  title={{You2Me}: Inferring body pose in egocentric video via first and second person interactions},
  author={Ng, Evonne and Xiang, Donglai and Joo, Hanbyul and Grauman, Kristen},
  booktitle={2020 IEEE/CVF Conference on Computer Vision and Pattern Recognition (CVPR)},
  pages={9887--9897},
  year={2020},
  organization={IEEE}
}

@inproceedings{jiang2022avatarposer,
  title={{AvatarPoser}: Articulated full-body pose tracking from sparse motion sensing},
  author={Jiang, Jiaxi and Streli, Paul and Qiu, Huajian and Fender, Andreas and Laich, Larissa and Snape, Patrick and Holz, Christian},
  booktitle={European conference on computer vision},
  pages={443--460},
  year={2022},
  organization={Springer}
}

@inproceedings{jiang2024egoposer,
  title={{EgoPoser}: Robust real-time egocentric pose estimation from sparse and intermittent observations everywhere},
  author={Jiang, Jiaxi and Streli, Paul and Meier, Manuel and Holz, Christian},
  booktitle={European Conference on Computer Vision},
  pages={277--294},
  year={2024},
  organization={Springer}
}

@article{hollidt2024egosim,
  title={{EgoSim}: An egocentric multi-view simulator and real dataset for body-worn cameras during motion and activity},
  author={Hollidt, Dominik and Streli, Paul and Jiang, Jiaxi and Haghighi, Yasaman and Qian, Changlin and Liu, Xintong and Holz, Christian},
  journal={Advances in Neural Information Processing Systems},
  volume={37},
  pages={106607--106627},
  year={2024}
}

@inproceedings{du2023avatars,
  title={Avatars grow legs: Generating smooth human motion from sparse tracking inputs with diffusion model},
  author={Du, Yuming and Kips, Robin and Pumarola, Albert and Starke, Sebastian and Thabet, Ali and Sanakoyeu, Artsiom},
  booktitle={2023 IEEE/CVF Conference on Computer Vision and Pattern Recognition (CVPR)},
  pages={481--490},
  year={2023},
  organization={IEEE}
}

@inproceedings{guzov2025hmd,
  title={{HMD$^2$}: Environment-aware motion generation from single egocentric head-mounted device},
  author={Guzov, Vladimir and Jiang, Yifeng and Hong, Fangzhou and Pons-Moll, Gerard and Newcombe, Richard and Liu, C Karen and Ye, Yuting and Ma, Lingni},
  booktitle={2025 International Conference on 3D Vision (3DV)},
  pages={1394--1405},
  year={2025},
  organization={IEEE}
}

@inproceedings{xue2025gip,
  title={Group Inertial Poser: Multi-Person Pose and Global Translation from Sparse Inertial Sensors and Ultra-Wideband Ranging},
  author={Xue, Ying and Jiang, Jiaxi and Armani, Rayan and Hollidt, Dominik and Liao, Yi-Chi and Holz, Christian},
  booktitle={2025 IEEE/CVF International Conference on Computer Vision (ICCV)},
  pages={24910--24921},
  year={2025},
  organization={IEEE}
}

@inproceedings{yao2026tof,
  title={{ToF-IP}: Time-of-Flight Enhanced Sparse Inertial Poser for Real-Time Human Motion Capture},
 author = {Yao, Yuan and Jiang, Shifan and Hou, Yangqing and Zuo, Chengxu and Chen, Xinrui and Guo, Shihui and Qin, Yipeng},
 booktitle = {Advances in Neural Information Processing Systems},
 doi = {10.52202/085713-2677},
 editor = {D. Belgrave and C. Zhang and H. Lin and R. Pascanu and P. Koniusz and M. Ghassemi and N. Chen},
 pages = {80118--80137},
 publisher = {Curran Associates, Inc.},
 url = {https://proceedings.neurips.cc/paper_files/paper/2025/file/7343a5c976f8399880b695267f1f9e9f-Paper-Conference.pdf},
 volume = {38, Main Conference},
 year = {2025}
}

@inproceedings{yi2022physical,
  title={Physical inertial poser ({PIP}): Physics-aware real-time human motion tracking from sparse inertial sensors},
  author={Yi, Xinyu and Zhou, Yuxiao and Habermann, Marc and Shimada, Soshi and Golyanik, Vladislav and Theobalt, Christian and Xu, Feng},
  booktitle={2022 IEEE/CVF Conference on Computer Vision and Pattern Recognition (CVPR)},
  pages={13157--13168},
  year={2022},
  organization={IEEE}
}

@article{huang2018deep,
  title={Deep inertial poser: Learning to reconstruct human pose from sparse inertial measurements in real time},
  author={Huang, Yinghao and Kaufmann, Manuel and Aksan, Emre and Black, Michael J and Hilliges, Otmar and Pons-Moll, Gerard},
  journal={ACM Transactions on Graphics (TOG)},
  volume={37},
  number={6},
  pages={1--15},
  year={2018},
  publisher={ACM, New York, NY, USA}
}

@inproceedings{jiang2022transformer,
  title={Transformer inertial poser: Real-time human motion reconstruction from sparse {IMUs} with simultaneous terrain generation},
  author={Jiang, Yifeng and Ye, Yuting and Gopinath, Deepak and Won, Jungdam and Winkler, Alexander W and Liu, C Karen},
  booktitle={SIGGRAPH Asia 2022 Conference Papers},
  pages={1--9},
  year={2022}
}

@inproceedings{guzov2021human,
  title={Human {POSEitioning} system ({HPS}): {3D} human pose estimation and self-localization in large scenes from body-mounted sensors},
  author={Guzov, Vladimir and Mir, Aymen and Sattler, Torsten and Pons-Moll, Gerard},
  booktitle={2021 IEEE/CVF Conference on Computer Vision and Pattern Recognition (CVPR)},
  pages={4316--4327},
  year={2021},
  organization={IEEE}
}

@article{yi2023egolocate,
  title={{EgoLocate}: Real-time motion capture, localization, and mapping with sparse body-mounted sensors},
  author={Yi, Xinyu and Zhou, Yuxiao and Habermann, Marc and Golyanik, Vladislav and Pan, Shaohua and Theobalt, Christian and Xu, Feng},
  journal={ACM Transactions on Graphics (TOG)},
  volume={42},
  number={4},
  pages={1--17},
  year={2023},
  publisher={ACM, New York, NY, USA}
}

@article{yin2024egohdm,
  title={{EgoHDM}: A real-time egocentric-inertial human motion capture, localization, and dense mapping system},
  author={Yin, Handi and Liu, Bonan and Kaufmann, Manuel and He, Jinhao and Christen, Sammy and Song, Jie and Hui, Pan},
  journal={ACM Transactions on Graphics (TOG)},
  volume={43},
  number={6},
  pages={1--12},
  year={2024},
  publisher={ACM, New York, NY, USA}
}

@inproceedings{punnakkal2021babel,
  title={{BABEL}: Bodies, action and behavior with {English} labels},
  author={Punnakkal, Abhinanda R and Chandrasekaran, Arjun and Athanasiou, Nikos and Quiros-Ramirez, Alejandra and Black, Michael J},
  booktitle={2021 IEEE/CVF Conference on Computer Vision and Pattern Recognition (CVPR)},
  pages={722--731},
  year={2021},
  organization={IEEE}
}

@inproceedings{xu2024inter,
  title={{Inter-X}: Towards versatile human-human interaction analysis},
  author={Xu, Liang and Lv, Xintao and Yan, Yichao and Jin, Xin and Wu, Shuwen and Xu, Congsheng and Liu, Yifan and Zhou, Yizhou and Rao, Fengyun and Sheng, Xingdong and Liu, Yunhui and Zeng, Wenjun and Yang, Xiaokang},
  booktitle={2024 IEEE/CVF Conference on Computer Vision and Pattern Recognition (CVPR)},
  pages={22260--22271},
  year={2024},
  organization={IEEE}
}

@inproceedings{chen2024ll3da,
  title={{LL3DA}: Visual interactive instruction tuning for omni-{3D} understanding, reasoning, and planning},
  author={Chen, Sijin and Chen, Xin and Zhang, Chi and Li, Mingsheng and Yu, Gang and Fei, Hao and Zhu, Hongyuan and Fan, Jiayuan and Chen, Tao},
  booktitle={2024 IEEE/CVF Conference on Computer Vision and Pattern Recognition (CVPR)},
  pages={26418--26428},
  year={2024},
  organization={IEEE}
}

@article{hong20233d,
  title={{3D-LLM}: Injecting the {3D} world into large language models},
  author={Hong, Yining and Zhen, Haoyu and Chen, Peihao and Zheng, Shuhong and Du, Yilun and Chen, Zhenfang and Gan, Chuang},
  journal={Advances in Neural Information Processing Systems},
  volume={36},
  pages={20482--20494},
  year={2023}
}

@inproceedings{xu2024pointllm,
  title={{PointLLM}: Empowering large language models to understand point clouds},
  author={Xu, Runsen and Wang, Xiaolong and Wang, Tai and Chen, Yilun and Pang, Jiangmiao and Lin, Dahua},
  booktitle={European Conference on Computer Vision},
  pages={131--147},
  year={2024},
  organization={Springer}
}

@inproceedings{gunjal2026rubrics,
  title={Rubrics as Rewards: Reinforcement Learning Beyond Verifiable Domains},
  author={Gunjal, Anisha and Wang, Anthony and Lau, Elaine and Nath, Vaskar and He, Yunzhong and Liu, Bing and Hendryx, Sean},
  booktitle={International Conference on Learning Representations},
  volume={2026},
  pages={127924--127945},
  year={2026}
}

@inproceedings{viswanathan2026checklists,
  title={Checklists Are Better Than Reward Models For Aligning Language Models},
  author={Viswanathan, Vijay and Sun, Yanchao and Ma, Shuang and Kong, Xiang and Cao, Meng and Neubig, Graham and Wu, Tongshuang},
  booktitle={Advances in Neural Information Processing Systems},
  volume={38},
  pages={114728--114754},
  year={2025}
}

@inproceedings{tian2024fine,
  title={Fine-tuning Language Models for Factuality},
  author={Tian, Katherine and Mitchell, Eric and Yao, Huaxiu and Manning, Christopher and Finn, Chelsea},
  booktitle={International Conference on Learning Representations},
  volume={2024},
  pages={44851--44866},
  year={2024}
}

@article{lin2024flame,
  title={{FLAME}: Factuality-aware alignment for large language models},
  author={Lin, Sheng-Chieh and Gao, Luyu and Oguz, Barlas and Xiong, Wenhan and Lin, Jimmy and Yih, Wen-tau and Chen, Xilun},
  journal={Advances in Neural Information Processing Systems},
  volume={37},
  pages={115588--115614},
  year={2024}
}

@article{shao2024deepseekmath,
  title={{DeepSeekMath}: Pushing the Limits of Mathematical Reasoning in Open Language Models},
  author={Shao, Zhihong and Wang, Peiyi and Zhu, Qihao and Xu, Runxin and Song, Junxiao and Bi, Xiao and Zhang, Haowei and Zhang, Mingchuan and Li, Y. K. and Wu, Y. and Guo, Daya},
  journal={arXiv preprint arXiv:2402.03300},
  year={2024}
}

@inproceedings{park2024disentangling,
  title={Disentangling Length from Quality in Direct Preference Optimization},
  author={Park, Ryan and Rafailov, Rafael and Ermon, Stefano and Finn, Chelsea},
  booktitle={Findings of the Association for Computational Linguistics: ACL 2024},
  pages={4998--5017},
  year={2024}
}

@inproceedings{liu2023visual,
  title={Visual Instruction Tuning},
  author={Liu, Haotian and Li, Chunyuan and Wu, Qingyang and Lee, Yong Jae},
  booktitle={Advances in Neural Information Processing Systems},
  volume={36},
  pages={34892--34916},
  year={2023}
}

@article{chen2024motionllm,
  title={{MotionLLM}: Understanding human behaviors from human motions and videos},
  author={Chen, Ling-Hao and Lu, Shunlin and Zeng, Ailing and Zhang, Hao and Wang, Benyou and Zhang, Ruimao and Zhang, Lei},
  journal={IEEE Transactions on Pattern Analysis and Machine Intelligence},
  year={2025},
  publisher={IEEE}
}

@InProceedings{Ranzinger_2024_CVPR_radioam,
    author    = {Ranzinger, Mike and Heinrich, Greg and Kautz, Jan and Molchanov, Pavlo},
    title     = {{AM-RADIO}: Agglomerative Vision Foundation Model Reduce All Domains Into One},
    booktitle = {Proceedings of the IEEE/CVF Conference on Computer Vision and Pattern Recognition (CVPR)},
    month     = {June},
    year      = {2024},
    pages     = {12490-12500}
}

@article{zhang2026utonia,
  title={Utonia: Toward one encoder for all point clouds},
  author={Zhang, Yujia and Wu, Xiaoyang and Yang, Yunhan and Fan, Xianzhe and Li, Han and Zhang, Yuechen and Huang, Zehao and Wang, Naiyan and Zhao, Hengshuang},
  journal={arXiv preprint arXiv:2603.03283},
  year={2026}
}

@article{luo2024m,
  title={{M$^3$GPT}: An Advanced Multimodal, Multitask Framework for Motion Comprehension and Generation},
  author={Luo, Mingshuang and Hou, Ruibing and Li, Zhuo and Chang, Hong and Liu, Zimo and Wang, Yaowei and Shan, Shiguang},
  journal={Advances in Neural Information Processing Systems},
  volume={37},
  pages={28051--28077},
  year={2024}
}

@inproceedings{kim2024prometheus,
  title={Prometheus: Inducing fine-grained evaluation capability in language models},
  author = {Kim, Seungone and Shin, Jay and Cho, Yejin and Jang, Joel and Longpre, Shayne and Lee, Hwaran and Yun, Sangdoo and Shin, Ryan S. and Kim, Sungdong and Thorne, James and Seo, Minjoon},
  booktitle={International Conference on Learning Representations},
  volume={2024},
  pages={29927--29962},
  year={2024}
}

@inproceedings{ye2024flask,
  title={{FLASK}: Fine-grained language model evaluation based on alignment skill sets},
  author={Ye, Seonghyeon and Kim, Doyoung and Kim, Sungdong and Hwang, Hyeonbin and Kim, Seungone and Jo, Yongrae and Thorne, James and Kim, Juho and Seo, Minjoon},
  booktitle={International Conference on Learning Representations},
  volume={2024},
  pages={55361--55414},
  year={2024}
}

@inproceedings{chen2023mld,
  title={Executing your commands via motion diffusion in latent space},
  author={Chen, Xin and Jiang, Biao and Liu, Wen and Huang, Zilong and Fu, Bin and Chen, Tao and Yu, Gang},
  booktitle={2023 IEEE/CVF Conference on Computer Vision and Pattern Recognition (CVPR)},
  pages={18000--18010},
  year={2023},
  organization={IEEE}
}

@misc{bai2025qwen3vltechnicalreport,
      title={{Qwen3-VL} Technical Report}, 
      author={Shuai Bai and Yuxuan Cai and Ruizhe Chen and Keqin Chen and Xionghui Chen and Zesen Cheng and Lianghao Deng and Wei Ding and Chang Gao and Chunjiang Ge and Wenbin Ge and Zhifang Guo and Qidong Huang and Jie Huang and Fei Huang and Binyuan Hui and Shutong Jiang and Zhaohai Li and Mingsheng Li and Mei Li and Kaixin Li and Zicheng Lin and Junyang Lin and Xuejing Liu and Jiawei Liu and Chenglong Liu and Yang Liu and Dayiheng Liu and Shixuan Liu and Dunjie Lu and Ruilin Luo and Chenxu Lv and Rui Men and Lingchen Meng and Xuancheng Ren and Xingzhang Ren and Sibo Song and Yuchong Sun and Jun Tang and Jianhong Tu and Jianqiang Wan and Peng Wang and Pengfei Wang and Qiuyue Wang and Yuxuan Wang and Tianbao Xie and Yiheng Xu and Haiyang Xu and Jin Xu and Zhibo Yang and Mingkun Yang and Jianxin Yang and An Yang and Bowen Yu and Fei Zhang and Hang Zhang and Xi Zhang and Bo Zheng and Humen Zhong and Jingren Zhou and Fan Zhou and Jing Zhou and Yuanzhi Zhu and Ke Zhu},
      year={2025},
      eprint={2511.21631},
      archivePrefix={arXiv},
      primaryClass={cs.CV},
      url={https://arxiv.org/abs/2511.21631},
      howpublished={arXiv preprint arXiv:2511.21631}
}
